\documentclass{article}

\PassOptionsToPackage{numbers, compress}{natbib}

\usepackage[main, preprint]{neurips_2026}

\usepackage[utf8]{inputenc}
\usepackage[T1]{fontenc}
\usepackage{hyperref}
\usepackage{url}
\usepackage{booktabs}
\usepackage{amsfonts}
\usepackage{microtype}
\usepackage{xcolor}

\usepackage{amsmath}
\usepackage{amsfonts}
\usepackage{amssymb}
\usepackage{bm}

\usepackage{enumitem}

\usepackage[table]{xcolor}
\usepackage{caption}
\usepackage{float}

\usepackage{graphicx}

\newcommand{\norm}[1]{\left\lVert#1\right\rVert}

\newcommand\R{\mathbb{R}}

\newcommand\red[1]{{\color{red}{#1}}}
\newcommand\blue[1]{{\color{blue}{#1}}}

\usepackage{xspace}
\newcommand{\method}{\textsc{Simmer}\xspace}
\newcommand{\methodpre}{\textsc{Simmer$_\text{Pre}$}\xspace}

\usepackage{multirow}

\usepackage{wrapfig}

\usepackage[most]{tcolorbox}

\usepackage{array}
\definecolor{OursColor}{HTML}{ECF6FF}
\newcommand{\dash}{-}
\definecolor{MegaTableHeaderPurple}{HTML}{EFE7FF}

\newlength{\retrievalcolwidth}
\newcolumntype{R}{>{\centering\arraybackslash}p{\retrievalcolwidth}}
\newcommand{\retrievalheader}[1]{\makebox[0pt][c]{#1}}

\newcommand{\shortto}{\mathrel{\raisebox{0.05ex}{\scalebox{0.7}[1.0]{$\to$}}}}
\newcommand{\tvdir}{\ensuremath{\mathrm{t}\!\shortto\!\mathrm{v}}}
\newcommand{\vtdir}{\ensuremath{\mathrm{v}\!\shortto\!\mathrm{t}}}

\definecolor{ProprietaryRow}{HTML}{F5F5F5}
\definecolor{ProprietaryText}{HTML}{555555}
\newcommand{\proprietaryrow}{\rowcolor{ProprietaryRow}}
\newcommand{\propgray}[1]{\textcolor{ProprietaryText}{#1}}

\newcommand{\classificationheader}[1]{%
  \makebox[0pt][c]{\small #1}%
}

\newcommand{\sharedtablesetup}{%
  \setlength{\tabcolsep}{2.0pt}%
  \renewcommand{\arraystretch}{1.08}%
  \setlength{\aboverulesep}{0pt}%
  \setlength{\belowrulesep}{0pt}%
}

\newcounter{megatablesubtable}
\renewcommand{\themegatablesubtable}{\Alph{megatablesubtable}}

\newlength{\megatablesubtableheaderpad}
\newcommand{\megatablesubtableheader}[3]{%
  \refstepcounter{megatablesubtable}%
  \label{#1}%
  \begingroup
  \setlength{\fboxsep}{\megatablesubtableheaderpad}%
  \colorbox{MegaTableHeaderPurple}{%
    \makebox[\dimexpr#2-2\fboxsep\relax][c]{%
      \strut\textbf{(\themegatablesubtable)~#3}%
    }%
  }%
  \endgroup
}

\newcommand{\standalonetableheader}[2]{%
  \begingroup
  \setlength{\fboxsep}{\megatablesubtableheaderpad}%
  \colorbox{MegaTableHeaderPurple}{%
    \makebox[\dimexpr#1-2\fboxsep\relax][c]{%
      \strut\textbf{#2}%
    }%
  }%
  \endgroup
}

\newcommand{\sidefigurecaption}[3]{%
    \refstepcounter{figure}%
    \label{#1}%
    \par\smallskip
    \noindent\parbox{\textwidth}{%
        Figure~\thefigure~#2:~#3%
    }%
}

\usepackage{subcaption}

\def\vt{{\bm{t}}}
\def\vv{{\bm{v}}}

\def\mT{{\bm{T}}}
\def\mV{{\bm{V}}}

\title{
\textit{Simmer:} A Scalable Pretraining Recipe for\\Video-Text Encoders}

\author{%
  Bingliang Zhang\thanks{These authors contributed equally and may each list themselves as first author on their CVs.}
  \quad Wenda Chu\footnotemark[1]
  \quad Albert H. Li\footnotemark[1]
  \quad Yuan Sui \quad Hongkai Zheng \\
  \textbf{Sophia Stiles \quad Kailen Hargenrader \quad Yisong Yue \quad Sabera Talukder} \\[3pt]
  California Institute of Technology \\[3pt]
  \makebox[0pt][c]{\footnotesize\urlstyle{same}Code: \href{https://github.com/YueCrew/simmer}{\nolinkurl{github.com/YueCrew/simmer}}
  \enspace Models: \href{https://huggingface.co/YueCrew}{\nolinkurl{huggingface.co/YueCrew}}
  }
}

\begin{document}

\maketitle
\vspace{-14pt}

\begin{abstract}

Recent advances in video-text encoders have been driven in part by training on increasingly large video corpora, while textual supervision for each video remains relatively sparse. Yet a single video can support many complementary descriptions of its objects, actions, and relations, offering an opportunity to learn more from each training example. We present \method, a scalable pretraining recipe for video-text representation learning that increases textual coverage per video and matches the training objective to this richer supervision. We first augment a video corpus with diverse synthetic captions written in many distinct textual registers, producing a large set of aspects per video. Since this many-to-one supervision is difficult to capture in a single global embedding, we pair caption diversification with a multi-vector contrastive loss that allows videos to align with multiple relevant captions. Second, we show that introducing a distinct cooldown phase over a smaller corpus of human-sourced dense captions with our stylistic augmentations further improves performance. Our resulting encoders achieve state-of-the-art performance on five video-text encoding tasks across three model scales, outperforming prior works trained on substantially larger video corpora. These results demonstrate the potential of richer textual supervision per video as a complementary axis for scaling video-text representation learning.

\end{abstract}

\vspace{-8pt}
\section{Introduction}\label{sec:intro}

\begin{wrapfigure}{r}{0.5\textwidth}
  \centering
  \vspace{-25pt}
  \includegraphics[width=\linewidth]{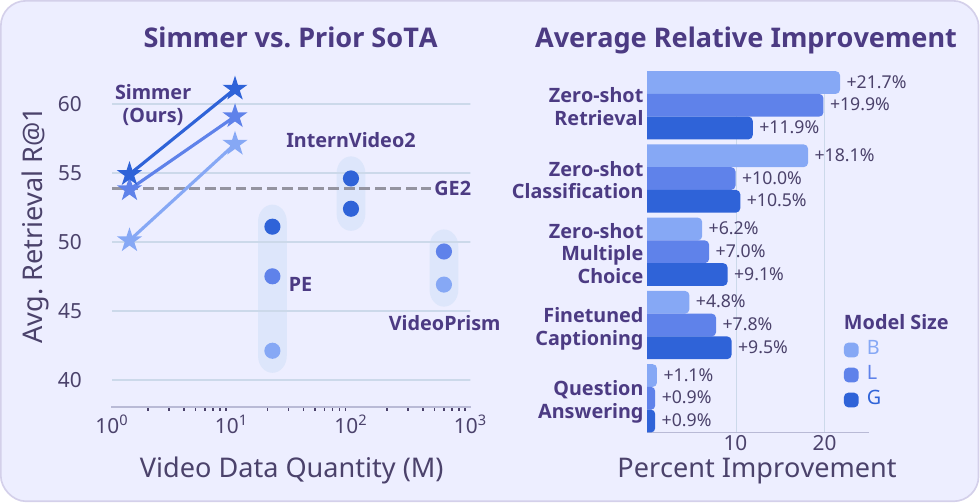}
  \caption{\textbf{Left.} \method greatly improves upon prior video-text encoders while training over much smaller video corpora. Shown is average video-text retrieval R@1 over 7 standard datasets. Full details in Table \ref{tab:retrieval}. GE2 is Gemini Embedding 2 and PE is Perception Encoder. \textbf{Right.} These performance gains are sustained over five video-text encoding tasks. Improvement is calculated relative to the prior best method per task and model size.}
  \label{fig:hero}
  \vspace{-20pt}
\end{wrapfigure}
In recent years, video-text encoders have greatly improved due to larger video corpora~\cite{zhao2025_videoprism, wang2024_internvid, wang2024_internvideo2}, stronger video-centric objectives~\cite{tong2022_videomae,zhao2025_videoprism,bardes2024_vjepa,assran2025_vjepa2}, and elaborate multi-task training recipes~\cite{zhao2025_videoprism, li2024_umt, wang2024_internvideo2}. In contrast, the textual side of video-text pretraining has received much less systematic treatment. Most widely used corpora pair videos with single short captions, often web-sourced or weakly aligned~\cite{miech2019_howto100m,bain2022_webvid10m,zellers2021_merlot,wang2024_internvid,chen2024_panda70m}. Even when correct, such captions usually describe only one narrow view of the video. A clip may support many complementary descriptions of its objects, actions, relations, etc., but a single caption may only expose the model to one. This makes pretraining a sparse alignment problem: the model is rewarded for matching one dominant textual description rather than for representing the broader set of descriptions the video \emph{could} support.

Recent datasets and captioning pipelines improve the text signal with longer descriptions, VLM-generated summaries, and human-refined video-text pairs~\cite{nan2025_openvid1m,tan2024_vidgen1m,wang2025_videoufo,bolya2025_perceptionencoder,clark2026molmo2}. We view these efforts as addressing two related but distinct needs: \emph{coverage}, which exposes the model to many complementary aspects of a video, and \emph{fidelity}, which provides accurate, specific, and well-aligned captions. \method builds a scalable pretraining recipe around this distinction. During main pretraining, we increase textual coverage by augmenting each video with diverse synthetic captions written in multiple textual registers. Since this many-caption supervision is difficult to use through a single global video embedding, we pair caption diversification with a multi-vector contrastive objective~\cite{khattab2020colbert}, allowing different captions to align with different components of the video representation.

During the final stage of training, we shift from broad caption coverage to higher-fidelity supervision. We introduce a distinct \emph{cooldown} phase on a smaller corpus of human-sourced dense captions, augmented with the stylistic transformations used during pretraining. This stage is text-focused: instead of organizing the final phase primarily around image or video quality, it organizes the training signal around caption fidelity. This follows the broader intuition of data annealing in LLM pretraining and mid-training~\cite{gemmateam2024_gemma1, qwen2025_qwen2p5, yang2025_qwen3, grattafiori2024_llama3, olmo20252_omlo2, hu2024_minicpm, mo2025_midtrainingllms}, but applies it to the structure and source of video-text supervision.

Empirically, these two stages are complementary. Controlled pilot studies show (i) that multi-aspect caption augmentation is most effective when paired with multi-vector contrastive learning, and (ii) that cooldown outperforms training on either corpus alone or mixing the corpora together. When scaled to 10M labeled videos, \method produces SoTA video-text encoders across five video-text encoding tasks and three model scales, while using up to 60$\times$ fewer training videos than prior large-scale models.
This suggests that video-text scaling need not rely only on collecting more videos: scaling the textual coverage per video, together with objectives designed for multi-aspect alignment, provides a data-efficient and underexplored axis for improving video-text representation learning.

In summary, our contributions are as follows:
\begin{itemize}[leftmargin=*]
    \item \textbf{Caption coverage with multi-vector alignment.}
    We introduce a synthetic captioning pipeline that expands the number and diversity of textual descriptions per video, and show that its benefits are best realized with a multi-vector contrastive objective that can align different captions with different aspects of the video representation.

    \item \textbf{A text-focused cooldown stage.}
    We introduce a distinct cooldown phase over human-sourced dense captions with stylistic augmentations, shifting the final training signal from broad synthetic coverage to higher-fidelity video-text alignment.

    \item \textbf{Data-efficient state-of-the-art video-text encoders.}
    Scaling this recipe yields state-of-the-art performance across five video-text encoding tasks and three model scales, outperforming prior large-scale models while using up to 60$\times$ fewer training videos.
\end{itemize}

\begin{figure}[t]
    \centering

    \includegraphics[width=0.98\textwidth]{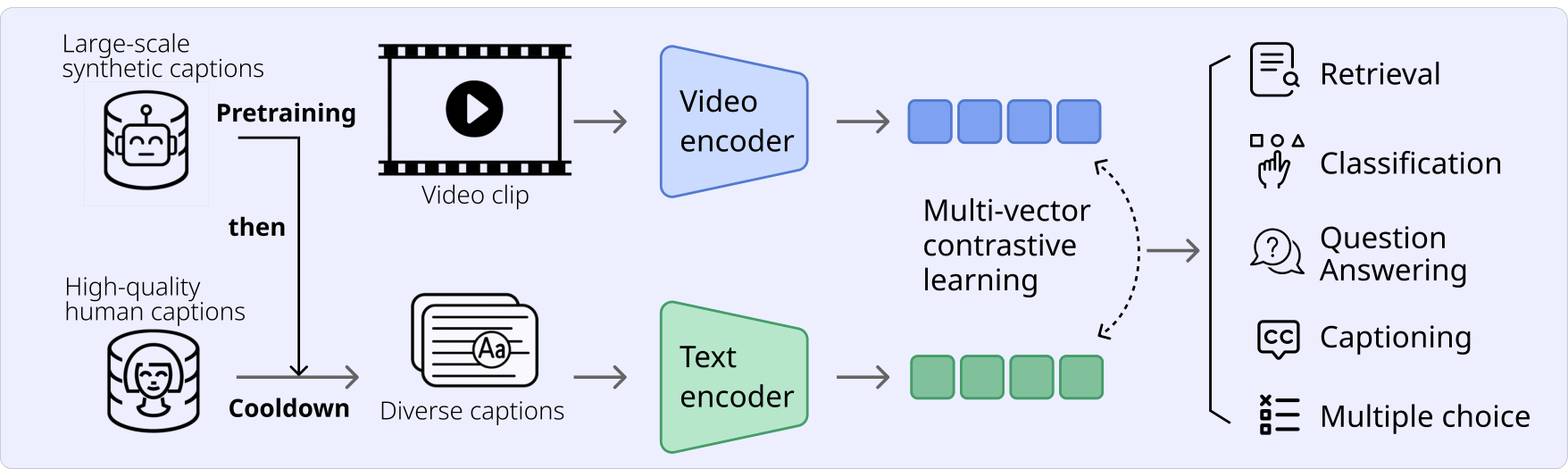}

    \caption{\textbf{Overview of Method.} \method first pretrains a video-text encoder over a large-scale video corpus with augmented synthetic captions (Sec.~\ref{sec:method}), followed by a cooldown phase over a small corpus of augmented human-sourced captions. Both stages are supervised using multi-vector contrastive learning. We apply the resulting models over 5 diverse video understanding tasks.}
    \label{fig:method}
\end{figure}

\vspace{-5pt}
\section{\method: A Training Recipe for Granular Video-Text Encoders}\label{sec:method}

\method consists of a two-stage training pipeline. The first stage is a \emph{pretraining} stage on a large corpus of video-text pairs with short, synthetic ground truth captions. We augment these captions by generating many additional diverse short captions per video from longer visual summaries using a video captioner (Fig.~\ref{fig:method}). To fully realize the value of these granular captions, we find that it is crucial to use \emph{multi-vector contrastive learning}, which systematically outperforms its single-vector counterpart. The second stage is a \emph{cooldown} on a smaller corpus of video-text pairs whose ground truth captions are instead human-sourced but also augmented by our captioning pipeline. We motivate our pretraining recipe design with pilot studies by training B-scale (\textasciitilde148M video-encoder parameters, following the size conventions of \cite{tschannen2025siglip}) video-text encoders on a small, 1M-scale subset of the pretraining corpus (see Fig.~\ref{fig:pretraining-pilot-study}), where performance is measured by average video-text retrieval performance on 7 standard datasets (see Table \ref{tab:retrieval}). In Sec. \ref{sec:experiments}, we scale up to the full-size corpus for our core experiments.

\subsection{Granular Video Representations with Multi-vector Contrastive Learning}
\label{sec:architecture}

\paragraph{Multi-vector embeddings.} Video- (and image-) text encoders commonly compress videos and texts into a single pooled embedding \cite{radford2021learning, tschannen2025siglip, zhao2025_videoprism, wang2024_internvideo2, bolya2025_perceptionencoder}. Especially for dense data like videos, this may overly-compress granular semantic details. To prevent this, we instead embed both videos and texts into multiple vectors. To isolate the effect of our pre-training recipe from architectural choices, we build our video encoder on a pretrained SigLIP~2 image encoder~\cite{tschannen2025siglip}, which we keep frozen to preserve its learned visual representations. We then add a conditioned spatiotemporal ViT for temporal modeling, which takes patch embeddings of the full video as input and is modulated frame-wise by the SigLIP features through AdaLN~\cite{chen2023pixart}. For the text encoder, we use a pretrained Gemma~3 (270M)~\cite{gemmateam2025gemma3technicalreport} and add two learnable bidirectional transformer layers on top, which allow the otherwise-causal Gemma~3 to model bidirectional input relations. Both video and text embeddings are dense and aligned without pooling. See App.~\ref{appendix:model-architecture} for more details.

\textbf{Multi-vector Contrastive Learning.}
We align our video and text encoders with the standard Sigmoid contrastive objective~\cite{zhai2023sigmoid}, but replace its pooled-embedding cosine similarity with a multi-vector score. Suppose the video encoder produces $N_v$ token embeddings $\mV \in \R^{N_v \times d}$ per clip and the text
encoder produces $N_t$ token embeddings $\mT \in \R^{N_t \times d}$ per caption. Following
ColBERT~\cite{khattab2020colbert}, we score a (text, video) pair by
computing the mean-max over token-level cosine similarities,
\begin{equation}
s_\mathrm{MV}(\mT, \mV)
\;=\;
\frac{1}{N_t} \sum_{i=1}^{N_t} \max_{j \in [N_v]} \cos\left(\frac{\vt_i}{\norm{\vt_i}}, \frac{\vv_j}{\norm{\vv_j}}\right).
\label{eq:meanmax}
\end{equation}
Without a pooling head, each text token picks its own video token, avoiding the usual information bottleneck and boosting performance as textual information density increases---consistent with recent work~\cite{reddy2025video}, we find that these gains diminish once a pooling head is reintroduced (Fig.~\ref{fig:pretraining-pilot-study}).
Following prior art~\cite{khattab2020colbert,reddy2025video}, we apply query expansion to text embeddings, which pads each caption to a fixed length with learnable [MASK] tokens.
Moreover, when a video carries multiple captions (as is the case in our granular captioning method in Sec.~\ref{sec:pretrain}), we sample multiple positive captions per video and treat each as an independent positive against the in-batch negatives~\cite{zheng2024_dreamlip}.

\begin{figure}[t]
    \vspace{-10pt}
    \includegraphics[width=\textwidth]{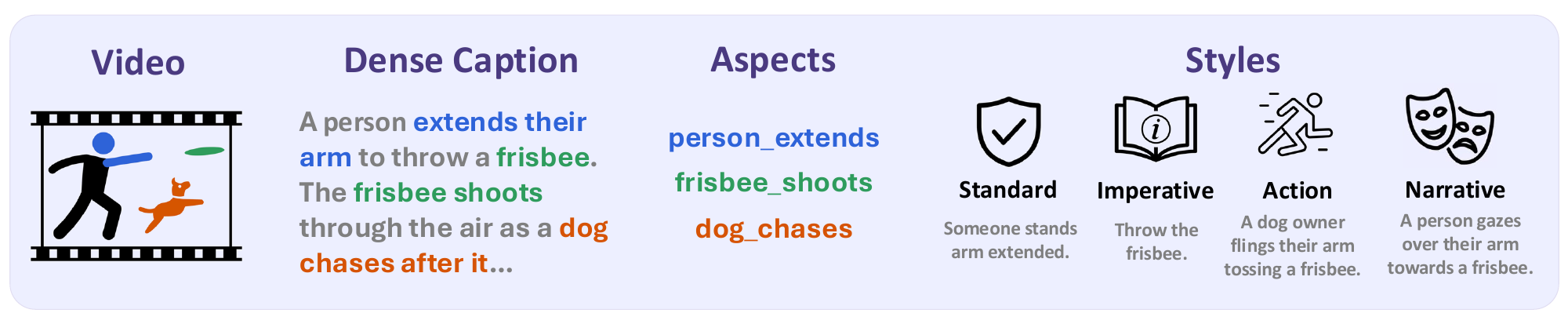}
    \caption{\textbf{\method's Text Augmentation Pipeline.} We synthetically generate a dense caption per video, from which we mine several aspects that each describe different facets of the video. Each aspect of the video is then summarized in different stylistic registers, resulting in a large set of positive text captions for each video in the training dataset.}
    \vspace{-10pt}
    \label{fig:text_aug}
\end{figure}

\subsection{Pretraining on Synthetic Granular Captions}\label{sec:pretrain}

\textbf{Overview.} A typical video-text pair in contrastive learning contains one short caption that describes the video's main content \cite{miech2019_howto100m, zellers2021_merlot, wang2024_internvid, chen2024_panda70m}. With such coarse captions, very large corpora are necessary for learning granular video-text embeddings (e.g., \text{\textasciitilde}600M videos for VideoPrism \cite{zhao2025_videoprism} and \text{\textasciitilde}100M videos for InternVideo2 \cite{wang2024_internvideo2}). Prior works in multimodal contrastive learning have addressed this limitation with various textual augmentation methods, including ``easy'' data augmentations (EDA) like random insertions/deletions/swaps \cite{wei2019_eda}; generating long summaries from which they sample random token chunks \cite{liu2024_clips} or whole sentences \cite{zheng2024_dreamlip}; or using ensembles of LLM captioners to produce stylistically-diverse captions~\cite{fan2023_laclip}.

In summary, these works have explored many properties of text captions known to boost performance: (i) \emph{diversity} in the style of the captions improves robustness by describing the same visual elements in different ways, (ii) greater \emph{coverage} of the visual details captured by the text increases the effective information density per training video, and (iii) high semantic \emph{granularity} produces embeddings capable of representing fine-grained spatiotemporal detail. These observations directly inform our approach towards generating synthetic granular captions for pretraining, which we summarize here.

First, we generate a detailed \emph{long caption} per pretraining video, with an emphasis on capturing fine-grained details. From each long caption, we identify 8 distinct elements (i.e., subjects, actions, or other details) which we denote \emph{aspects}. For each aspect, we summarize the corresponding long caption into 4 \emph{short summaries} written in different stylistic registers. In total, this yields 32 diverse, short captions per video (see Fig.~\ref{fig:text_aug}). Since the aspect and style generation steps are text-only, this augmentation strategy is quite scalable once long captions are obtained.\footnote{Overall, captioning our full pretraining corpus costs about as much compute as a single pretraining run of our largest model (App.~\ref{app:data-engine-cost}), and is a reusable resource for future training runs.}

We now systematically study our strategy's effectiveness starting from a standard video-text corpus as a strong baseline. We use the InternVid-10M-FLT dataset for pretraining, which is publicly available for download, filtered for visually-informative clips, and paired with short text captions \cite{wang2024_internvid}. Because our primary goal is to test whether this dense textual supervision extracts more performance per video, we use a strong VLM captioner in Gemini 3.0 Flash to obtain our dense captions at scale, which follows the broader practice of using strong off-the-shelf models for dataset construction and annotation~\cite{fan2023_laclip,lai2024_veclip}. We emphasize that the recipe does not rely on this proprietary model: replacing it with the open-source Qwen3.5-9B~\cite{qwen2026_qwen3p5} yields nearly identical results (Sec.~\ref{sec:main-results}).

\begin{figure}[t]
    \centering

    \begin{minipage}[t]{0.66\textwidth}
        \vspace{0pt}%
        \centering
        \includegraphics[width=\linewidth]{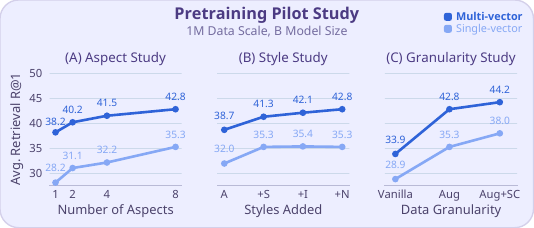}
    \end{minipage}%
    \hfill
    \begin{minipage}[t]{0.328\textwidth}
        \vspace{0pt}%
        \centering
        \includegraphics[width=\linewidth]{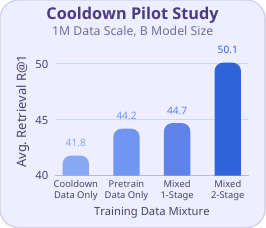}
    \end{minipage}

    \par\medskip

    \sidefigurecaption
    {fig:pretraining-pilot-study}
    {(left)}
    {\textbf{Pretraining Pilot Studies.} Using a multi-vector loss improves performance on all textual augmentation methods compared to single-vector version. Individual studies demonstrate that scaling video-text captions with more \textbf{(A)} \emph{aspects} per video, \textbf{(B)} stylistic registers, and \textbf{(C)} greater descriptive granularity all independently improve performance. A/S/I/N denote various styles, ``Aug'' denotes jointly applying augmentations from \textbf{(A)} and \textbf{(B)}, and ``SC'' denotes sub-captioning.}
    \label{fig:pretrain-pilot}

    \sidefigurecaption
    {fig:cooldown-pilot-study}
    {(right)}
    {\textbf{Cooldown Pilot Study.} Using a \emph{separate} cooldown phase is key: compared with using only the cooldown corpus, only the vanilla corpus, and mixing the two corpora together, staging the training by text annotation quality (``Mixed 2-Stage'') greatly boosts performance.}
    \label{fig:cooldown-pilot}
    \vspace{-10pt}
\end{figure}

\textbf{Aspect generation.} To improve coverage of video content, the LLM is prompted to generate aspects that are half \emph{global} and half \emph{local} in scope, in order to capture both the main idea and the fine-grained details of each video. For a given clip, all 8 aspects are generated at once, which ensures diversity between them. Aspects are represented as snake\_case keys (e.g., \verb|man_petting_dog|) and are passed jointly with the source long caption to the style generation phase. During pretraining, we find that adding more aspects increases performance, consistent with the hypothesis that captioning coverage permits denser semantic supervision per video (see Fig. \ref{fig:pretraining-pilot-study}A). This trend persists up to the full 10M scale (Sec.~\ref{sec:main-results}). More details regarding aspect generation can be found in App.~\ref{sec:appendix-main-details}.

\textbf{Style generation.} We pick 4 representative styles to introduce diverse descriptive registers: \emph{standard} (S), which uses subject-verb-object structure resembling alt-text (like most video-text datasets \cite{xu2016_msrvtt, wang2024_internvid, chen2024_panda70m}); \emph{action} (A), which focuses more on temporal or dynamic content; \emph{narrative} (N), which mimics textual registers from movies or documentaries; and \emph{imperative} (I), which describes videos as if they are how-to demonstrations of actions (like existing how-to datasets \cite{miech2019_howto100m}).

For each style, all aspects for a source long caption are passed to the LLM together, and one short caption in the target style is generated for each aspect key. This allows the style phase to use any detail from the long caption that is relevant to each aspect key for summarization. We find that as we add more styles, pretraining performance improves, consistent with the hypothesis that textual diversity improves video-text encoder robustness to various visual domains (see Fig. \ref{fig:pretraining-pilot-study}B). More details regarding style generation can be found in App.~\ref{sec:appendix-main-details}.

\begin{table}[H]
\setlength{\abovecaptionskip}{0pt}
\setlength{\belowcaptionskip}{2pt}
\vspace{-4pt}
\noindent
\begin{minipage}[t]{0.60\linewidth}
\vspace{0pt}%
\textbf{Granular sub-captions.}
As in prior works, we find that further using our dense synthetic captions for contrastive learning improves performance via \emph{sub-captioning} (SC), the practice of sampling a smaller unit of text from the dense captions as a positive label. Following \citet{zheng2024_dreamlip}, we uniformly randomly sample a sentence from the dense caption or, with proportional probability, the original vanilla short caption from InternVid-10M-FLT (see Fig.~\ref{fig:pretraining-pilot-study}C). We compare stylistic augmentations both alone and with sub-captions versus the previously-mentioned text augmentation baselines in Table~\ref{tab:main-augmentation} on the 1M data scale and B-scale model.
\end{minipage}%
\hfill
\begin{minipage}[t]{0.38\linewidth}
\vspace{0pt}%
\centering
\caption{Aug. baselines (1M scale).}
\label{tab:main-augmentation}
\begingroup
\small
\setlength{\tabcolsep}{4pt}
\setlength{\extrarowheight}{0pt}
\renewcommand{\arraystretch}{1.0}
\setlength{\aboverulesep}{0pt}
\setlength{\belowrulesep}{0pt}
\newcommand{\tabstrut}{\rule{0pt}{2.35ex}}

\begin{tabular}{@{}l c@{}}
    \toprule
    \rowcolor{MegaTableHeaderPurple}
    \tabstrut\textbf{Aug. Method} & \textbf{Avg. R@1} \\
    \midrule
    \tabstrut Vanilla Only & 33.9 \\
    \tabstrut Synthetic Long Only & 28.0 \\
    \tabstrut EDA \cite{wei2019_eda} & 35.2 \\
    \tabstrut CLIPS \cite{liu2024_clips} & 38.5 \\
    \tabstrut DreamLIP \cite{zheng2024_dreamlip} & 34.0 \\
    \rowcolor{OursColor}
    \tabstrut\textbf{Style Aug Only} & \textbf{42.8} \\
    \rowcolor{OursColor}
    \tabstrut\textbf{Style Aug+SC} & \textbf{44.2} \\
    \bottomrule
\end{tabular}
\endgroup

\end{minipage}
\vspace{-10pt}
\end{table}

\textbf{Multi-style training.} We use alternating gradient descent (AGD) to construct training batches such that all captions in the batch have the same style (where we count SC as its own style). We use a uniformly likely weighting among all styles. Prior work uses AGD to alternate between distinct video corpora \cite{zhao2025_videoprism}; here, we alternate only on the text labels, since we have only one pretraining corpus.

\vspace{-3pt}
\subsection{Cooldown: Refinement with High-quality Data}\label{sec:method:cooldown}

Modern foundation model training recipes increasingly adopt a two-stage paradigm: a long pretraining stage over a massive, heterogeneous corpus, followed by a shorter \emph{cooldown} stage on high-quality data~\cite{gemmateam2025gemma3technicalreport, qwen2025_qwen2p5, yang2025_qwen3, grattafiori2024_llama3, olmo20252_omlo2, hu2024_minicpm, mo2025_midtrainingllms}.
We adapt this principle to video-text contrastive learning. During the pretraining stage, the model is exposed to the full mixture of synthetically captioned video-text pairs. We then withhold high-quality caption sources, e.g., human annotated captions, and reintroduce them only in a short cooldown stage of $4{,}000$ steps (\textasciitilde10 epochs over the \textasciitilde100K unique source videos), during which the learning rate is much smaller.

To validate this design, we conduct a pilot study (Fig.~\ref{fig:cooldown-pilot}) of four regimes under matched compute: (i) pretraining on the small high-quality dataset only, (ii) pretraining on the large-scale pretraining data only, (iii) a single-stage training that mixes pretraining and high-quality data, and (iv) our two-stage pretraining and cooldown recipe. Specifically, the pretraining data consists of 1M video-text pairs from InternVid~\cite{wang2024_internvid} with synthetic captions, while the high-quality data used for cooldown are 400K human-annotated video clips from~\cite{clark2026molmo2}, drawn from \textasciitilde100K unique videos.
As shown in Fig.~\ref{fig:cooldown-pilot}, the two-stage recipe substantially outperforms using the pretraining data only, but more interestingly, also outperforms single-stage training with mixed data. This confirms that \emph{when} high-quality data is presented matters as much as whether it is included at all. We therefore adopt the two-stage pretrain-cooldown training recipe.

We conduct systematic ablation studies on how the choice of caption data in the cooldown stage affects the final model performance in Sec.~\ref{sec:cooldown-exp}, where we demonstrate that the quality of captioning decides the performance gain in cooldown stage.

\vspace{-3pt}
\section{Experiments}\label{sec:experiments}

\subsection{Experimental setup}

We evaluate \method across five video understanding tasks: video-text retrieval, video classification, multiple-choice QA, captioning, and open-vocabulary QA. Zero-shot retrieval, classification, and multiple-choice QA results are collected in Table~\ref{tab:zero-shot-video-results}, which demonstrates the generalizability of our video-text encoder. We further show that \method learns a rich semantic embedding via end-to-end fine-tuned retrieval (Table~\ref{tab:retrieval_ft}) and attention-probing classification (Table~\ref{tab:attention_probing_classification}) in App.~\ref{appendix:more-experiments}. Finally, we probe its inherent video-language decoding capabilities by connecting it to a pretrained LLM, reported in Table~\ref{tab:finetuned_captioning_qa}. Per-task benchmarks and metrics are listed below.

\begin{table*}[t]
    \centering
    \caption{\textbf{Zero-shot video results.}
    (A) Video retrieval results report R@1 for text-to-video and video-to-text retrieval. All models share one 1,500-video VATEX split (App.~\ref{app:vatex}).
    (B) Video classification results report Top-1 accuracy, except Charades, which reports mAP.
    (C) Multiple-choice video QA results report accuracy on multiple-choice video QA benchmarks.
    \textit{Italics} indicate baseline results evaluated by us. The best open-model result per scale is shown in \textbf{bold} and the second-best is \underline{underlined}; proprietary results are bolded only where they exceed all open models. $^\dagger$Reranks the top-$k$ candidates with a cross-encoder.}
    \label{tab:zero-shot-video-results}
    \newsavebox{\retrievaltablebox}
    \newsavebox{\classificationtablebox}
    \newsavebox{\mcqatablebox}

    \newdimen\sidebysidegap

    \sidebysidegap=1.0em

    \sbox{\retrievaltablebox}{%
      \begingroup
      \sharedtablesetup
      \begin{tabular}{@{}l@{\hspace{4pt}}>{\centering\arraybackslash}m{1.8em}!{\color{black!20}\vrule width 0.3pt}*{14}{R}@{}}
\toprule

\cellcolor{white}
&
\cellcolor{white}
&
\multicolumn{2}{c}{\retrievalheader{ActivityNet}}
&
\multicolumn{2}{c}{\retrievalheader{DiDeMo}}
&
\multicolumn{2}{c}{\retrievalheader{LSMDC}}
&
\multicolumn{2}{c}{\retrievalheader{MSR-VTT}}
&
\multicolumn{2}{c}{\retrievalheader{MSVD}}
&
\multicolumn{2}{c}{\retrievalheader{VATEX}}
&
\multicolumn{2}{c}{\retrievalheader{YouCook2}}
\\

\cellcolor{white}\textbf{Model}
&
\cellcolor{white}Avg
&
\tvdir & \vtdir
&
\tvdir & \vtdir
&
\tvdir & \vtdir
&
\tvdir & \vtdir
&
\tvdir & \vtdir
&
\tvdir & \vtdir
&
\tvdir & \vtdir
\\

\midrule
\multicolumn{2}{@{}l!{\color{black!20}\vrule width 0.3pt}}{\emph{B Scale}} & \multicolumn{14}{l@{}}{} \\
VideoCoCa-B\,\cite{yan2023_videococa}
& \dash
& 29.6 & \dash & \dash & \dash & \dash & \dash & 31.2 & \dash
& \dash & \dash & \dash & \dash & 16.5 & \dash \\
UMT-B\,\cite{li2024_umt}
& \dash
& 35.5 & 32.8 & 41.2 & 40.8 & 19.1 & 15.7 & 35.2 & 30.3
& 42.3 & 61.9 & \dash & \dash & \dash & \dash \\
VideoPrism-B\,\cite{zhao2025_videoprism}
& 46.9
& 49.6 & 47.9 & \textit{45.7} & \textit{46.6} & \textit{21.5} & \textit{17.2} & \underline{51.4} & \underline{50.2}
& \textit{51.9} & \textit{77.3} & \textit{68.0} & \textit{82.9} & \underline{\textit{22.5}} & \underline{\textit{24.5}} \\
SigLIP2-B/16\,\cite{tschannen2025siglip}
& \dash
& 28.6 & 25.8 & \dash & \dash & \dash & \dash & 38.5 & 30.1
& 49.0 & 67.2 & \dash & \dash & \dash & \dash \\
PE$_{\text{core}}$B\,\cite{bolya2025_perceptionencoder}
& 42.1
& 39.0 & 38.4 & \textit{36.5} & \textit{36.9} & \textit{21.5} & \textit{20.0} & 47.6 & 47.3
& 50.4 & 76.7 & \textit{62.0} & \textit{81.3} & \textit{15.2} & \textit{16.9} \\
\rowcolor{OursColor}
\textbf{\methodpre-B}
& \underline{51.5}
& \underline{57.8} & \underline{52.9} & \underline{65.0} & \underline{59.3} & \underline{29.7} & \underline{28.2} & 50.1 & 49.9
& \underline{54.2} & \underline{80.0} & \underline{68.7} & \underline{86.5} & 19.5 & 19.6 \\

\rowcolor{OursColor}
\textbf{\method-B}
& \textbf{57.1}
& \textbf{66.6} & \textbf{59.3} & \textbf{70.7} & \textbf{66.1}
& \textbf{36.2} & \textbf{31.7} & \textbf{55.1} & \textbf{54.4}
& \textbf{57.3} & \textbf{81.8} & \textbf{76.1} & \textbf{89.9}
& \textbf{28.2} & \textbf{26.1} \\
\midrule

\multicolumn{2}{@{}l!{\color{black!20}\vrule width 0.3pt}}{\emph{L Scale}} & \multicolumn{14}{l@{}}{} \\
VideoCoCa-L\,\cite{yan2023_videococa}
& \dash
& 31.5 & \dash & \dash & \dash & \dash & \dash & 33.9 & \dash
& \dash & \dash & \dash & \dash & 18.9 & \dash \\
UMT-L\,\cite{li2024_umt}
& \dash
& 41.9 & 39.4 & 48.6 & 49.9 & 24.9 & 21.9 & 40.7 & 37.1
& 49.0 & 74.5 & \dash & \dash & \dash & \dash \\
VideoPrism-L\,\cite{zhao2025_videoprism}
& 49.3
& 51.3 & 49.1 & \textit{48.5} & \textit{48.5} & \textit{25.8} & \textit{19.7} & 50.1 & 50.6
& \textit{55.4} & \textit{82.4} & \textit{70.1} & \textit{84.7} & \underline{\textit{26.7}} & \underline{\textit{27.9}} \\
SigLIP2-L/16\,\cite{tschannen2025siglip}
& \dash
& 35.9 & 31.5 & \dash & \dash & \dash & \dash & 41.5 & 31.4
& 53.7 & 74.2 & \dash & \dash & \dash & \dash \\
PE$_{\text{core}}$L\,\cite{bolya2025_perceptionencoder}
& 47.5
& 46.4 & 42.1 & \textit{40.9} & \textit{42.5} & \textit{26.3} & \textit{25.0} & 50.3 & 50.1
& 57.2 & 82.4 & \textit{70.1} & \textit{85.7} & \textit{22.0} & \textit{23.8} \\
\rowcolor{OursColor}
\textbf{\methodpre-L}
& \underline{53.9}
& \underline{60.6} & \underline{52.9} & \underline{67.4} & \underline{64.9} & \underline{32.2} & \underline{28.6} & \underline{51.2} & \underline{51.9}
& \underline{57.4} & \underline{84.0} & \underline{71.3} & \underline{87.2} & 22.8 & 21.7 \\
\rowcolor{OursColor}
\textbf{\method-L}
& \textbf{59.1}
& \textbf{68.4} & \textbf{60.7} & \textbf{72.8} & \textbf{68.9} & \textbf{38.9} & \textbf{32.4} & \textbf{56.7} & \textbf{55.2} & \textbf{59.6} & \textbf{84.9} & \textbf{78.0} & \textbf{90.5} & \textbf{31.9} & \textbf{28.5} \\

\midrule

\multicolumn{2}{@{}l!{\color{black!20}\vrule width 0.3pt}}{\emph{G+ Scale}} & \multicolumn{14}{l@{}}{} \\
VideoCoCa-g\,\cite{yan2023_videococa}
& \dash
& 34.5 & 33.0 & \dash & \dash & \dash & \dash & 43.9 & 45.4
& \dash & \dash & \dash & \dash & 20.3 & \dash \\
InternVideo\,\cite{wang2022_internvideo}
& \dash
& 30.7 & 31.4 & 31.5 & 33.5 & 17.6 & 13.2 & 40.7 & 39.6
& 43.4 & 67.6 & \dash & \dash & - & - \\
InternVideo2$_{\text{s2}}$-1B$^\dagger$\,\cite{wang2024_internvideo2}
& 52.4
& 60.4 & 54.8 & 57.0 & 54.3 & 32.0 & 27.3 & 51.9 & 50.9
& 58.1 & 83.3 & \underline{\textit{78.1}} & \textit{89.7} & \textit{19.0} & \textit{17.2} \\
VideoPrism-g\,\cite{zhao2025_videoprism}
& \dash
& 52.7 & 50.3 & \dash & \dash & \dash & \dash & 52.7 & 51.7
& \dash & \dash & \dash & \dash & \dash & \dash \\
SigLIP2-g-opt\,\cite{tschannen2025siglip}
& \dash
& 38.3 & 33.4 & \dash & \dash & \dash & \dash & 43.1 & 34.2
& 55.8 & 74.6 & \dash & \dash & \dash & \dash \\
PE$_{\text{core}}$G\,\cite{bolya2025_perceptionencoder}
& 51.1
& 54.7 & 51.2 & \textit{46.6} & \textit{48.2} & \textit{28.8} & \textit{25.4} & 51.2 & 49.9
& \underline{59.7} & \underline{85.4} & \textit{72.8} & \textit{89.2} & \textit{25.1} & \underline{\textit{27.4}} \\
VL-JEPA\,\cite{chen2026_vljepa}
& \dash
& \underline{64.9} & \dash & 50.0 & \dash & \dash & \dash & 40.0 & \dash
& 49.0 & \dash & \dash & \dash & \textbf{40.4} & \dash \\
InternVideo2$_{\text{s2}}$-6B$^\dagger$\,\cite{wang2024_internvideo2}
& 54.6
& 63.2 & \underline{56.5} & 57.9 & 57.1 & 33.8 & 30.1 & \underline{55.9} & \underline{53.7}
& 59.3 & 83.1 & \textit{78.0} & \underline{\textit{90.9}} & \textit{23.2} & \textit{21.6} \\

\rowcolor{OursColor}
\textbf{\methodpre-G}
& \underline{55.2}
& 63.1 & 55.1 & \underline{67.9} & \underline{63.0} & \underline{34.4} & \underline{32.1} & 52.2 & 51.3
& 58.1 & 84.0 & 73.7 & 90.1 & 24.7 & 23.0 \\

\rowcolor{OursColor}
\textbf{\method-G}
& \textbf{61.1}
& \textbf{70.7} & \textbf{62.5} & \textbf{74.2} & \textbf{70.2}
& \textbf{40.7} & \textbf{36.5} & \textbf{57.8} & \textbf{56.1}
& \textbf{61.0} & \textbf{85.8} & \textbf{80.2} & \textbf{92.6}
& \underline{36.1} & \textbf{31.0} \\
\midrule

\proprietaryrow
\rowcolor{ProprietaryRow}
\multicolumn{2}{@{}>{\columncolor{ProprietaryRow}}l!{\color{black!20}\vrule width 0.3pt}}{\propgray{\emph{Proprietary}}}
& \multicolumn{14}{>{\columncolor{ProprietaryRow}}l@{}}{} \\

\proprietaryrow
\propgray{Gemini Emb. 2\,\cite{choi2026_geminiembedding2}}
& \propgray{\textit{53.9}}
& \propgray{\textit{56.0}} & \propgray{\textit{51.5}} & \propgray{\textit{52.0}} & \propgray{\textit{52.4}}
& \propgray{\textit{36.1}} & \propgray{\textit{30.7}} & \propgray{\textit{52.8}} & \propgray{\textit{47.8}}
& \propgray{\textit{58.4}} & \propgray{\textit{81.3}} & \propgray{\textit{76.0}} & \propgray{\textit{88.7}}
& \propgray{\textit{35.5}} & \propgray{\textit{\textbf{35.5}}} \\

\proprietaryrow
\propgray{Voyage MM 3.5\,\cite{voyage2026_multimodal3p5}}
& \propgray{\textit{42.9}}
& \propgray{\textit{51.0}} & \propgray{\textit{49.2}} & \propgray{\textit{47.0}} & \propgray{\textit{44.3}}
& \propgray{\textit{22.2}} & \propgray{\textit{21.2}} & \propgray{\textit{43.0}} & \propgray{\textit{42.4}}
& \propgray{\textit{43.2}} & \propgray{\textit{67.5}} & \propgray{\textit{58.3}} & \propgray{\textit{76.1}}
& \propgray{\textit{17.2}} & \propgray{\textit{18.6}} \\

\bottomrule
\end{tabular}
      \endgroup
    }

    \sbox{\classificationtablebox}{%
      \begingroup
      \sharedtablesetup
      \begin{tabular}{@{}l@{\hspace{4pt}}>{\centering\arraybackslash}m{1.8em}!{\color{black!20}\vrule width 0.3pt}*{6}{>{\centering\arraybackslash}m{0.62in}}@{}}
\toprule
\noalign{\vskip 0.45ex}

\cellcolor{white}
&
\cellcolor{white}
&
\multicolumn{1}{c}{\classificationheader{HMDB51}}
&
\multicolumn{1}{c}{\classificationheader{K400}}
&
\multicolumn{1}{c}{\classificationheader{UCF101}}
&
\multicolumn{1}{c}{\classificationheader{\shortstack[c]{SSv2-\\Temporal}}}
&
\multicolumn{1}{c}{\classificationheader{\shortstack[c]{SSv2-\\Events}}}
&
\multicolumn{1}{c}{\classificationheader{Charades}}
\\

\cellcolor{white}\textbf{Model}
&
\cellcolor{white}Avg
&
\cellcolor{white}Top-1
&
\cellcolor{white}Top-1
&
\cellcolor{white}Top-1
&
\cellcolor{white}Top-1
&
\cellcolor{white}Top-1
&
\cellcolor{white}mAP
\\

\midrule

\multicolumn{2}{@{}l!{\color{black!20}\vrule width 0.3pt}}{\emph{B Scale}}
& \multicolumn{6}{l@{}}{} \\

VideoPrism-B\,\cite{zhao2025_videoprism}
& 43.0
& \textit{54.5} & \underline{69.2} & \textit{77.2} & 16.1 & 11.9 & 29.2 \\
SigLIP2-B/16\,\cite{tschannen2025siglip}
& \dash
& 42.3 & 58.7 & 82.0 & \dash & \dash & \dash \\
PE$_{\text{core}}$B\,\cite{bolya2025_perceptionencoder}
& 42.2
& 48.2 & 65.6 & \underline{84.6} & \textit{20.1} & \textit{12.6} & \textit{22.1} \\
\rowcolor{OursColor}
\textbf{\methodpre-B}
& \underline{48.8}
& \underline{57.7} & 68.2 & 84.5 & \textbf{30.9} & \underline{20.8} & \underline{30.6} \\
\rowcolor{OursColor}
\textbf{\method-B}
& \textbf{50.8}
& \textbf{59.2} & \textbf{69.6} & \textbf{86.8}
& \underline{30.4} & \textbf{24.4} & \textbf{34.4} \\
\midrule

\multicolumn{2}{@{}l!{\color{black!20}\vrule width 0.3pt}}{\emph{L Scale}}
& \multicolumn{6}{l@{}}{} \\
VideoPrism-L\,\cite{zhao2025_videoprism}
& 45.7
& \textit{57.4} & \underline{72.4} & \textit{81.8} & 18.0 & 12.4 & 32.4 \\
SigLIP2-L/16\,\cite{tschannen2025siglip}
& \dash
& 49.3 & 65.3 & 86.7 & \dash & \dash & \dash \\
PE$_{\text{core}}$L\,\cite{bolya2025_perceptionencoder}
& 47.2
& 58.5 & \textbf{73.4} & 87.1 & \textit{19.7} & \textit{14.7} & \textit{29.7} \\
\rowcolor{OursColor}
\textbf{\methodpre-L}
& \underline{49.9}
& \underline{58.8} & 71.9 & \underline{87.3} & \underline{25.4} & \underline{21.9} & \underline{34.3} \\
\rowcolor{OursColor}
\textbf{\method-L}
& \textbf{52.2}
& \textbf{63.5} & 72.0  & \textbf{88.7} & \textbf{27.7} & \textbf{24.3}  & \textbf{36.7} \\
\midrule

\multicolumn{2}{@{}l!{\color{black!20}\vrule width 0.3pt}}{\emph{G+ Scale}}
& \multicolumn{6}{l@{}}{} \\

VideoCoCa-g\,\cite{yan2023_videococa}
& \dash
& 58.7 & 72.0 & 86.6 & \dash & \dash & \dash \\
VideoPrism-g\,\cite{zhao2025_videoprism}
& \dash
& \dash & 76.4 & \dash & 18.6 & 15.7 & 32.4 \\
InternVideo2$_{\text{clip}}$-1B\,\cite{wang2024_internvideo2}
& 46.5
& 53.9 & 73.1 & 88.8 & \textit{15.9} & \textit{14.3} & 32.9 \\
SigLIP2-g-opt\,\cite{tschannen2025siglip}
& \dash
& 51.8 & 69.8 & \textbf{90.7} & \dash & \dash & \dash \\
PE$_{\text{core}}$G\,\cite{bolya2025_perceptionencoder}
& 50.5
& 61.1 & \underline{76.9} & \textbf{90.7}
& \textit{24.1} & \textit{19.3}  & \textit{31.1} \\
VL-JEPA\,\cite{chen2026_vljepa}
& \dash
& \dash & 64.8 & \dash & \dash & \dash & \dash \\
InternVideo2$_{\text{clip}}$-6B\,\cite{wang2024_internvideo2}
& 47.1
& 56.7 & 72.7 & 89.5 & \textit{16.1} & \textit{12.7} & 34.6 \\
\rowcolor{OursColor}
\textbf{\methodpre-G}
& \underline{54.4}
& \underline{64.0} & 76.1 & 89.3 & \underline{32.0} & \underline{27.6} & \underline{37.3} \\
\rowcolor{OursColor}
\textbf{\method-G}
& \textbf{55.8}
& \textbf{64.8} & \textbf{77.1} & \underline{90.6}
& \textbf{32.1} & \textbf{30.2} & \textbf{40.2} \\

\midrule

\proprietaryrow
\rowcolor{ProprietaryRow}
\multicolumn{2}{@{}>{\columncolor{ProprietaryRow}}l!{\color{black!20}\vrule width 0.3pt}}{\propgray{\emph{Proprietary}}}
& \multicolumn{6}{>{\columncolor{ProprietaryRow}}l@{}}{} \\

\proprietaryrow
\propgray{Gemini Emb. 2\,\cite{choi2026_geminiembedding2}}
& \propgray{\textit{52.9}}
& \propgray{\textit{54.4}} & \propgray{\textit{76.3}} & \propgray{\textit{\textbf{93.6}}}
& \propgray{\textit{\textbf{35.5}}} & \propgray{\textit{25.7}} & \propgray{\textit{31.6}} \\

\proprietaryrow
\propgray{Voyage MM 3.5\,\cite{voyage2026_multimodal3p5}}
& \propgray{\textit{41.6}}
& \propgray{\textit{51.7}} & \propgray{\textit{57.8}} & \propgray{\textit{72.9}}
& \propgray{\textit{27.6}} & \propgray{\textit{18.2}} & \propgray{\textit{21.5}} \\

\bottomrule
\end{tabular}
      \endgroup
    }

    \sbox{\mcqatablebox}{%
      \begingroup
      \sharedtablesetup
      \begin{tabular}{@{}l@{\hspace{4pt}}>{\centering\arraybackslash}m{1.8em}!{\color{black!20}\vrule width 0.3pt}*{3}{>{\centering\arraybackslash}m{0.72in}}@{}}
\toprule
\noalign{\vskip 0.45ex}

\cellcolor{white}
&
\cellcolor{white}
&
\multicolumn{1}{c}{\classificationheader{\shortstack[c]{MSR-VTT-\\MC}}}
&
\multicolumn{1}{c}{\classificationheader{\shortstack[c]{LSMDC-\\MC}}}
&
\multicolumn{1}{c}{\classificationheader{\shortstack[c]{NExT-QA\\(ATP Hard)}}}
\\

\cellcolor{white}\textbf{Model}
&
\cellcolor{white}Avg
&
\cellcolor{white}Acc
&
\cellcolor{white}Acc
&
\cellcolor{white}Acc
\\

\midrule
\multicolumn{2}{@{}l!{\color{black!20}\vrule width 0.3pt}}{\emph{B Scale}}
& \multicolumn{3}{l@{}}{} \\

TACT-B\,\cite{bagad2023_ssv2events}
& \dash
& \dash & \dash & 27.6 \\
VideoPrism-B\,\cite{zhao2025_videoprism}
& 67.7
& \textit{\textbf{96.3}} & \textit{75.4} & 31.3 \\
\rowcolor{OursColor}
\textbf{\methodpre-B}
& \underline{70.1}
& \underline{95.6} & \underline{81.5} & \underline{33.2} \\
\rowcolor{OursColor}
\textbf{\method-B}
& \textbf{71.9}
& \textbf{96.3} & \textbf{84.7} & \textbf{34.6} \\
\midrule

\multicolumn{2}{@{}l!{\color{black!20}\vrule width 0.3pt}}{\emph{L Scale}}
& \multicolumn{3}{l@{}}{} \\
VideoPrism-L\,\cite{zhao2025_videoprism}
& 68.7
& \textit{\textbf{96.9}} & \textit{76.9} & \textit{32.4} \\
\rowcolor{OursColor}
\textbf{\methodpre-L}
& \underline{72.1}
& 95.7 & \underline{84.8} & \underline{35.8} \\
\rowcolor{OursColor}
\textbf{\method-L}
& \textbf{73.5}
& \underline{96.4} & \textbf{86.6} & \textbf{37.6} \\
\midrule

\multicolumn{2}{@{}l!{\color{black!20}\vrule width 0.3pt}}{\emph{G+ Scale}}
& \multicolumn{3}{l@{}}{} \\

VideoCoCa-g\,\cite{yan2023_videococa}
& \dash
& \dash & \dash & 25.2 \\
InternVideo\,\cite{wang2022_internvideo}
& \dash
& 93.4 & 77.3 & - \\
VideoPrism-g\,\cite{zhao2025_videoprism}
& \dash
& \dash & \dash & 32.7 \\
InternVideo2$_{\text{s2}}$-6B\,\cite{wang2024_internvideo2}
& 68.4
& 94.4 & 76.9 & \textit{34.0} \\
\rowcolor{OursColor}
\textbf{\methodpre-G}
& \underline{73.0}
& \underline{96.0} & \underline{86.4} & \underline{36.7} \\
\rowcolor{OursColor}
\textbf{\method-G}
& \textbf{74.6}
& \textbf{96.8} & \textbf{87.3} & \textbf{39.8} \\

\midrule

\proprietaryrow
\rowcolor{ProprietaryRow}
\multicolumn{2}{@{}>{\columncolor{ProprietaryRow}}l!{\color{black!20}\vrule width 0.3pt}}{\propgray{\emph{Proprietary}}}
& \multicolumn{3}{>{\columncolor{ProprietaryRow}}l@{}}{} \\

\proprietaryrow
\propgray{Gemini Emb. 2\,\cite{choi2026_geminiembedding2}}
& \propgray{\textit{71.1}}
& \propgray{\textit{95.3}} & \propgray{\textit{85.7}} & \propgray{\textit{32.4}} \\

\proprietaryrow
\propgray{Voyage MM 3.5\,\cite{voyage2026_multimodal3p5}}
& \propgray{\textit{67.4}}
& \propgray{\textit{93.1}} & \propgray{\textit{76.4}} & \propgray{\textit{32.6}} \\

\bottomrule
\end{tabular}
      \endgroup
    }

    \setcounter{megatablesubtable}{0}
    \makeatletter
    \renewcommand{\p@megatablesubtable}{\thetable}
    \makeatother

    \resizebox{\textwidth}{!}{%
      \vbox{%
        \hbox{\megatablesubtableheader{tab:retrieval}{\wd\retrievaltablebox}{Zero-Shot Retrieval (R@1)}}%
        \vskip -0.2pt
        \hbox{\usebox{\retrievaltablebox}}%
      }%
    }

    \vspace{1.0em}

    \resizebox{\textwidth}{!}{%
      \vtop{%
        \hbox{\megatablesubtableheader{tab:classification}{\wd\classificationtablebox}{Zero-Shot Classification (Top-1 \& mAP)}}%
        \vskip -0.2pt
        \hbox{\usebox{\classificationtablebox}}%
      }%
      \hspace{\sidebysidegap}%
      \vtop{%
        \hbox{\megatablesubtableheader{tab:mcqa}{\wd\mcqatablebox}{Zero-Shot Multiple-Choice QA (Acc)}}%
        \vskip -0.2pt
        \hbox{\usebox{\mcqatablebox}}%
      }%
    }

\vspace{-10pt}
\end{table*}

\begin{itemize}[leftmargin=*,itemsep=3pt,topsep=2pt,parsep=1pt]
    \item \textbf{Video-text retrieval} on ActivityNet~\cite{krishna2017_activitynet}, DiDeMo~\cite{hendricks2017_didemo}, LSMDC~\cite{torabi2016_lsmdc}, MSR-VTT~\cite{xu2016_msrvtt}, MSVD~\cite{chen2011_msvd}, VATEX~\cite{wang2020_vatex}, and YouCook2~\cite{zhou2017_youcook2}. We report R@1 for both text-to-video and video-to-text in Table~\ref{tab:retrieval} (zero-shot) and Table~\ref{tab:retrieval_ft} (fine-tuned).

    \item \textbf{Video classification} on HMDB51~\cite{kuehne2012_hmdb51}, Kinetics-400~\cite{kay2017_k400}, UCF101~\cite{soomro2012_ucf101}, the temporal/action-intensive SSv2-Temporal and SSv2-Events~\cite{sevillalara2019_ssv2temporal,bagad2023_ssv2events}, and the multi-label Charades~\cite{sigurdsson2016_charades}. Zero-shot results are in Table~\ref{tab:classification} and attention-probing results in Table~\ref{tab:attention_probing_classification}; see Appendix~\ref{appendix:classification} for details.

    \item \textbf{Multiple-choice QA} (zero-shot) on MSR-VTT-MC~\cite{xu2016_msrvtt}, LSMDC-MC~\cite{torabi2016_lsmdc}, and the temporally-focused ATP-Hard subset of NExT-QA~\cite{buch2022_ATP}. Results in Table~\ref{tab:mcqa}.

    \item \textbf{Captioning} on MSR-VTT~\cite{xu2016_msrvtt}, MSVD~\cite{chen2011_msvd}, VATEX~\cite{wang2020_vatex}, and YouCook2~\cite{zhou2017_youcook2}, reporting CIDEr.

    \item \textbf{Open-vocabulary QA} on ActivityNet-QA~\cite{yu2019activitynet}, MSR-VTT-QA~\cite{xu2017video}, MSVD-QA~\cite{xu2017video}, and NExT-QA~\cite{xiao2021next}, reporting WUPS~\cite{wu1994verb} for NExT-QA and Top-1 accuracy elsewhere.
\end{itemize}

For captioning and open-vocabulary QA, we connect our frozen \method video encoder to a pretrained Gemma-3 1B language model~\cite{gemmateam2025gemma3technicalreport} and fine-tune the LM with LoRA.

We denote the model after the initial pretraining stage as \methodpre and the final model after the cooldown stage as \method, each trained at three parameter sizes (B, L, G). We remove from our training corpus any videos that appear in either the train or validation split of the evaluation dataset. Detailed training configurations are provided in Appendix~\ref{appendix:pretraining-details}. For baselines, we report published numbers when available and otherwise evaluate public checkpoints and proprietary APIs with our pipeline, which reproduces published results (Table~\ref{tab:repro_retrieval}). On VATEX, all reported results are our own evaluations on the 1,500-video val split, with the full val split results reported in App.~\ref{app:vatex}.

\subsection{Main Results and Discussion}
\label{sec:main-results}

\textbf{\methodpre generalizes across tasks.}
As shown in Table~\ref{tab:zero-shot-video-results}, the vision encoder with only pretraining already achieves state-of-the-art zero-shot performance across video-text retrieval, video classification, and multi-choice QA, compared to both open-source and proprietary models like Gemini Embedding 2~\cite{choi2026_geminiembedding2} and Voyage Multimodal 3.5~\cite{voyage2026_multimodal3p5}.

\textbf{The training recipe drives the gains.}
We verify this with three B-scale controls (App.~\ref{app:extra-ablations}). First, the SigLIP~2 and Gemma~3 backbones alone do not explain our results: our architecture trained on the full 10M corpus with only the original InternVid captions reaches just 33.0 (single-vector) and 35.5 (multi-vector) average zero-shot retrieval R@1, below VideoPrism-B (46.9) and far below \method-B (57.1). Second, the benefit of caption coverage is not limited to the pilot scale: adding aspects improves the average over all zero-shot tasks at the 1M, 3M, and 10M data scales (at 10M, from 55.1 with vanilla captions to 59.9 for \method-B). Third, the recipe does not depend on the proprietary captioner: rerunning the entire data engine with Qwen3.5-9B on 1M videos yields nearly identical retrieval (50.3 vs.\ 50.1 R@1 after cooldown).

\textbf{Fine-tuning on language decoder tasks.}
We further evaluate the encoder by freezing it and fine-tuning Gemma
1B-IT~\cite{gemmateam2025gemma3technicalreport} with a single-layer QFormer~\cite{li2023blip} on top. As shown in Table~\ref{tab:finetuned_captioning_qa},
\method achieves the best per-section average at every scale on both
task families. The gains are particularly large on captioning, where
\method-G reaches an average CIDEr of $101.3$ compared to $92.5$ for
PE-G and $87.9$ for InternVideo2-1B. QA gains are smaller but
consistent. Across all scales, the cooldown stage further improves
over \methodpre on captioning, mirroring the trends in other tasks.

\begin{table*}[t]
\centering
\setlength{\tabcolsep}{2.0pt}
\renewcommand{\arraystretch}{1.08}
\setlength{\aboverulesep}{0pt}
\setlength{\belowrulesep}{0pt}
\caption{\textbf{Fine-tuned captioning and QA results.} For comparisons, all video encoders are frozen and connected
to a Gemma 1B language decoder via a single-layer QFormer. Only the
QFormer and LLM LoRA adapters are trained on each downstream task.
(A) Captioning benchmarks report CIDEr. (B) QA
benchmarks report accuracy. ``Avg'' denotes the per-section mean.
\textit{Italics} indicate independently reproduced values. The best result is shown in \textbf{bold} and the second-best is \underline{underlined}.}
\label{tab:finetuned_captioning_qa}

\resizebox{\textwidth}{!}{%
\begin{tabular}{@{}l!{\color{black!20}\vrule width 0.3pt}@{\hspace{2.0pt}}c*{4}{>{\centering\arraybackslash}m{0.72in}}!{\color{black!20}\vrule width 0.3pt}@{\hspace{2.0pt}}c*{4}{>{\centering\arraybackslash}m{0.72in}}@{}}
\toprule
\noalign{\vskip -0.2pt}

\cellcolor{white}
&
\cellcolor{white}
&
\multicolumn{4}{>{\columncolor{MegaTableHeaderPurple}[\dimexpr\tabcolsep+2.0pt\relax][\tabcolsep]}c!{\color{black!20}\vrule width 0.3pt}@{\hspace{2.0pt}}}{\strut\textbf{(A) Captioning (CIDEr)}}
&
\cellcolor{white}
&
\multicolumn{4}{>{\columncolor{MegaTableHeaderPurple}[\dimexpr\tabcolsep+2.0pt\relax][\dimexpr\tabcolsep+2.0pt\relax]}c}{\strut\textbf{(B) Question Answering (Top-1 \& WUPS)}}
\\

\cellcolor{white}
&
\cellcolor{white}
&
\multicolumn{1}{c}{\classificationheader{MSR-VTT}}
&
\multicolumn{1}{c}{\classificationheader{MSVD}}
&
\multicolumn{1}{c}{\classificationheader{VATEX}}
&
\multicolumn{1}{c!{\color{black!20}\vrule width 0.3pt}@{\hspace{2.0pt}}}{\classificationheader{YouCook2}}
&
\cellcolor{white}
&
\multicolumn{1}{c}{\classificationheader{\shortstack[c]{ANet-QA}}}
&
\multicolumn{1}{c}{\classificationheader{\shortstack[c]{MSR-VTT-QA}}}
&
\multicolumn{1}{c}{\classificationheader{\shortstack[c]{MSVD-QA}}}
&
\multicolumn{1}{c}{\classificationheader{\shortstack[c]{NExT-QA}}}
\\

\cellcolor{white}\textbf{Model}
&
\cellcolor{white}Avg
&
\cellcolor{white}CIDEr
&
\cellcolor{white}CIDEr
&
\cellcolor{white}CIDEr
&
\cellcolor{white}CIDEr
&
\cellcolor{white}Avg
&
\cellcolor{white}Top-1
&
\cellcolor{white}Top-1
&
\cellcolor{white}Top-1
&
\cellcolor{white}WUPS
\\

\midrule
\multicolumn{1}{@{}l!{\color{black!20}\vrule width 0.3pt}@{\hspace{2.0pt}}}{\emph{B Scale}}
& \multicolumn{5}{l!{\color{black!20}\vrule width 0.3pt}@{\hspace{2.0pt}}}{}
& \multicolumn{5}{l@{}}{} \\

VideoPrism-B\,\cite{zhao2025_videoprism}
& \emph{81.0} & \emph{53.4} & \emph{129.6} & \emph{59.2} & \emph{81.6}
& \underline{\emph{54.3}} & \textbf{\emph{56.6}} & \emph{43.7} & \underline{\emph{55.2}} & \emph{61.6} \\
PE$_{\text{core}}$B\,\cite{bolya2025_perceptionencoder}
& \emph{84.1} & \underline{\emph{61.4}} & \emph{136.4} & \emph{58.6} & \emph{79.8}
& \emph{53.0} & \emph{56.4} & \emph{42.4} & \emph{51.3} & \emph{61.7} \\
\rowcolor{OursColor}
\textbf{\methodpre-B}
& \underline{85.6} & 57.6 & \underline{138.6} & \underline{63.4} & \underline{82.9}
& 54.1 & 56.2 & \underline{44.2} & 53.9 & \underline{62.1} \\

\rowcolor{OursColor}
\textbf{\method-B}
& \textbf{88.1} & \textbf{62.1} & \textbf{138.9} & \textbf{64.8} & \textbf{86.4}
& \textbf{54.9} & \underline{56.5} & \textbf{44.5} & \textbf{55.4} & \textbf{63.0} \\

\midrule

\multicolumn{1}{@{}l!{\color{black!20}\vrule width 0.3pt}@{\hspace{2.0pt}}}{\emph{L Scale}}
& \multicolumn{5}{l!{\color{black!20}\vrule width 0.3pt}@{\hspace{2.0pt}}}{}
& \multicolumn{5}{l@{}}{} \\

VideoPrism-L\,\cite{zhao2025_videoprism}
& \emph{88.2} & \emph{63.2} & \emph{135.8} & \emph{65.6} & \emph{88.3}
& \emph{54.9} & \emph{56.2} & \emph{44.5} & \emph{56.7} & \emph{62.3} \\
PE$_{\text{core}}$L\,\cite{bolya2025_perceptionencoder}
& \emph{88.8} & \underline{\emph{66.0}} & \emph{138.5} & \emph{65.7} & \emph{85.0}
& \underline{\emph{55.2}} & \emph{56.9} & \emph{44.4} & \emph{56.8} & \textbf{\emph{62.8}} \\
\rowcolor{OursColor}
\textbf{\methodpre-L}
& \underline{94.6} & \textbf{67.2} & \underline{142.4} & \underline{69.4} & \underline{99.2}
& \textbf{55.7} & \underline{57.0} & \textbf{45.1} & \textbf{57.8} & \underline{62.7} \\

\rowcolor{OursColor}
\textbf{\method-L}
& \textbf{95.7} & 65.8 & \textbf{143.7} & \textbf{69.6} & \textbf{103.5}
& \textbf{55.7} & \textbf{57.6} & \underline{44.8} & \underline{57.6} & \textbf{62.8} \\

\midrule

\multicolumn{1}{@{}l!{\color{black!20}\vrule width 0.3pt}@{\hspace{2.0pt}}}{\emph{G+ Scale}}
& \multicolumn{5}{l!{\color{black!20}\vrule width 0.3pt}@{\hspace{2.0pt}}}{}
& \multicolumn{5}{l@{}}{} \\

InternVideo2$_{\text{s2}}$-1B\,\cite{wang2024_internvideo2}
& \emph{87.9} & \emph{67.2} & \emph{134.0} & \emph{67.2} & \emph{83.0}
& \emph{54.9} & \emph{56.8} & \emph{44.1} & \emph{56.2} & \underline{\emph{62.4}} \\
PE$_{\text{core}}$G\,\cite{bolya2025_perceptionencoder}
& \emph{92.5} & \emph{64.3} & \emph{139.2} & \emph{69.6} & \emph{96.9}
& \emph{55.5} & \emph{57.1} & \emph{44.8} & \emph{57.5} & \textbf{\emph{62.6}} \\
\rowcolor{OursColor}
\textbf{\methodpre-G}
& \underline{99.2} & \underline{69.1} & \underline{144.5} & \textbf{74.0} & \underline{109.3}
& \underline{55.8} & \underline{57.5} & \underline{45.4} & \underline{57.8} & 62.3 \\
\rowcolor{OursColor}
\textbf{\method-G}
& \textbf{101.3} & \textbf{70.9} & \textbf{147.9} & \underline{73.4} & \textbf{112.9}
& \textbf{56.0} & \textbf{57.7} & \textbf{45.5} & \textbf{58.2} & \textbf{62.6} \\

\bottomrule
\end{tabular}}
\vspace{-1pt}
\end{table*}

\textbf{Cooldown improves all tasks.} While pretraining on 10M videos with \methodpre already yields state-of-the-art zero-shot performance, the cooldown stage further improves the model performance consistently across all tasks, some by a large margin. As shown in Table~\ref{tab:zero-shot-video-results} and Fig.~\ref{fig:cooldown-error-analysis-left}, applying cooldown on the \methodpre-B model improves R@1 by 5.6 points on average in video-text retrieval, 2.0\% on average in video classification, and Top-1 accuracy by 1.8\% on multi-choice QA. Fine-tuning results on language decoder tasks are also boosted, as shown in Table~\ref{tab:finetuned_captioning_qa}, where cooldown improves 2.5 CIDEr score on average in captioning, and 0.8\% on question answering. A similar trend also holds for all tasks for \method-L and G, demonstrating \method's consistency across model scales.

\textbf{Fine-tuning and probing retains cooldown gains.}
We further evaluate \method on fine-tuning and probing settings. Table~\ref{tab:retrieval_ft} in App.~\ref{appendix:more-experiments} shows that \method establishes the new state-of-the-art end-to-end finetuning results on video-text retrieval. We also find that the performance gains of the cooldown training stage are retained after fine-tuning, and are robust across all datasets and model sizes. We further present attention probing results for video classification tasks in Table~\ref{tab:attention_probing_classification} of Appendix~\ref{appendix:more-experiments}, where we freeze the video encoder and train an attention probing adapter on the training set of each dataset, demonstrating competitive performance against prior state-of-the-art methods.

\begin{figure}[t]
    \centering
    \includegraphics[width=\linewidth]{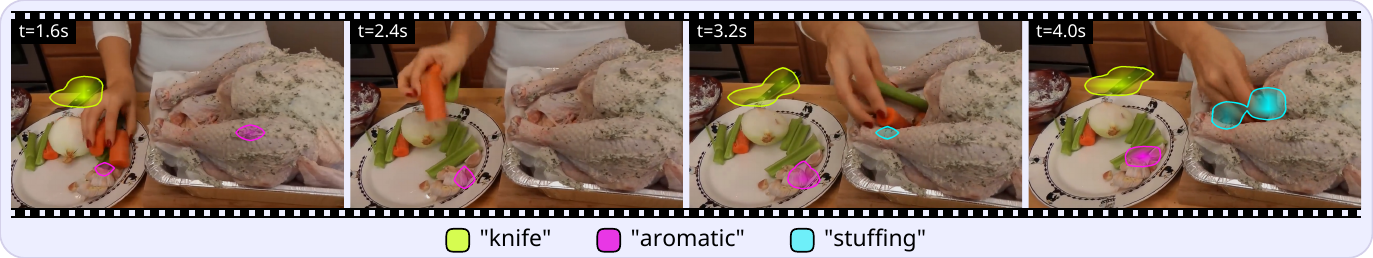}
    \caption{\textbf{Example similarity heatmap of \method's granular video-text alignment.} The heatmap is created by computing the cosine similarity between the text and the dense video token embeddings.}
    \label{fig:qualitative}
    \vspace{-8pt}
\end{figure}

\textbf{\method embeddings are qualitatively granular.} We visualize one example of granular representations learned by \method in Fig.~\ref{fig:qualitative}. \method recovers granular spatiotemporal video features of small objects in frame (``knife''), localized actions (``stuffing''), and descriptive semantic associations (``aromatic'' to describe the garlic and herbs on the turkey). More examples are in App. \ref{app:qualitative}.

\subsection{Analyzing Cooldown Performance}
\label{sec:cooldown-exp}

\textbf{Caption correctness predicts cooldown performance.}
We hypothesize that the precision in video labeling is the most crucial feature for the performance boost in cooldown training. To verify this hypothesis, we ablate the source of captions for the cooldown training dataset.

In Fig.~\ref{fig:cooldown-error-analysis-right}, $\texttt{Cap}_\texttt{H}$ denotes the short captions generated by our style augmentation scheme from long \emph{human}-annotated summaries, while $\texttt{Cap}_\texttt{S}$ are the short captions generated from synthetic long captions.
To quantify the quality of the video captions, we prompt Gemini 3.0 Flash to judge whether a caption faithfully describes a video, and output a 0/1 value for each caption-video pair. Details are provided in App.~\ref{appendix:llm-judge}.
As shown in Fig.~\ref{fig:cooldown-error-analysis-right}, $\texttt{Cap}_\texttt{H}$ has a lower error rate compared to $\texttt{Cap}_\texttt{S}$.

Based on this observation, we take a pretrained \methodpre-B model and conduct cooldown training with both caption datasets. As shown in Fig.~\ref{fig:cooldown-error-analysis-right}, using $\texttt{Cap}_\texttt{H}$ from human generated summaries significantly outperforms using $\texttt{Cap}_{\texttt{S}}$ from synthetic long captions, which validates our hypothesis that caption correctness is the dominant factor in cooldown training performance. We also validate the captioning judge with human validation (see Table~\ref{tab:human-audit} in App.~\ref{appendix:llm-judge} for more detail). Lastly, we note that even a very small but high-quality corpus suffices: even cooling down \methodpre-B on 1\% of the cooldown corpus recovers more than half of the full performance, and 10\% nearly all (see App.~\ref{app:cooldown-amount} for full analysis).

\textbf{Aspect generation increases error rates.} In contrast with our observation in large-corpus pretraining in Fig.~\ref{fig:pretraining-pilot-study} where adding more aspects per video improves performance, we find that multi-aspect captioning surprisingly \emph{hurts} the performance in the cooldown phase, as the average retrieval R@1 drops from 57.1 to 55.5.
This phenomenon is explained by our caption analyzer in Fig.~\ref{fig:cooldown-error-analysis-right}, where we find that the multi-aspect caption generation significantly increases the error rate of captioning ($\texttt{Cap}_\texttt{AH}$ in Fig.~\ref{fig:cooldown-error-analysis-right}). However, we emphasize that in \emph{all} cases, the cooldown phase strictly improves over pretraining only, and reducing the caption error rate is simply an avenue for additional refinement. Thus, \method omits aspect generation during cooldown: staging by caption fidelity (broad coverage in pretraining, where noise is tolerable, and high-fidelity captions in cooldown, where it is not) is itself the noise filter.

\subsection{Additional Ablations}

\paragraph{Backbone control at full scale.}\label{app:backbone-control}
To distinguish our recipe's performance from the pretrained SigLIP~2 and Gemma~3 backbones, we train the same B-scale architecture on the full 10M InternVid corpus with only its original captions, using a single- or multi-vector objective (Table~\ref{tab:backbone-control}). Both controls fall well below prior encoders built on older backbones, whereas the full recipe surpasses them. These results imply that the recipe, not the backbones, drives the performance of \method.

\paragraph{Caption coverage across data scales.}\label{app:scale-ablation}
We sweep the number of aspects per video (each with all four styles) at the 1M, 3M, and 10M data scales and compare with pretraining on the vanilla InternVid captions. Every run is followed by cooldown. Table~\ref{tab:scale-ablation} reports the average over all zero-shot tasks, i.e., the mean of the retrieval, classification, and multiple-choice QA averages of Table~\ref{tab:zero-shot-video-results}. Performance increases monotonically with caption coverage at every scale. The last row at 10M is \method-B.

\begin{table}[!htb]
\captionsetup{justification=raggedright,singlelinecheck=false}
\centering
\small
\begin{minipage}[t]{0.48\linewidth}
\centering
\caption{\textbf{Backbone control (10M data scale).} Average zero-shot retrieval R@1 (Table~\ref{tab:retrieval}). The controls use our architecture with the original InternVid captions only.}
\label{tab:backbone-control}
\begin{tabular}{lc}
\toprule
Model & Avg.\ R@1 \\
\midrule
Control, single-vector & 33.0 \\
Control, multi-vector & 35.5 \\
\midrule
VideoPrism-B~\citep{zhao2025_videoprism} & 46.9 \\
VideoPrism-L~\citep{zhao2025_videoprism} & 49.3 \\
InternVideo2$_{\text{s2}}$-1B~\citep{wang2024_internvideo2} & 52.4 \\
InternVideo2$_{\text{s2}}$-6B~\citep{wang2024_internvideo2} & 54.6 \\
\midrule
\methodpre-B & 51.5 \\
\method-B & 57.1 \\
\bottomrule
\end{tabular}
\end{minipage}\hfill
\begin{minipage}[t]{0.48\linewidth}
\centering
\caption{\textbf{Caption coverage across data scales.} Avg. over all zero-shot tasks after cooldown, for pretraining on vanilla captions or with an increasing number of aspects per video (each with all 4 styles). SC: sub-captioning (Sec.~\ref{sec:pretrain}).}
\label{tab:scale-ablation}
\begin{tabular}{lccc}
\toprule
Captions & 1M & 3M & 10M \\
\midrule
Vanilla & 50.0 & 51.8 & 55.1 \\
1 aspect & 51.4 & 53.5 & 55.8 \\
2 aspects & 52.8 & 54.8 & 57.7 \\
4 aspects & 54.3 & 56.4 & 58.4 \\
8 aspects & 54.9 & 57.4 & 59.5 \\
8 aspects + SC & 56.1 & 57.9 & 59.9 \\
\bottomrule
\end{tabular}
\end{minipage}
\end{table}

\begin{figure}[t]
  \centering

  \begin{minipage}[t]{0.49\textwidth}
    \vspace{0pt}%
    \centering
    \includegraphics[width=\linewidth]{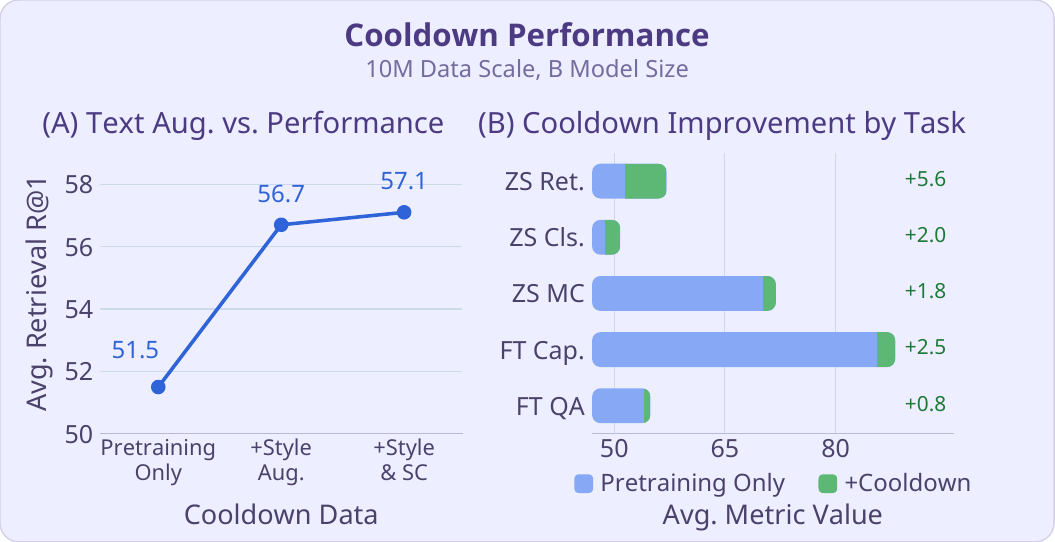}
  \end{minipage}%
  \hfill
  \begin{minipage}[t]{0.49\textwidth}
    \vspace{0pt}%
    \centering
    \includegraphics[width=\linewidth]{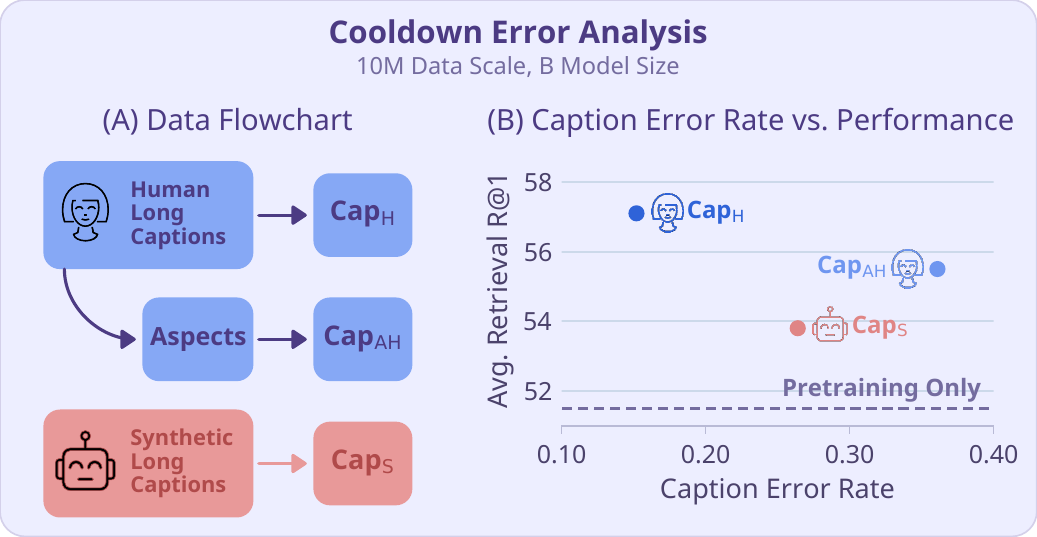}
  \end{minipage}

  \par\medskip

  \sidefigurecaption
  {fig:cooldown-error-analysis-left}
  {(left)}
  {\textbf{(A)} Stylistic augmentations and diverse subcaptions continue improving performance over pretraining only. \textbf{(B)} Cooldown improves performance on all reported tasks from tables in Sec.~\ref{sec:experiments}. High-quality \emph{stylistic} augmentations can thus improve \emph{cross-task} performance, even without or with limited explicit task-specific textual supervision.}

  \sidefigurecaption
  {fig:cooldown-error-analysis-right}
  {(right)}
  {\textbf{(A)} We test stylistic captions generated from human long captions alone (\blue{Cap${}_\text{H}$}), additionally from aspects (\blue{Cap${}_\text{AH}$}), and from synthetic long captions (\red{Cap${}_\text{S}$}). \textbf{(B)} Human captions uniformly boost performance, but adding aspects relatively \emph{hurts}, which we suspect is due to more false negatives induced by an extra LLM generation stage: for the small cooldown corpus, higher-quality data is key. Still, stylistic augmentation universally improves upon pretraining only.}
\vspace{-10pt}
\end{figure}

\section{Related Work}\label{sec:related_work}

\textbf{Contrastive vision-text pretraining.}
Contrastive learning~\citep{radford2021learning,jia2021scaling} is a dominant paradigm for pretraining vision-text encoders~\citep{zhai2023sigmoid,tschannen2025siglip}, which form the vision encoder backbone of modern VLMs~\citep{bai2025qwen3, clark2026molmo2}.
Extending this paradigm to video poses significant data challenges as high-quality video-text data is far scarcer than image-text data~\cite{xu2021videoclip}. Recent work uses a variety of mixtures:
InternVideo2~\cite{wang2024_internvideo2} uses 300M image-text and 102M video-text pairs; VideoPrism~\citep{zhao2025_videoprism} combines around 1B image-text pairs with 619M video-text pairs; and Perception Encoder~\cite{bolya2025_perceptionencoder} pairs 5.4B image-text pretraining with 22M video-text pairs.
These efforts mostly scale supervision through image and video quantity while structured textual supervision per video is comparatively less explored.

\textbf{Multi-vector representation.}
The methods above embed images/videos into one global vector, limiting fine-grained alignment between visual regions and text~\citep{yao2021filip}. An alternative is
representing inputs as \emph{sets} of vectors.
Late-interaction methods adopt this view by computing similarity via MaxSim, originally introduced for text retrieval~\citep{khattab2020colbert} and brought to image-text contrastive pretraining by FILIP~\citep{yao2021filip}. In the video domain, multi-vector representation and late interaction have so far only appeared in retrieval-stage finetuning on top of CLIP-style backbones~\citep{wang2022disentangled,fang2023uatvr,reddy2025video}. Multi-vector scoring as a video-text pretraining objective has thus far been minimally explored.

\textbf{Textual augmentation for contrastive pretraining.}
Textual augmentation has also been a complementary lever for contrastive vision-language pretraining. On the image side, this has been explored extensively, from LLM paraphrasing of existing captions~\citep{fan2023_laclip}, to VLM-grounded recaptioning that injects additional visual concepts~\citep{lai2024_veclip}, to detailed captions with sub-caption sampling as multiple positives~\citep{zheng2024_dreamlip,xiao2024_flair}, to diverse captions that complement each other~\citep{wang2024advancingmyopiaholismfully}. Video-side textual augmentation has been narrower: cleaning noisy ASR~\citep{shvetsova2024howtocaption}, paraphrasing for retrieval finetuning~\citep{wang2025dreamimprovingvideotextretrieval},  concatenating short pairs into long sequences~\citep{kim2025videocomp}, or replacing ASR with dense VLM-generated captions~\citep{wang2024_internvideo2}.

\textbf{Staged training for vision-text encoders.}
Multi-stage pretraining is common in modern vision-text encoders. SigLIP~2~\citep{tschannen2025siglip} adds self-distillation and masked-prediction losses on top of its image-text objectives during the final 20\% of training, while VideoPrism~\cite{zhao2025_videoprism} follows video-text contrastive pretraining with a video-only masked-distillation stage. Perception Encoder~\citep{bolya2025_perceptionencoder} stages by modality, scaling image-text pretraining before cooling down on a smaller video-text corpus. InternVideo2~\citep{wang2024_internvideo2} stages by both modality and objective, progressing through masked video reconstruction, crossmodal contrastive learning, and next-token prediction. Across these recipes, the dominant staging axes are
training objective and supervision modality. Our work identifies caption quality as a new staging axis for vision-text encoders, and shows it is a key driver of performance in video-text pretraining.

\section{Conclusion}\label{sec:conclusions}
We present \method, a scalable pretraining recipe for video-text encoders that learns granular multi-vector representations by increasing textual \emph{coverage} per video. The recipe has two complementary stages: a main pretraining stage that maximizes coverage via multi-vector alignment, letting different captions attach to different aspects of the video; and a \emph{cooldown} stage that shifts supervision from broad synthetic captions to higher-fidelity human-sourced dense captions under the same stylistic augmentations.
Across five video-text encoding tasks and three model scales, \method achieves state-of-the-art performance using substantially fewer training videos than prior large-scale models. Scaling textual coverage per video, paired with objectives that absorb it and a cooldown toward higher-fidelity captions, is a data-efficient and underexplored axis for video-text encoders.

There are many directions for future work. Most notably, we only experimented with two captioners (Gemini 3.0 Flash and Qwen3.5-9B), and there might be substantial headroom from designing more advanced captioning recipes. For instance, one might employ more complex training recipes (e.g., a three-stage recipe comprising high-quantity lower-quality synthetic captions, fewer high-quality synthetic captions, and finally limited but gold standard human captions). Also, using multi-vector embeddings incurs both computational and memory overhead, which may impact certain downstream applications. Studying how to mitigate this issue can also be important especially as models scale.

\textbf{Broader impacts.} Training strong video-text encoders from fewer videos reduces the need for massive video corpora, but representations learned from videos of people could be misused for profiling. Our models are not trained or evaluated for identity recognition, our caption prompts avoid personally identifying descriptions, and we do not redistribute source videos (App.~\ref{sec:broader-impacts}).

\clearpage
\newpage

\begin{ack}
This work was supported by the National Science Foundation (award \#2505096), the Caltech Rothenberg Innovation Initiative (RI$^2$), and gifts from Point72 and OpenAI. This research is supported by The Bright Initiative powered by Bright Data. Additionally, this research is supported by Cloud TPUs from Google's TPU Research Cloud (TRC), and Google Public Sector. We also thank George Barnum for help with data infrastructure. The authors declare no competing interests.
\end{ack}

\bibliographystyle{unsrtnat}
\bibliography{references}

@misc{wang2024_internvideo2,
      title={InternVideo2: Scaling Foundation Models for Multimodal Video Understanding}, 
      author={Yi Wang and Kunchang Li and Xinhao Li and Jiashuo Yu and Yinan He and Chenting Wang and Guo Chen and Baoqi Pei and Ziang Yan and Rongkun Zheng and Jilan Xu and Zun Wang and Yansong Shi and Tianxiang Jiang and Songze Li and Hongjie Zhang and Yifei Huang and Yu Qiao and Yali Wang and Limin Wang},
      year={2024},
      eprint={2403.15377},
      archivePrefix={arXiv},
      primaryClass={cs.CV},
      url={https://arxiv.org/abs/2403.15377}, 
}

@misc{zhao2025_videoprism,
      title={VideoPrism: A Foundational Visual Encoder for Video Understanding}, 
      author={Long Zhao and Nitesh B. Gundavarapu and Liangzhe Yuan and Hao Zhou and Shen Yan and Jennifer J. Sun and Luke Friedman and Rui Qian and Tobias Weyand and Yue Zhao and Rachel Hornung and Florian Schroff and Ming-Hsuan Yang and David A. Ross and Huisheng Wang and Hartwig Adam and Mikhail Sirotenko and Ting Liu and Boqing Gong},
      year={2025},
      eprint={2402.13217},
      archivePrefix={arXiv},
      primaryClass={cs.CV},
      url={https://arxiv.org/abs/2402.13217}, 
}

@misc{bolya2025_perceptionencoder,
      title={Perception Encoder: The best visual embeddings are not at the output of the network}, 
      author={Daniel Bolya and Po-Yao Huang and Peize Sun and Jang Hyun Cho and Andrea Madotto and Chen Wei and Tengyu Ma and Jiale Zhi and Jathushan Rajasegaran and Hanoona Rasheed and Junke Wang and Marco Monteiro and Hu Xu and Shiyu Dong and Nikhila Ravi and Daniel Li and Piotr Dollár and Christoph Feichtenhofer},
      year={2025},
      eprint={2504.13181},
      archivePrefix={arXiv},
      primaryClass={cs.CV},
      url={https://arxiv.org/abs/2504.13181}, 
}

@misc{chen2026_vljepa,
      title={VL-JEPA: Joint Embedding Predictive Architecture for Vision-language}, 
      author={Delong Chen and Mustafa Shukor and Theo Moutakanni and Willy Chung and Jade Yu and Tejaswi Kasarla and Yejin Bang and Allen Bolourchi and Yann LeCun and Pascale Fung},
      year={2026},
      eprint={2512.10942},
      archivePrefix={arXiv},
      primaryClass={cs.CV},
      url={https://arxiv.org/abs/2512.10942}, 
}

@misc{bardes2024_vjepa,
      title={Revisiting Feature Prediction for Learning Visual Representations from Video}, 
      author={Adrien Bardes and Quentin Garrido and Jean Ponce and Xinlei Chen and Michael Rabbat and Yann LeCun and Mahmoud Assran and Nicolas Ballas},
      year={2024},
      eprint={2404.08471},
      archivePrefix={arXiv},
      primaryClass={cs.CV},
      url={https://arxiv.org/abs/2404.08471}, 
}

@misc{assran2025_vjepa2,
      title={V-JEPA 2: Self-Supervised Video Models Enable Understanding, Prediction and Planning}, 
      author={Mido Assran and Adrien Bardes and David Fan and Quentin Garrido and Russell Howes and Mojtaba Komeili and Matthew Muckley and Ammar Rizvi and Claire Roberts and Koustuv Sinha and Artem Zholus and Sergio Arnaud and Abha Gejji and Ada Martin and Francois Robert Hogan and Daniel Dugas and Piotr Bojanowski and Vasil Khalidov and Patrick Labatut and Francisco Massa and Marc Szafraniec and Kapil Krishnakumar and Yong Li and Xiaodong Ma and Sarath Chandar and Franziska Meier and Yann LeCun and Michael Rabbat and Nicolas Ballas},
      year={2025},
      eprint={2506.09985},
      archivePrefix={arXiv},
      primaryClass={cs.AI},
      url={https://arxiv.org/abs/2506.09985}, 
}

@misc{li2024_umt,
      title={Unmasked Teacher: Towards Training-Efficient Video Foundation Models}, 
      author={Kunchang Li and Yali Wang and Yizhuo Li and Yi Wang and Yinan He and Limin Wang and Yu Qiao},
      year={2024},
      eprint={2303.16058},
      archivePrefix={arXiv},
      primaryClass={cs.CV},
      url={https://arxiv.org/abs/2303.16058}, 
}

@misc{cheng2023_vindlu,
      title={VindLU: A Recipe for Effective Video-and-Language Pretraining}, 
      author={Feng Cheng and Xizi Wang and Jie Lei and David Crandall and Mohit Bansal and Gedas Bertasius},
      year={2023},
      eprint={2212.05051},
      archivePrefix={arXiv},
      primaryClass={cs.CV},
      url={https://arxiv.org/abs/2212.05051}, 
}

@misc{choi2026_geminiembedding2,
  title        = {Gemini Embedding 2: Our First Natively Multimodal Embedding Model},
  author       = {Choi, Min and Duerig, Tom},
  year         = {2026},
  month        = mar,
  howpublished = {\url{https://blog.google/innovation-and-ai/models-and-research/gemini-models/gemini-embedding-2/}},
}

@misc{voyage2026_multimodal3p5,
  title        = {voyage-multimodal-3.5: A New Multimodal Retrieval Frontier with Video Support},
  author       = {{Voyage AI}},
  year         = {2026},
  month        = jan,
  howpublished = {\url{https://blog.voyageai.com/2026/01/15/voyage-multimodal-3-5/}},
}

@misc{yan2023_videococa,
      title={VideoCoCa: Video-Text Modeling with Zero-Shot Transfer from Contrastive Captioners}, 
      author={Shen Yan and Tao Zhu and Zirui Wang and Yuan Cao and Mi Zhang and Soham Ghosh and Yonghui Wu and Jiahui Yu},
      year={2023},
      eprint={2212.04979},
      archivePrefix={arXiv},
      primaryClass={cs.CV},
      url={https://arxiv.org/abs/2212.04979}, 
}

@article{wang2022_internvideo,
  title={InternVideo: General Video Foundation Models via Generative and Discriminative Learning},
  author={Wang, Yi and Li, Kunchang and Li, Yizhuo and He, Yinan and Huang, Bingkun and Zhao, Zhiyu and Zhang, Hongjie and Xu, Jilan and Liu, Yi and Wang, Zun and Xing, Sen and Chen, Guo and Pan, Junting and Yu, Jiashuo and Wang, Yali and Wang, Limin and Qiao, Yu},
  journal={arXiv preprint arXiv:2212.03191},
  year={2022}
}

@misc{tong2022_videomae,
      title={VideoMAE: Masked Autoencoders are Data-Efficient Learners for Self-Supervised Video Pre-Training}, 
      author={Zhan Tong and Yibing Song and Jue Wang and Limin Wang},
      year={2022},
      eprint={2203.12602},
      archivePrefix={arXiv},
      primaryClass={cs.CV},
      url={https://arxiv.org/abs/2203.12602}, 
}

@misc{miech2019_howto100m,
      title={HowTo100M: Learning a Text-Video Embedding by Watching Hundred Million Narrated Video Clips}, 
      author={Antoine Miech and Dimitri Zhukov and Jean-Baptiste Alayrac and Makarand Tapaswi and Ivan Laptev and Josef Sivic},
      year={2019},
      eprint={1906.03327},
      archivePrefix={arXiv},
      primaryClass={cs.CV},
      url={https://arxiv.org/abs/1906.03327}, 
}

@misc{chen2024_panda70m,
      title={Panda-70M: Captioning 70M Videos with Multiple Cross-Modality Teachers}, 
      author={Tsai-Shien Chen and Aliaksandr Siarohin and Willi Menapace and Ekaterina Deyneka and Hsiang-wei Chao and Byung Eun Jeon and Yuwei Fang and Hsin-Ying Lee and Jian Ren and Ming-Hsuan Yang and Sergey Tulyakov},
      year={2024},
      eprint={2402.19479},
      archivePrefix={arXiv},
      primaryClass={cs.CV},
      url={https://arxiv.org/abs/2402.19479}, 
}

@misc{zellers2021_merlot,
      title={MERLOT: Multimodal Neural Script Knowledge Models}, 
      author={Rowan Zellers and Ximing Lu and Jack Hessel and Youngjae Yu and Jae Sung Park and Jize Cao and Ali Farhadi and Yejin Choi},
      year={2021},
      eprint={2106.02636},
      archivePrefix={arXiv},
      primaryClass={cs.CV},
      url={https://arxiv.org/abs/2106.02636}, 
}

@misc{wang2024_internvid,
      title={InternVid: A Large-scale Video-Text Dataset for Multimodal Understanding and Generation}, 
      author={Yi Wang and Yinan He and Yizhuo Li and Kunchang Li and Jiashuo Yu and Xin Ma and Xinhao Li and Guo Chen and Xinyuan Chen and Yaohui Wang and Conghui He and Ping Luo and Ziwei Liu and Yali Wang and Limin Wang and Yu Qiao},
      year={2024},
      eprint={2307.06942},
      archivePrefix={arXiv},
      primaryClass={cs.CV},
      url={https://arxiv.org/abs/2307.06942}, 
}

@misc{bain2022_webvid10m,
      title={Frozen in Time: A Joint Video and Image Encoder for End-to-End Retrieval}, 
      author={Max Bain and Arsha Nagrani and Gül Varol and Andrew Zisserman},
      year={2022},
      eprint={2104.00650},
      archivePrefix={arXiv},
      primaryClass={cs.CV},
      url={https://arxiv.org/abs/2104.00650}, 
}

@misc{nan2025_openvid1m,
      title={OpenVid-1M: A Large-Scale High-Quality Dataset for Text-to-video Generation}, 
      author={Kepan Nan and Rui Xie and Penghao Zhou and Tiehan Fan and Zhenheng Yang and Zhijie Chen and Xiang Li and Jian Yang and Ying Tai},
      year={2025},
      eprint={2407.02371},
      archivePrefix={arXiv},
      primaryClass={cs.CV},
      url={https://arxiv.org/abs/2407.02371}, 
}

@misc{tan2024_vidgen1m,
      title={VidGen-1M: A Large-Scale Dataset for Text-to-video Generation}, 
      author={Zhiyu Tan and Xiaomeng Yang and Luozheng Qin and Hao Li},
      year={2024},
      eprint={2408.02629},
      archivePrefix={arXiv},
      primaryClass={cs.CV},
      url={https://arxiv.org/abs/2408.02629}, 
}

@misc{wang2025_videoufo,
      title={VideoUFO: A Million-Scale User-Focused Dataset for Text-to-Video Generation}, 
      author={Wenhao Wang and Yi Yang},
      year={2025},
      eprint={2503.01739},
      archivePrefix={arXiv},
      primaryClass={cs.CV},
      url={https://arxiv.org/abs/2503.01739}, 
}

@InProceedings{xu2016_msrvtt,
    author = {Xu, Jun and Mei, Tao and Yao, Ting and Rui, Yong},
    title = {MSR-VTT: A Large Video Description Dataset for Bridging Video and Language},
    booktitle = {Proceedings of the IEEE Conference on Computer Vision and Pattern Recognition (CVPR)},
    month = {June},
    year = {2016}
}

@inproceedings{yu2018_jsfusion,
    title={A joint sequence fusion model for video question answering and retrieval},
    author={Yu, Youngjae and Kim, Jongseok and Kim, Gunhee},
    booktitle={Proceedings of the European Conference on Computer Vision (ECCV)},
    pages={471--487},
    year={2018},
}

@article{miech2018_moee,
    title={Learning a text-video embedding from incomplete and heterogeneous data},
    author={Miech, Antoine and Laptev, Ivan and Sivic, Josef},
    journal={arXiv preprint arXiv:1804.02516},
    year={2018},
}

@article{chen2022_cleanmsrvtt,
    title={The MSR-Video to Text dataset with clean annotations},
    volume={225},
    ISSN={1077-3142},
    url={http://dx.doi.org/10.1016/j.cviu.2022.103581},
    DOI={10.1016/j.cviu.2022.103581},
    journal={Computer Vision and Image Understanding},
    publisher={Elsevier BV},
    author={Chen, Haoran and Li, Jianmin and Frintrop, Simone and Hu, Xiaolin},
    year={2022},
    month=Dec,
    pages={103581},
}

@misc{hendricks2017_didemo,
      title={Localizing Moments in Video with Natural Language}, 
      author={Lisa Anne Hendricks and Oliver Wang and Eli Shechtman and Josef Sivic and Trevor Darrell and Bryan Russell},
      year={2017},
      eprint={1708.01641},
      archivePrefix={arXiv},
      primaryClass={cs.CV},
      url={https://arxiv.org/abs/1708.01641}, 
}

@misc{krishna2017_activitynet,
      title={Dense-Captioning Events in Videos}, 
      author={Ranjay Krishna and Kenji Hata and Frederic Ren and Li Fei-Fei and Juan Carlos Niebles},
      year={2017},
      eprint={1705.00754},
      archivePrefix={arXiv},
      primaryClass={cs.CV},
      url={https://arxiv.org/abs/1705.00754}, 
}

@inproceedings{yu2019activitynet,
  title={Activitynet-qa: A dataset for understanding complex web videos via question answering},
  author={Yu, Zhou and Xu, Dejing and Yu, Jun and Yu, Ting and Zhao, Zhou and Zhuang, Yueting and Tao, Dacheng},
  booktitle={Proceedings of the AAAI conference on artificial intelligence},
  volume={33},
  number={01},
  pages={9127--9134},
  year={2019}
}

@inproceedings{chen2011_msvd,
    title = "Collecting Highly Parallel Data for Paraphrase Evaluation",
    author = "Chen, David  and
      Dolan, William",
    editor = "Lin, Dekang  and
      Matsumoto, Yuji  and
      Mihalcea, Rada",
    booktitle = "Proceedings of the 49th Annual Meeting of the Association for Computational Linguistics: Human Language Technologies",
    month = jun,
    year = "2011",
    address = "Portland, Oregon, USA",
    publisher = "Association for Computational Linguistics",
    url = "https://aclanthology.org/P11-1020/",
    pages = "190--200",
}

@article{torabi2016_lsmdc, 
    author = {Torabi, Atousa and Tandon, Niket and Sigal,Leon}, 
    title = {Learning Language-Visual Embedding for Movie Understanding with Natural-Language}, 
    journal = {arXiv:1609.08124},
    year = {2016}, 
    url = {http://arxiv.org/pdf/1609.08124v1.pdf},
}

@misc{wang2020_vatex,
      title={VATEX: A Large-Scale, High-Quality Multilingual Dataset for Video-and-Language Research}, 
      author={Xin Wang and Jiawei Wu and Junkun Chen and Lei Li and Yuan-Fang Wang and William Yang Wang},
      year={2020},
      eprint={1904.03493},
      archivePrefix={arXiv},
      primaryClass={cs.CV},
      url={https://arxiv.org/abs/1904.03493}, 
}

@misc{chen2020_hgr,
      title={Fine-grained Video-Text Retrieval with Hierarchical Graph Reasoning}, 
      author={Shizhe Chen and Yida Zhao and Qin Jin and Qi Wu},
      year={2020},
      eprint={2003.00392},
      archivePrefix={arXiv},
      primaryClass={cs.CV},
      url={https://arxiv.org/abs/2003.00392}, 
}

@misc{zhou2017_youcook2,
      title={Towards Automatic Learning of Procedures from Web Instructional Videos}, 
      author={Luowei Zhou and Chenliang Xu and Jason J. Corso},
      year={2017},
      eprint={1703.09788},
      archivePrefix={arXiv},
      primaryClass={cs.CV},
      url={https://arxiv.org/abs/1703.09788}, 
}

@inproceedings{kuehne2012_hmdb51,
    title={{HMDB}: A large video database for human motion recognition},
    author={Hildegard Kuehne and Hueihan Jhuang and Est{\'\i}baliz Garrote and Tomaso Poggio and Thomas Serre},
    booktitle={Proceedings of the IEEE International Conference on Computer Vision (ICCV)},
    pages={2556--2563},
    year={2011},
}

@misc{kay2017_k400,
      title={The Kinetics Human Action Video Dataset}, 
      author={Will Kay and Joao Carreira and Karen Simonyan and Brian Zhang and Chloe Hillier and Sudheendra Vijayanarasimhan and Fabio Viola and Tim Green and Trevor Back and Paul Natsev and Mustafa Suleyman and Andrew Zisserman},
      year={2017},
      eprint={1705.06950},
      archivePrefix={arXiv},
      primaryClass={cs.CV},
      url={https://arxiv.org/abs/1705.06950}, 
}

@misc{soomro2012_ucf101,
      title={UCF101: A Dataset of 101 Human Actions Classes From Videos in The Wild}, 
      author={Khurram Soomro and Amir Roshan Zamir and Mubarak Shah},
      year={2012},
      eprint={1212.0402},
      archivePrefix={arXiv},
      primaryClass={cs.CV},
      url={https://arxiv.org/abs/1212.0402}, 
}

@misc{sevillalara2019_ssv2temporal,
      title={Only Time Can Tell: Discovering Temporal Data for Temporal Modeling}, 
      author={Laura Sevilla-Lara and Shengxin Zha and Zhicheng Yan and Vedanuj Goswami and Matt Feiszli and Lorenzo Torresani},
      year={2019},
      eprint={1907.08340},
      archivePrefix={arXiv},
      primaryClass={cs.CV},
      url={https://arxiv.org/abs/1907.08340}, 
}

@misc{bagad2023_ssv2events,
      title={Test of Time: Instilling Video-Language Models with a Sense of Time}, 
      author={Piyush Bagad and Makarand Tapaswi and Cees G. M. Snoek},
      year={2023},
      eprint={2301.02074},
      archivePrefix={arXiv},
      primaryClass={cs.CV},
      url={https://arxiv.org/abs/2301.02074}, 
}

@misc{sigurdsson2016_charades,
      title={Hollywood in Homes: Crowdsourcing Data Collection for Activity Understanding}, 
      author={Gunnar A. Sigurdsson and Gül Varol and Xiaolong Wang and Ali Farhadi and Ivan Laptev and Abhinav Gupta},
      year={2016},
      eprint={1604.01753},
      archivePrefix={arXiv},
      primaryClass={cs.CV},
      url={https://arxiv.org/abs/1604.01753}, 
}

@misc{buch2022_ATP,
      title={Revisiting the "Video" in Video-Language Understanding}, 
      author={Shyamal Buch and Cristóbal Eyzaguirre and Adrien Gaidon and Jiajun Wu and Li Fei-Fei and Juan Carlos Niebles},
      year={2022},
      eprint={2206.01720},
      archivePrefix={arXiv},
      primaryClass={cs.CV},
      url={https://arxiv.org/abs/2206.01720}, 
}

@inproceedings{xiao2021next,
  title={Next-qa: Next phase of question-answering to explaining temporal actions},
  author={Xiao, Junbin and Shang, Xindi and Yao, Angela and Chua, Tat-Seng},
  booktitle={Proceedings of the IEEE/CVF conference on computer vision and pattern recognition},
  pages={9777--9786},
  year={2021}
}

@misc{wei2019_eda,
      title={EDA: Easy Data Augmentation Techniques for Boosting Performance on Text Classification Tasks}, 
      author={Jason Wei and Kai Zou},
      year={2019},
      eprint={1901.11196},
      archivePrefix={arXiv},
      primaryClass={cs.CL},
      url={https://arxiv.org/abs/1901.11196}, 
}

@misc{liu2024_clips,
      title={CLIPS: An Enhanced CLIP Framework for Learning with Synthetic Captions}, 
      author={Yanqing Liu and Xianhang Li and Zeyu Wang and Bingchen Zhao and Cihang Xie},
      year={2024},
      eprint={2411.16828},
      archivePrefix={arXiv},
      primaryClass={cs.CV},
      url={https://arxiv.org/abs/2411.16828}, 
}

@misc{zheng2024_dreamlip,
      title={DreamLIP: Language-Image Pre-training with Long Captions}, 
      author={Kecheng Zheng and Yifei Zhang and Wei Wu and Fan Lu and Shuailei Ma and Xin Jin and Wei Chen and Yujun Shen},
      year={2024},
      eprint={2403.17007},
      archivePrefix={arXiv},
      primaryClass={cs.CV},
      url={https://arxiv.org/abs/2403.17007}, 
}

@misc{fan2023_laclip,
      title={Improving CLIP Training with Language Rewrites}, 
      author={Lijie Fan and Dilip Krishnan and Phillip Isola and Dina Katabi and Yonglong Tian},
      year={2023},
      eprint={2305.20088},
      archivePrefix={arXiv},
      primaryClass={cs.CV},
      url={https://arxiv.org/abs/2305.20088}, 
}

@misc{lai2024_veclip,
      title={VeCLIP: Improving CLIP Training via Visual-enriched Captions}, 
      author={Zhengfeng Lai and Haotian Zhang and Bowen Zhang and Wentao Wu and Haoping Bai and Aleksei Timofeev and Xianzhi Du and Zhe Gan and Jiulong Shan and Chen-Nee Chuah and Yinfei Yang and Meng Cao},
      year={2024},
      eprint={2310.07699},
      archivePrefix={arXiv},
      primaryClass={cs.CV},
      url={https://arxiv.org/abs/2310.07699}, 
}

@misc{xiao2024_flair,
      title={FLAIR: VLM with Fine-grained Language-informed Image Representations}, 
      author={Rui Xiao and Sanghwan Kim and Mariana-Iuliana Georgescu and Zeynep Akata and Stephan Alaniz},
      year={2024},
      eprint={2412.03561},
      archivePrefix={arXiv},
      primaryClass={cs.CV},
      url={https://arxiv.org/abs/2412.03561}, 
}

@misc{wang2024advancingmyopiaholismfully,
      title={Advancing Myopia To Holism: Fully Contrastive Language-Image Pre-training}, 
      author={Haicheng Wang and Chen Ju and Weixiong Lin and Shuai Xiao and Mengting Chen and Yixuan Huang and Chang Liu and Mingshuai Yao and Jinsong Lan and Ying Chen and Qingwen Liu and Yanfeng Wang},
      year={2024},
      eprint={2412.00440},
      archivePrefix={arXiv},
      primaryClass={cs.CV},
      url={https://arxiv.org/abs/2412.00440}, 
}

@misc{zhu2024languagebindextendingvideolanguagepretraining,
      title={LanguageBind: Extending Video-Language Pretraining to N-modality by Language-based Semantic Alignment}, 
      author={Bin Zhu and Bin Lin and Munan Ning and Yang Yan and Jiaxi Cui and HongFa Wang and Yatian Pang and Wenhao Jiang and Junwu Zhang and Zongwei Li and Wancai Zhang and Zhifeng Li and Wei Liu and Li Yuan},
      year={2024},
      eprint={2310.01852},
      archivePrefix={arXiv},
      primaryClass={cs.CV},
      url={https://arxiv.org/abs/2310.01852}, 
}

@misc{wang2025dreamimprovingvideotextretrieval,
      title={DREAM: Improving Video-Text Retrieval Through Relevance-Based Augmentation Using Large Foundation Models}, 
      author={Yimu Wang and Shuai Yuan and Bo Xue and Xiangru Jian and Wei Pang and Mushi Wang and Ning Yu},
      year={2025},
      eprint={2404.05083},
      archivePrefix={arXiv},
      primaryClass={cs.CV},
      url={https://arxiv.org/abs/2404.05083}, 
}

@misc{wu2023cap4videoauxiliarycaptionstextvideo,
      title={Cap4Video: What Can Auxiliary Captions Do for Text-Video Retrieval?}, 
      author={Wenhao Wu and Haipeng Luo and Bo Fang and Jingdong Wang and Wanli Ouyang},
      year={2023},
      eprint={2301.00184},
      archivePrefix={arXiv},
      primaryClass={cs.CV},
      url={https://arxiv.org/abs/2301.00184}, 
}

@misc{chen2023vastvisionaudiosubtitletextomnimodalityfoundation,
      title={VAST: A Vision-Audio-Subtitle-Text Omni-Modality Foundation Model and Dataset}, 
      author={Sihan Chen and Handong Li and Qunbo Wang and Zijia Zhao and Mingzhen Sun and Xinxin Zhu and Jing Liu},
      year={2023},
      eprint={2305.18500},
      archivePrefix={arXiv},
      primaryClass={cs.CV},
      url={https://arxiv.org/abs/2305.18500}, 
}

@misc{liu2020_collaborativeexperts,
      title={Use What You Have: Video Retrieval Using Representations From Collaborative Experts}, 
      author={Yang Liu and Samuel Albanie and Arsha Nagrani and Andrew Zisserman},
      year={2020},
      eprint={1907.13487},
      archivePrefix={arXiv},
      primaryClass={cs.CV},
      url={https://arxiv.org/abs/1907.13487}, 
}

@misc{luo2021_clip4clip,
      title={CLIP4Clip: An Empirical Study of CLIP for End to End Video Clip Retrieval}, 
      author={Huaishao Luo and Lei Ji and Ming Zhong and Yang Chen and Wen Lei and Nan Duan and Tianrui Li},
      year={2021},
      eprint={2104.08860},
      archivePrefix={arXiv},
      primaryClass={cs.CV},
      url={https://arxiv.org/abs/2104.08860}, 
}

@inproceedings{jia2021scaling,
  title={Scaling up visual and vision-language representation learning with noisy text supervision},
  author={Jia, Chao and Yang, Yinfei and Xia, Ye and Chen, Yi-Ting and Parekh, Zarana and Pham, Hieu and Le, Quoc and Sung, Yun-Hsuan and Li, Zhen and Duerig, Tom},
  booktitle={International conference on machine learning},
  pages={4904--4916},
  year={2021},
  organization={PMLR}
}

@inproceedings{radford2021learning,
  title={Learning transferable visual models from natural language supervision},
  author={Radford, Alec and Kim, Jong Wook and Hallacy, Chris and Ramesh, Aditya and Goh, Gabriel and Agarwal, Sandhini and Sastry, Girish and Askell, Amanda and Mishkin, Pamela and Clark, Jack and others},
  booktitle={International conference on machine learning},
  pages={8748--8763},
  year={2021},
  organization={PmLR}
}

@article{tschannen2025siglip,
  title={Siglip 2: Multilingual vision-language encoders with improved semantic understanding, localization, and dense features},
  author={Tschannen, Michael and Gritsenko, Alexey and Wang, Xiao and Naeem, Muhammad Ferjad and Alabdulmohsin, Ibrahim and Parthasarathy, Nikhil and Evans, Talfan and Beyer, Lucas and Xia, Ye and Mustafa, Basil and others},
  journal={arXiv preprint arXiv:2502.14786},
  year={2025}
}

@article{clark2026molmo2,
  title={Molmo2: Open Weights and Data for Vision-Language Models with Video Understanding and Grounding},
  author={Clark, Christopher and Zhang, Jieyu and Ma, Zixian and Park, Jae Sung and Salehi, Mohammadreza and Tripathi, Rohun and Lee, Sangho and Ren, Zhongzheng and Kim, Chris Dongjoo and Yang, Yinuo and others},
  journal={arXiv preprint arXiv:2601.10611},
  year={2026}
}

@article{bai2025qwen3,
  title={Qwen3-vl technical report},
  author={Bai, Shuai and Cai, Yuxuan and Chen, Ruizhe and Chen, Keqin and Chen, Xionghui and Cheng, Zesen and Deng, Lianghao and Ding, Wei and Gao, Chang and Ge, Chunjiang and others},
  journal={arXiv preprint arXiv:2511.21631},
  year={2025}
}

@inproceedings{xu2021videoclip,
  title={Videoclip: Contrastive pre-training for zero-shot video-text understanding},
  author={Xu, Hu and Ghosh, Gargi and Huang, Po-Yao and Okhonko, Dmytro and Aghajanyan, Armen and Metze, Florian and Zettlemoyer, Luke and Feichtenhofer, Christoph},
  booktitle={Proceedings of the 2021 conference on empirical methods in natural language processing},
  pages={6787--6800},
  year={2021}
}

@inproceedings{reddy2025video,
  title={Video-colbert: Contextualized late interaction for text-to-video retrieval},
  author={Reddy, Arun and Martin, Alexander and Yang, Eugene and Yates, Andrew and Sanders, Kate and Murray, Kenton and Kriz, Reno and De Melo, Celso M and Van Durme, Benjamin and Chellappa, Rama},
  booktitle={Proceedings of the Computer Vision and Pattern Recognition Conference},
  pages={19691--19701},
  year={2025}
}

@inproceedings{khattab2020colbert,
  title={Colbert: Efficient and effective passage search via contextualized late interaction over bert},
  author={Khattab, Omar and Zaharia, Matei},
  booktitle={Proceedings of the 43rd International ACM SIGIR conference on research and development in Information Retrieval},
  pages={39--48},
  year={2020}
}

@inproceedings{santhanam2022plaid,
      title={{PLAID}: An efficient engine for late interaction retrieval},
      author={Keshav Santhanam and Omar Khattab and Christopher Potts and Matei Zaharia},
      booktitle={Proceedings of the 31st ACM International Conference on Information \& Knowledge Management},
      pages={1747--1756},
      year={2022}
}

@article{yao2021filip,
  title={Filip: Fine-grained interactive language-image pre-training},
  author={Yao, Lewei and Huang, Runhui and Hou, Lu and Lu, Guansong and Niu, Minzhe and Xu, Hang and Liang, Xiaodan and Li, Zhenguo and Jiang, Xin and Xu, Chunjing},
  journal={arXiv preprint arXiv:2111.07783},
  year={2021}
}

@article{wang2022disentangled,
  title={Disentangled representation learning for text-video retrieval},
  author={Wang, Qiang and Zhang, Yanhao and Zheng, Yun and Pan, Pan and Hua, Xian-Sheng},
  journal={arXiv preprint arXiv:2203.07111},
  year={2022}
}

@inproceedings{fang2023uatvr,
  title={Uatvr: Uncertainty-adaptive text-video retrieval},
  author={Fang, Bo and Wu, Wenhao and Liu, Chang and Zhou, Yu and Song, Yuxin and Wang, Weiping and Shu, Xiangbo and Ji, Xiangyang and Wang, Jingdong},
  booktitle={Proceedings of the IEEE/CVF international conference on computer vision},
  pages={13723--13733},
  year={2023}
}

@inproceedings{shvetsova2024howtocaption,
  title={Howtocaption: Prompting llms to transform video annotations at scale},
  author={Shvetsova, Nina and Kukleva, Anna and Hong, Xudong and Rupprecht, Christian and Schiele, Bernt and Kuehne, Hilde},
  booktitle={European Conference on Computer Vision},
  pages={1--18},
  year={2024},
  organization={Springer}
}

@inproceedings{kim2025videocomp,
  title={Videocomp: Advancing fine-grained compositional and temporal alignment in video-text models},
  author={Kim, Dahun and Piergiovanni, AJ and Mallya, Ganesh and Angelova, Anelia},
  booktitle={Proceedings of the IEEE/CVF Conference on Computer Vision and Pattern Recognition},
  pages={29060--29070},
  year={2025}
}

@misc{cheng2021_dsl,
      title={Improving Video-Text Retrieval by Multi-Stream Corpus Alignment and Dual Softmax Loss}, 
      author={Xing Cheng and Hezheng Lin and Xiangyu Wu and Fan Yang and Dong Shen},
      year={2021},
      eprint={2109.04290},
      archivePrefix={arXiv},
      primaryClass={cs.CV},
      url={https://arxiv.org/abs/2109.04290}, 
}

@misc{gemmateam2024_gemma1,
      title={Gemma: Open Models Based on Gemini Research and Technology}, 
      author={Gemma Team},
      year={2024},
      eprint={2403.08295},
      archivePrefix={arXiv},
      primaryClass={cs.CL},
      url={https://arxiv.org/abs/2403.08295}, 
}

@misc{gemmateam2025gemma3technicalreport,
      title={Gemma 3 Technical Report}, 
      author={Gemma Team},
      year={2025},
      eprint={2503.19786},
      archivePrefix={arXiv},
      primaryClass={cs.CL},
      url={https://arxiv.org/abs/2503.19786}, 
}

@misc{grattafiori2024_llama3,
      title={The Llama 3 Herd of Models}, 
      author={Aaron Grattafiori and Abhimanyu Dubey and Abhinav Jauhri and Abhinav Pandey and Abhishek Kadian and Ahmad Al-Dahle and Aiesha Letman and Akhil Mathur and Alan Schelten and Alex Vaughan and others},
      year={2024},
      eprint={2407.21783},
      archivePrefix={arXiv},
      primaryClass={cs.AI},
      url={https://arxiv.org/abs/2407.21783}, 
}

@misc{qwen2025_qwen2p5,
      title={Qwen2.5 Technical Report},
      author={Qwen Team},
      year={2025},
      eprint={2412.15115},
      archivePrefix={arXiv},
      primaryClass={cs.CL},
      url={https://arxiv.org/abs/2412.15115},
}

@misc{qwen2026_qwen3p5,
      title={{Qwen3.5}: Towards native multimodal agents},
      author={{Qwen Team}},
      month={February},
      year={2026},
      url={https://qwen.ai/blog?id=qwen3.5},
}

@misc{yang2025_qwen3,
      title={Qwen3 Technical Report}, 
      author={An Yang and Anfeng Li and Baosong Yang and Beichen Zhang and Binyuan Hui and Bo Zheng and Bowen Yu and Chang Gao and Chengen Huang and Chenxu Lv and Chujie Zheng and Dayiheng Liu and Fan Zhou and Fei Huang and Feng Hu and Hao Ge and Haoran Wei and Huan Lin and Jialong Tang and Jian Yang and Jianhong Tu and Jianwei Zhang and Jianxin Yang and Jiaxi Yang and Jing Zhou and Jingren Zhou and Junyang Lin and Kai Dang and Keqin Bao and Kexin Yang and Le Yu and Lianghao Deng and Mei Li and Mingfeng Xue and Mingze Li and Pei Zhang and Peng Wang and Qin Zhu and Rui Men and Ruize Gao and Shixuan Liu and Shuang Luo and Tianhao Li and Tianyi Tang and Wenbiao Yin and Xingzhang Ren and Xinyu Wang and Xinyu Zhang and Xuancheng Ren and Yang Fan and Yang Su and Yichang Zhang and Yinger Zhang and Yu Wan and Yuqiong Liu and Zekun Wang and Zeyu Cui and Zhenru Zhang and Zhipeng Zhou and Zihan Qiu},
      year={2025},
      eprint={2505.09388},
      archivePrefix={arXiv},
      primaryClass={cs.CL},
      url={https://arxiv.org/abs/2505.09388}, 
}

@misc{olmo20252_omlo2,
      title={2 OLMo 2 Furious}, 
      author={Team OLMo},
      year={2025},
      eprint={2501.00656},
      archivePrefix={arXiv},
      primaryClass={cs.CL},
      url={https://arxiv.org/abs/2501.00656}, 
}

@misc{hu2024_minicpm,
      title={MiniCPM: Unveiling the Potential of Small Language Models with Scalable Training Strategies}, 
      author={Shengding Hu and Yuge Tu and Xu Han and Chaoqun He and Ganqu Cui and Xiang Long and Zhi Zheng and Yewei Fang and Yuxiang Huang and Weilin Zhao and Xinrong Zhang and Zheng Leng Thai and Kaihuo Zhang and Chongyi Wang and Yuan Yao and Chenyang Zhao and Jie Zhou and Jie Cai and Zhongwu Zhai and Ning Ding and Chao Jia and Guoyang Zeng and Dahai Li and Zhiyuan Liu and Maosong Sun},
      year={2024},
      eprint={2404.06395},
      archivePrefix={arXiv},
      primaryClass={cs.CL},
      url={https://arxiv.org/abs/2404.06395}, 
}

@misc{mo2025_midtrainingllms,
      title={Mid-Training of Large Language Models: A Survey}, 
      author={Kaixiang Mo and Yuxin Shi and Weiwei Weng and Zhiqiang Zhou and Shuman Liu and Haibo Zhang and Anxiang Zeng},
      year={2025},
      eprint={2510.06826},
      archivePrefix={arXiv},
      primaryClass={cs.CL},
      url={https://arxiv.org/abs/2510.06826}, 
}

@misc{chen2023pixart,
      title={PixArt-$\alpha$: Fast Training of Diffusion Transformer for Photorealistic Text-to-Image Synthesis}, 
      author={Junsong Chen and Jincheng Yu and Chongjian Ge and Lewei Yao and Enze Xie and Yue Wu and Zhongdao Wang and James Kwok and Ping Luo and Huchuan Lu and Zhenguo Li},
      year={2023},
      eprint={2310.00426},
      archivePrefix={arXiv},
      primaryClass={cs.CV},
      url={https://arxiv.org/abs/2310.00426}, 
}

@inproceedings{zhai2023sigmoid,
  title={Sigmoid loss for language image pre-training},
  author={Zhai, Xiaohua and Mustafa, Basil and Kolesnikov, Alexander and Beyer, Lucas},
  booktitle={Proceedings of the IEEE/CVF international conference on computer vision},
  pages={11975--11986},
  year={2023}
}

@inproceedings{xu2017video,
  title={Video question answering via gradually refined attention over appearance and motion},
  author={Xu, Dejing and Zhao, Zhou and Xiao, Jun and Wu, Fei and Zhang, Hanwang and He, Xiangnan and Zhuang, Yueting},
  booktitle={Proceedings of the 25th ACM international conference on Multimedia},
  pages={1645--1653},
  year={2017}
}

@inproceedings{peebles2023scalable,
  title={Scalable diffusion models with transformers},
  author={Peebles, William and Xie, Saining},
  booktitle={Proceedings of the IEEE/CVF international conference on computer vision},
  pages={4195--4205},
  year={2023}
}

@inproceedings{karras2019style,
  title={A style-based generator architecture for generative adversarial networks},
  author={Karras, Tero and Laine, Samuli and Aila, Timo},
  booktitle={Proceedings of the IEEE/CVF conference on computer vision and pattern recognition},
  pages={4401--4410},
  year={2019}
}

@inproceedings{wu1994verb,
  title={Verb semantics and lexical selection},
  author={Wu, Zhibiao and Palmer, Martha},
  booktitle={32nd annual meeting of the association for computational linguistics},
  pages={133--138},
  year={1994}
}

@article{yuan2023videoglue,
  title={Videoglue: Video general understanding evaluation of foundation models},
  author={Yuan, Liangzhe and Gundavarapu, Nitesh Bharadwaj and Zhao, Long and Zhou, Hao and Cui, Yin and Jiang, Lu and Yang, Xuan and Jia, Menglin and Weyand, Tobias and Friedman, Luke and others},
  journal={arXiv preprint arXiv:2307.03166},
  year={2023}
}

@inproceedings{li2023blip,
  title={Blip-2: Bootstrapping language-image pre-training with frozen image encoders and large language models},
  author={Li, Junnan and Li, Dongxu and Savarese, Silvio and Hoi, Steven},
  booktitle={International conference on machine learning},
  pages={19730--19742},
  year={2023},
  organization={PMLR}
}

@article{li2022uniformerv2,
  title={Uniformerv2: Spatiotemporal learning by arming image vits with video uniformer},
  author={Li, Kunchang and Wang, Yali and He, Yinan and Li, Yizhuo and Wang, Yi and Wang, Limin and Qiao, Yu},
  journal={arXiv preprint arXiv:2211.09552},
  year={2022}
}

\newpage
\appendix

\section{Main Implementation Details}
\label{sec:appendix-main-details}
In this section, we present essential implementation details of our \method training recipe.

\subsection{Details for Granular Captions Generation}

\textbf{Aspect generation prompt.} In the pretraining stage, we generate captioning data following a three-stage process. In the first stage, we generate a dense long caption for each video. In the second stage, we extract multiple aspects from the long caption following the prompt below. In the third stage, we write a short caption for each aspect in each of several styles, using the style generation prompts presented afterwards.

\vspace{15pt}

\begin{tcolorbox}[
    colback=gray!5,
    colframe=black!70,
    arc=2mm,
    boxrule=0.5pt,
    title=\textbf{Aspect Identification Prompt},
    fonttitle=\bfseries,
    coltitle=white,
    colbacktitle=black!70,
    left=4mm, right=4mm, top=1.5mm, bottom=1.5mm,
    breakable,
]
\small
\textbf{\# Task}\\
Identify \texttt{\{\{ num\_aspects \}\}} visual aspects of the video described below.

The FIRST HALF of the aspects must be \textbf{global}: each describes the overall clip but emphasizing a different facet---e.g.\ who is doing what, what kind of activity or event it is, or where it takes place and what happens there. Global aspects may overlap with each other and with the local aspects.

The SECOND HALF must be distinct \textbf{local} aspects: specific moments, sub-actions, or subjects within the clip. These must differ from each other.

For each aspect, output a short snake\_case key (1--4 words, lowercase) that a downstream writer can rewrite into a caption. Prefer \texttt{pouring\_batter} over \texttt{pouring}, \texttt{cat\_watching\_from\_stool} over \texttt{cat}.

Return only the structured output.

\textbf{\# Example}

\textbf{\#\# Input}\\
A man in a small kitchen pours pancake batter onto a hot griddle and waits for bubbles to form before flipping each pancake. A small orange cat sits on a stool nearby and watches him. Steam rises from the griddle. He stacks the finished pancakes onto a blue plate and drizzles maple syrup over them.

\textbf{\#\# Output}
\begin{verbatim}
{"aspects": ["man_making_pancakes",
             "cooking_breakfast_in_kitchen",
             "cat_watching_from_stool",
             "drizzling_syrup_on_pancakes"]}
\end{verbatim}

\textbf{\# Long description}\\
\texttt{\{\{ summary \}\}}
\end{tcolorbox}
\vspace{15pt}

\paragraph{Style generation prompts.}
We further present the prompts for generating short captions from summaries with multiple aspects.
Here is an example of style generation prompt to generate \texttt{action} style captions.

\newpage

\begin{tcolorbox}[
    colback=gray!5,
    colframe=black!70,
    arc=2mm,
    boxrule=0.5pt,
    title=\textbf{Per-Aspect Action Style},
    fonttitle=\bfseries,
    coltitle=white,
    colbacktitle=black!70,
    left=2mm, right=2mm, top=1.5mm, bottom=1.5mm,
]
\small
\textbf{\# Task}\\
For each aspect key, write ONE action-focused caption. Every caption MUST contain an active verb of motion, change, or manipulation, never a static noun phrase.

If the key sounds static (e.g.\ \texttt{bare\_feet\_on\_dark\_floor}, \texttt{red\_bowl\_on\_counter}), look at the description to find what the subject does, where it moves, how it appears, and write about that action. If nothing happens with it, describe how it enters frame or gets revealed, but always with an active verb.

\textbf{Rules:}
\begin{itemize}[leftmargin=*, topsep=2pt, itemsep=1pt]
    \item 3--22 words. Across the set, include at least one very short (3--5 words) and one long (15+).
    \item Mix lowercase/capitalized; mix simple present, present continuous (`is/are + verb-ing' in $\sim$20\% of outputs), and bare `-ing'.
    \item Vary openings: `a man', `the woman', `a person', `someone'. Occasionally use casual nouns (`guy', `kid') but sparingly.
    \item Camera-motion verbs (`pans', `pulls back', `zooms in') are fine when camera motion \emph{is} the action.
    \item NEVER a bare noun phrase. \texttt{bare feet on dark floor} $\rightarrow$ ``bare feet pad across the dark floor''. \texttt{red bowl on counter} $\rightarrow$ ``someone sets a red bowl down on the counter''.
    \item Every caption must answer ``what is happening'', not ``what is there''.
\end{itemize}

Output as a JSON list under \texttt{captions}, each \texttt{\{key, text\}}. Returned keys must match input keys exactly.

\textbf{\# Examples}
\begin{itemize}[leftmargin=*, topsep=2pt, itemsep=0pt]
    \item balloon floats up toward the ceiling
    \item A guy sands the surface of a small wooden box with quick, even strokes.
    \item some kid waves at the puppy as it trots past
    \item camera pans across a row of parked bicycles
    \item bird lands on the railing then hops sideways
    \item He turns toward the doorway and lifts a hand to wave at someone offscreen.
    \item a car drives by, then a second car follows close behind
    \item two hands meet for a quick handshake, then release
    \item people walk across the plaza in opposite directions
    \item The guy tightens the bolts on the underside of the car one by one.
\end{itemize}

\textbf{\# Description}\\
\texttt{\{\{ summary \}\}}

\textbf{\# Aspects}\\
Each key is a snake\_case label for one visual occurrence. Use the description above to ground the caption in the actual visual content, but write \emph{only} about the aspect named by the key. Do not summarize the whole video.

\texttt{\{\% for key in aspects \%\}- \{\{ key \}\}}\\
\texttt{\{\% endfor \%\}}
\end{tcolorbox}

\subsection{Model Architecture}
\label{appendix:model-architecture}

Both encoders combine an off-the-shelf pretrained backbone with
additional trainable modules that produce a dense token sequence in a
shared contrastive space. On the visual side, a frozen
SigLIP\,2~\cite{tschannen2025siglip} image encoder is paired with a
trainable conditioned spatiotemporal ViT. On the text side, a
pretrained Gemma\,3~\cite{gemmateam2025gemma3technicalreport} backbone is followed
by a small trainable Transformer adapter. We instantiate three model
scales (base, large, giant) summarized in
Table~\ref{tab:pretraining_hparams}.

\paragraph{Video encoder.}
The video encoder is a two-stage design. First, a \emph{frozen}
pretrained SigLIP\,2 image encoder is run on each input frame and
yields a per-frame conditioning sequence at its native dimension. Second, a \emph{trainable
conditioned spatiotemporal ViT} consumes raw $1{\times}16{\times}16$
patch tokens of the full clip and is modulated, block by block, by the
per-frame conditioning via
AdaLN~\cite{peebles2023scalable,karras2019style}. To control the
parameter budget we follow PixArt-$\alpha$~\cite{chen2023pixart} and
share a single AdaLN projection across all blocks with a small
per-block offset. The ViT uses 3D RoPE for both spatial and temporal
positions. A final MLP adapter projects the spatiotemporal ViT output
into the shared contrastive space.  We ablate the design choice in Table~\ref{tab:ablations} of using AdaLN-based conditioning over alternative ways
of incorporating the SigLIP features.

\paragraph{Text encoder.}
The text encoder reuses the pretrained Gemma\,3 backbone unmodified,
keeping its default causal attention. We extract the second-to-last
hidden layer as a dense token sequence, pad each caption to a fixed
maximum length (default $64$, unless otherwise specified) with
learnable [MASK] expansion tokens, and pass the result through a
$2$-layer bidirectional Transformer adapter that produces the final
dense token embeddings in the shared contrastive space. We validate
design choices in Table~\ref{tab:ablations} of using a causal LLM backbone over a
bidirectional BERT-style encoder. We further validate the use of query expansion in Table~\ref{tab:ablations}.

\paragraph{Model sizes.}
Scaling from base to large to giant changes only the SigLIP\,2 visual
backbone (B$/16$, L$/16$, g$/16$, all at 256$\times$256 input) and the
shared contrastive dimension that tracks its native output dimension.
The conditioned spatiotemporal ViT and the Gemma\,3 text backbone keep
the same number of layers and internal dimension at every scale, with
full hyperparameters per scale reported in
Table~\ref{tab:pretraining_hparams}.

\begin{table*}[t]
\centering
\renewcommand{\arraystretch}{1.15}
\setlength{\aboverulesep}{0pt}
\setlength{\belowrulesep}{0pt}

\caption{\textbf{Pretraining hyperparameters.}
Settings shared across the Base, Large, and Giant configurations
are merged into a single multi-column cell.}
\label{tab:pretraining_hparams}

\resizebox{0.9\textwidth}{!}{%
\begin{tabular}{@{}l ccc@{}}
\toprule
 & \textbf{Base} & \textbf{Large} & \textbf{Giant} \\
\midrule

\multicolumn{4}{@{}l}{\emph{Video encoder --- image backbone (frozen)}} \\
Image encoder                     & SigLIP2-B/16-256~\cite{tschannen2025siglip}
                                  & SigLIP2-L/16-256~\cite{tschannen2025siglip}
                                  & SigLIP2-g/16-256~\cite{tschannen2025siglip} \\
Feature dim                       & $768$       & $1024$       & $1536$       \\
Parameters                        & $85.8$\,M   & $303.4$\,M   & $1.13$\,B    \\

\midrule
\multicolumn{4}{@{}l}{\emph{Video encoder --- conditioned ViT (trainable)}} \\
Input frames                      & \multicolumn{3}{c}{$8$} \\
Input resolution                  & \multicolumn{3}{c}{$256 \times 256$} \\
Patch size (T$\times$H$\times$W)  & \multicolumn{3}{c}{$1 \times 16 \times 16$} \\
Layers                            & \multicolumn{3}{c}{$8$} \\
Hidden dim                        & \multicolumn{3}{c}{$768$} \\
Attention heads                   & \multicolumn{3}{c}{$12$} \\
MLP ratio (SiGLU)                 & \multicolumn{3}{c}{$8/3$} \\
AdaLN                             & \multicolumn{3}{c}{Shared (PixArt-$\alpha$~\cite{chen2023pixart} style)} \\
QK-Norm                           & \multicolumn{3}{c}{Yes} \\
Conditioning dim                  & $768$       & $1024$      & $1536$      \\
Parameters                        & $62.0$\,M   & $64.9$\,M   & $70.3$\,M   \\

\midrule
\multicolumn{4}{@{}l}{\emph{Text encoder}} \\
Backbone                          & \multicolumn{3}{c}{Gemma3-270M~\cite{gemmateam2025gemma3technicalreport} (jointly trained)} \\
Max text length                   & \multicolumn{3}{c}{$64$} \\
Adapter type                      & \multicolumn{3}{c}{Bidirectional Transformer} \\
Adapter layers                    & \multicolumn{3}{c}{$2$} \\
Adapter hidden dim                & $768$        & $1024$       & $1536$       \\
Adapter attention heads           & $12$         & $16$         & $16$         \\
Parameters                        & $288.1$\,M   & $303.4$\,M   & $346.9$\,M   \\

\midrule
\multicolumn{4}{@{}l}{\emph{Parameter counts}} \\
Total parameters                  & $435.9$\,M   & $671.6$\,M   & $1.55$\,B    \\
Trainable parameters              & $350.0$\,M   & $368.2$\,M   & $417.2$\,M   \\

\midrule
\multicolumn{4}{@{}l}{\emph{Contrastive objective}} \\
Loss                                       & \multicolumn{3}{c}{SigLIP} \\
Positives per sample ($K_\mathrm{pos}$)    & \multicolumn{3}{c}{$8$} \\
Temperature / bias (init, learnable)       & \multicolumn{3}{c}{$0.01$ / $-10$} \\

\midrule
\multicolumn{4}{@{}l}{\emph{Optimization}} \\
Optimizer                         & \multicolumn{3}{c}{AdamW ($\beta_1{=}0.9$, $\beta_2{=}0.999$)} \\
Video encoder LR                  & \multicolumn{3}{c}{$1.0 \times 10^{-4}$} \\
Text encoder LR                   & \multicolumn{3}{c}{$1.0 \times 10^{-5}$} \\
LR schedule                       & \multicolumn{3}{c}{Linear warmup ($10{,}000$ steps) $\rightarrow$ constant} \\
Weight decay                      & \multicolumn{3}{c}{$0$} \\
Gradient clip (global norm)       & \multicolumn{3}{c}{$1.0$} \\
EMA decay                         & \multicolumn{3}{c}{$0.9999$} \\
Precision (params / compute)      & \multicolumn{3}{c}{fp32 / bf16} \\

\midrule
\multicolumn{4}{@{}l}{\emph{Training schedule}} \\
Training data                     & \multicolumn{3}{c}{InternVid-10M~\cite{wang2024_internvid}} \\
Training steps                    & \multicolumn{3}{c}{$1{,}000{,}000$} \\
Global batch size                 & \multicolumn{3}{c}{$512$} \\
Token mask (strategy / ratio)     & \multicolumn{3}{c}{Tube / $0.75$ (kept tokens: $512$)} \\

\bottomrule
\end{tabular}%
}
\end{table*}

\subsection{Pretraining Details}
\label{appendix:pretraining-details}

\paragraph{Data and supervision.}
We pretrain on the InternVid-10M dataset~\cite{wang2024_internvid},
with each clip paired with synthetic captions produced by our pipeline (Sec.~\ref{sec:pretrain}). These captions are organized into
four stylistic streams (standard, action, narrative, imperative) and a
fifth sub-caption stream that uniformly samples sentences from each
clip's synthetic long caption together with the original InternVid
short caption. The five streams are fed to the optimizer via
alternating gradient descent (AGD)~\cite{zhao2025_videoprism}, where
each training step draws a full batch from a single stream and the
five streams are visited with equal weight. Across all five
streams we apply multi-positive sampling with multiple captions (default $K=8$) per
video per step, with the choice validated in Table~\ref{tab:ablations}.

\paragraph{Objective.}
Each batch is scored by the multi-vector mean-max similarity in Eq.~\ref{eq:meanmax} and
trained with the SigLIP sigmoid contrastive
loss~\cite{zhai2023sigmoid}, which treats each (text, video) pair in
the batch as an independent binary classification problem. A sigmoid
is applied to the scaled similarity of every pair, with positive
labels for matched pairs and negative labels for all others. The
per-pair logits use a learned temperature and bias that are optimized
end-to-end. Under multi-positive batching, each video contributes $K$
positive pairs (one per sampled caption) and the remaining in-batch
pairs serve as negatives, providing a significant convergence speedup
validated in Table~\ref{tab:ablations}.

\paragraph{Training schedule.}
To reduce the per-step compute of the spatiotemporal ViT we apply
tube masking with ratio $0.75$ at training time, dropping three
quarters of the video patches and their corresponding SigLIP
conditioning features before they enter the trainable ViT. The frozen
SigLIP image encoder always sees the full frames, and only the tokens
entering the spatiotemporal ViT are masked. At evaluation we disable
the mask and use the full token set. We find this train-eval mismatch
has minimal effect on downstream performance while substantially
shrinking training cost, validated in Table~\ref{tab:ablations}.
Pretraining uses a constant learning rate, deliberately leaving the
learning-rate decay to the subsequent cooldown stage of
Sec.~\ref{sec:method:cooldown}. All other optimizer hyperparameters are reported in Table~\ref{tab:pretraining_hparams}.

\paragraph{Compute.}\label{sec:compute-details} To train our largest model \method-G, we run our experiment on TPUv4-128 for a week.

\clearpage
\subsection{Cooldown Training Details}
\label{appendix:cooldown-details}
After pretraining on a large corpus of video-text pairs with diverse, high-coverage synthetic captions, we cool down the model on a small held-out set of high-quality human-annotated video-text pairs.

\textbf{Hyperparameters.} In the cooldown stage, we take the pretrained video-text model from \methodpre, and train it for $4{,}000$ steps (\textasciitilde10 epochs over the \textasciitilde100K unique source videos of the cooldown corpus). Since we do not apply multi-aspect training in cooldown phase, we use the single positive contrastive loss for cooldown training. All other hyperparameters are reported in Table~\ref{tab:cooldown_hparams}.
\begin{table*}[h]
\centering
\renewcommand{\arraystretch}{1.15}
\setlength{\aboverulesep}{0pt}
\setlength{\belowrulesep}{0pt}

\caption{\textbf{Cooldown hyperparameters.}
Architecture is unchanged from pretraining (Tab.~\ref{tab:pretraining_hparams}) and the following are
overridden. The run starts from the EMA weights of pretraining.}
\label{tab:cooldown_hparams}

\resizebox{0.6\textwidth}{!}{%
\begin{tabular}{@{}l c@{}}
\toprule
\multicolumn{2}{@{}l}{\emph{Contrastive objective}} \\
Loss                                       & SigLIP \\
Positives per sample ($K_\mathrm{pos}$)    & $1$ \\
Temperature / bias (init, learnable)       & inherited from pretraining \\

\midrule
\multicolumn{2}{@{}l}{\emph{Optimization}} \\
Optimizer                         & AdamW ($\beta_1{=}0.9$, $\beta_2{=}0.999$) \\
Video encoder LR                  & $3.0 \times 10^{-6}$ \\
Text encoder LR                   & $3.0 \times 10^{-7}$ \\
Weight decay                      & $0$ \\
Gradient clip (global norm)       & $1.0$ \\
EMA decay                         & Disabled \\
Precision (params / compute)      & fp32 / bf16 \\

\midrule
\multicolumn{2}{@{}l}{\emph{Training schedule}} \\
Training data                     & Molmo2-cap~\cite{clark2026molmo2} \\
Training steps                    & $4{,}000$ \\
Global batch size                 & $256$ \\
Token mask (strategy / ratio)     & Tube / $0.75$ (kept tokens: $512$) \\

\bottomrule
\end{tabular}%
}
\end{table*}

\textbf{Dataset.}
We leverage the high-quality human annotated video-text data from Molmo2~\cite{clark2026molmo2}, which contains about 100k unique videos, yielding 400k video clips.
To accommodate long human annotations for contrastive learning, we apply the style generation process as in the initial pretraining stage, and generate short captions of four styles, including standard, action, imperative, and narrative styles. Moreover, to fully utilize the high-quality human annotations, we generate short and long variations for each of the four styles. We present an example of generating styles directly from high-quality human annotated summaries here:

\begin{tcolorbox}[
    colback=gray!5,
    colframe=black!70,
    arc=2mm,
    boxrule=0.5pt,
    title=\textbf{Action Style - Short (Cooldown)},
    fonttitle=\bfseries,
    coltitle=white,
    colbacktitle=black!70,
    left=2mm, right=2mm, top=1.5mm, bottom=1.5mm,
    breakable,
]
\small
Rewrite the following long video description as a single short caption in the following style:
\begin{itemize}[leftmargin=*, topsep=2pt, itemsep=1pt]
    \item One sentence, 6--12 words.
    \item All lowercase, no ending punctuation.
    \item Mix simple present and `is/are' present continuous.
    \item Pronouns (`he', `she', `his', `her', `they') are allowed.
    \item ONE main action per sentence. NEVER use `while', `as', or `before' to chain a second clause.
    \item Do not mention color or clothing; mention them only when they are clearly the most distinctive visual feature.
    \item Do NOT name specific people, brands, or places.
    \item Use loose, slightly casual phrasing like real human annotators.
\end{itemize}

Output ONLY the caption text on a single line, nothing else.

\textbf{Description:}\\
\texttt{\{\{ summary \}\}}
\end{tcolorbox}

\subsection{Data Engine Cost}
\label{app:data-engine-cost}

\paragraph{Calls per video.} The 32 captions per pretraining video come from only six calls: one video-conditioned VLM call for the dense long caption, one text-only call that emits all 8 aspect keys jointly (which also keeps the aspects diverse), and four text-only calls, one per style, that each caption all 8 aspects at once. Only the first call processes video tokens, so going from 1 to 32 captions per video adds only a small number of text-only decoding tokens.

\paragraph{Total cost.} Since the FLOPs of a proprietary API cannot be measured, we estimate them with an open-source reproduction of the same pipeline using Qwen3.5-9B (App.~\ref{app:open-captioner}). Captioning the 10M-video corpus takes about as much compute as one pretraining run of \method-G (Table~\ref{tab:data-engine-cost}). In monetary terms, the Gemini API calls cost about \$50K, roughly $0.7\times$ the \textasciitilde\$69K of one \method-G pretraining run (TPU v4-128 for one week at the on-demand list price; App.~\ref{appendix:pretraining-details}). This cost is paid only once, and the captions can be reused at no further cost.

\begin{table}[h]
\centering
\small
\caption{\textbf{Cost of the data engine versus pretraining.} Data-engine FLOPs for the 10M-video corpus are estimated with an open-source reproduction of the pipeline (Qwen3.5-9B).}
\label{tab:data-engine-cost}
\begin{tabular}{lcc}
\toprule
 & Data engine (10M videos) & \method-G pretraining \\
\midrule
Compute (FLOPs) & $8{\times}10^{20}$ & $7.5{\times}10^{20}$ \\
Monetary cost & \textasciitilde\$50K (Gemini API) & \textasciitilde\$69K (TPU v4-128, one week) \\
\bottomrule
\end{tabular}
\end{table}

\paragraph{Comparison with prior corpora.} Prior large-scale video-text encoders also rely on large volumes of machine-generated or weak text, or on costly human annotation (Table~\ref{tab:caption-sources}). In contrast, \method collects no new human annotations for training.

\begin{table}[h]
\centering
\small
\caption{\textbf{Video-text supervision of large-scale video-text encoders,} as reported by each work. VideoPrism's weak text comprises ASR transcripts, metadata, and generated captions.}
\label{tab:caption-sources}
\begin{tabular}{lcc}
\toprule
Model & Machine-generated / weak text & Human-annotated text \\
\midrule
VideoPrism~\citep{zhao2025_videoprism} & 582M clips & 36M clips \\
InternVideo2~\citep{wang2024_internvideo2} & \textasciitilde100M clips & -- \\
Perception Encoder~\citep{bolya2025_perceptionencoder} & 22M videos & 120K (human-refined) \\
\method (ours) & 10M videos & 400K clips (Molmo2-Cap) \\
\bottomrule
\end{tabular}
\end{table}

\clearpage
\newpage
\section{Evaluation Protocols}
\label{sec:appendix-evaluation}
\subsection{Video-Text Retrieval Evaluation Details}
\label{app:vtr_datasets}
This appendix clarifies the evaluation settings used in this work for video-text retrieval and compares them to prior works. Many such settings for video-text retrieval evaluation in the community have not been standardized. While there are many reasons for this which we discuss below, this poses a few major challenges for reproducibility and/or fair comparison.

\textbf{Video Source Data.} Most of the evaluation datasets used in this paper do not release the source videos in compliance with YouTube's terms of service. As a result, researchers may have slightly different versions of the videos with different resolutions, encodings, and so on.

\textbf{Evaluation Dataset Splits.} Many evaluation datasets have multiple split conventions for evaluation, and it is often ambiguous which split is used in prior works.

\textbf{Evaluation Hyperparameters.} Different works may use different values of key hyperparameters (such as the number of frames to subsample from each video, the frame selection process, etc.).

\textbf{Text Pre-processing.} Many prior methods from the literature canonicalize texts prior to encoding. However, the canonicalization process used differs from work to work, and different processes may be employed on a dataset-to-dataset level.

\textbf{Reranking.} Some works explicitly utilize \emph{re-ranking} methods such as video-text matching \cite{cheng2023_vindlu} or cross-modal rescoring methods such as the dual softmax loss \cite{cheng2021_dsl}. Typically, these methods provide a retrieval-specific performance boost which makes it challenging to compare to works which do not utilize these methods.

For all datasets, our work uses the following standard settings unless otherwise stated below:
\begin{table}[H]
    \centering
    \caption{Universal Evaluation Parameters.}
    \label{tab:universal_eval_parameters}
    \begin{tabular}{ll}
        \toprule
        \textbf{Parameter} & \textbf{Setting} \\
        \midrule
        Number of Frames & 16 \\
        Frame Sampling Method & Maximum Stride \\
        Reranking & None \\
        \bottomrule
    \end{tabular}
\end{table}
Below, we give short summaries of each retrieval dataset and describe any dataset-specific evaluation settings. We then explain how we verified any reproduced results for VideoPrism and InternVideo2.

\subsubsection{Dataset-Specific Details and Conventions}
First, we clarify key details of the video-text retrieval evaluation datasets considered in this work.

\paragraph{MSR-VTT \cite{xu2016_msrvtt}.} The MSR-VTT dataset consists of 10000 total videos between 10 and 30 seconds long totaling 41.2 hours. Each video is annotated with 20 short human-generated captions which succinctly describe the video at a coarse level of detail.

Historically, the video-text retrieval community has considered 3 different evaluation splits for MSR-VTT:
\begin{itemize}[leftmargin=*]
    \item the original \citep{xu2016_msrvtt} test split, which consists of 2990 videos;
    \item the JSFusion \citep{yu2018_jsfusion} test split, which consists of 1000 videos; and
    \item the MoEE \citep{miech2018_moee} test split, which consists of a different set of 1000 videos.
\end{itemize}
Most recent works evaluate on the JSFusion split \cite{wang2024_internvideo2, zhao2025_videoprism, li2024_umt, chen2023vastvisionaudiosubtitletextomnimodalityfoundation, zhu2024languagebindextendingvideolanguagepretraining}, a convention which we follow.

In the t2v direction, the correspondence between the input text and ground truth video is clear. However, since each video has 20 captions, the v2t direction is ambiguous. To resolve this, the community standard is to fix one specific caption per test video. The specific correspondence we use is the one introduced by JSFusion, which can be found at \href{https://huggingface.co/datasets/friedrichor/MSR-VTT/blob/main/raw_data/MSRVTT_JSFUSION_test.csv}{\blue{[this link]}}\footnote{Full URL: \url{https://huggingface.co/datasets/friedrichor/MSR-VTT/blob/main/raw_data/MSRVTT_JSFUSION_test.csv}}.

We remark that there is some mislabeling in the MSR-VTT dataset in the form of captions that are taken from the wrong video, or clearly incorrect textual labels. Despite this, since nearly every major video-text retrieval work was evaluated on the same labels for the last decade, we simply accept these errors as a part of the evaluation. The poor data quality has been noted in many prior works, with some even producing ``clean'' versions of the dataset \cite{chen2022_cleanmsrvtt}.

\paragraph{DiDeMo \cite{hendricks2017_didemo}.} The DiDeMo dataset consists of 10464 total videos up to 30 seconds in length. Each video has a different number of corresponding captions (about 4 on average). Each video is partitioned into coarse buckets of 5 seconds, and the captions are each labeled with a start and end bucket, which describes the interval in the video that the captions describe.

DiDeMo is most commonly used to test \emph{paragraph retrieval} \cite{liu2020_collaborativeexperts, luo2021_clip4clip}: all captions in the test set (1004 video-text pairs in total) are concatenated together into a single paragraph and matched with the corresponding video in its entirety \emph{up to 30 seconds}, which is then used for video-text retrieval.

The standard concatenation procedure is to take all the captions corresponding to a video and simply join them together with a space to form the target paragraph\footnote{We follow the implementation from InternVideo2: \url{https://github.com/OpenGVLab/InternVideo/blob/4a8a5680f3c064cfb6283e0dff2a947cbae6ba43/InternVideo2/multi_modality/dataset/ret_dataset.py\#L388-L393} \cite{wang2024_internvideo2}}. The resulting concatenated paragraph is not unique, because captions can be concatenated in different orders. One way to concatenate the paragraphs is by ordering them by the presented order from the original json as in \href{https://huggingface.co/datasets/VLM2Vec/DiDeMo}{\blue{[this link]}}\footnote{Full URL: \url{https://huggingface.co/datasets/VLM2Vec/DiDeMo}}. However, another common concatenation is the VindLU split \cite{cheng2023_vindlu} found in \href{https://drive.google.com/drive/folders/12bC7WotvwyTG4pVvYeU4iZzmBLP1-6d9}{\blue{[this link]}}\footnote{Full URL: \url{https://drive.google.com/drive/folders/12bC7WotvwyTG4pVvYeU4iZzmBLP1-6d9}} (which many works, like UMT or InternVideo2 use \cite{li2024_umt, wang2024_internvideo2}).

We remark that the VindLU test split only uses 1003/1004 of the original test videos. In our evaluations, we use the VindLU split for comparison. For the missing video, we use the concatenation procedure from the non-VindLU split.

\paragraph{ActivityNet \cite{krishna2017_activitynet}.} The ActivityNet Captions dataset contains 19811 total videos, which are on average about 3 minutes long. Each video is accompanied by several long captions (usually 3 or more).

The most common evaluation split used for ActivityNet is the ``val1'' split \cite{liu2020_collaborativeexperts}, which consists of 4917 video-text pairs. Most commonly, prior works concatenate the captions in the order presented in the original source json file (this is the approach taken by CLIP4Clip and Cap4Video \cite{luo2021_clip4clip, wu2023cap4videoauxiliarycaptionstextvideo}). While the caption lengths of ActivityNet have a long-tail distribution, we truncate captions to a maximum length of 64 tokens at evaluation time.

\paragraph{MSVD \cite{chen2011_msvd}.} The MSVD dataset contains 1970 videos, each with about 40 short captions. The videos widely vary in duration, but are all under 1 minute.

Unlike the previously-discussed benchmarks, MSVD is evaluated by the community ``optimistically'' in the v2t direction. That is, the similarity is computed between each video and \emph{every} one of its captions. Then, the \emph{best} matching caption is used as the target when computing metrics like \verb|R@k| (as described in \cite{liu2020_collaborativeexperts}).

\paragraph{LSMDC \cite{torabi2016_lsmdc}.} The LSMDC dataset contains 128118 clips from 204 movies. The average clip length is 4 seconds. For video retrieval, the split used by the community is the ``challenge 1000'' split, which contains a 1000-video subset, each corresponding to exactly 1 caption.

\paragraph{VATEX \cite{wang2020_vatex}.}\label{app:vatex} The VATEX dataset contains 34991 10 second clips, each accompanied by exactly 10 English and 10 Chinese captions.

While there is a test split, most of the videos are no longer widely available. Thus, the standard evaluation dataset is the val split, which has 3000 videos. However, there are two disjoint validation subsets that are also commonly used, each with 1500 videos, introduced by \citet{chen2020_hgr}. In prior works, this amounts to three distinct validation settings:
\begin{itemize}[leftmargin=*]
    \item the val1 split, which has the first 1500 videos;
    \item the val2 split, which has the next 1500 videos; and
    \item the val split, which contains all 3000 val videos.
\end{itemize}
Except in Tables~\ref{tab:repro_retrieval} and~\ref{tab:vatex-full}, all of our VATEX results (zero-shot and fine-tuned retrieval, and captioning) use the val1 split, which sped up our evaluations. To compare all models on the same split, every baseline VATEX result in Table~\ref{tab:retrieval} is our own evaluation on val1, using public checkpoints or APIs (for InternVideo2, its official 8-frame evaluation with reranking). VideoCoCa-g and VideoPrism-g have no public checkpoint and InternVideo was not re-evaluated, so their VATEX entries there are left empty. For reference, Table~\ref{tab:vatex-full} reports zero-shot results on the full 3000-video val split, the split of the published baseline results, and Table~\ref{tab:repro_retrieval} compares our reproductions on this split with the published values. We emphasize that the choice of split does not change the conclusions of this work. As on val1, \method is the best model at every scale on the full split, while \methodpre-G trails InternVideo2.

Like MSVD, the evaluation for VATEX is ``optimistic'' in the v2t direction, meaning that every single video-text correspondence is computed and the lowest rank correspondence is the chosen one per video.

One val1 video is missing from our copy of VATEX. When we evaluate baselines, we skip it (1499 videos on val1 and 2999 on the full split). When we evaluate our models, we replace it with a blank video, which, if anything, slightly decreases our performance marginally.

\paragraph{YouCook2 \cite{zhou2017_youcook2}.} The YouCook2 dataset contains 2000 instructional videos of cooking. Each video is divided into clips that depict individual steps for each recipe, totaling around 15400 clips that are 20 seconds long on average.

Since the test set labels are private, evaluation is done on the val split, which contains 3492 unique clip-caption pairs. All clips are treated as individual segments in the evaluation dataset, which makes the YouCook2 dataset challenging, since there are many hard negatives. Since the videos and captions are one-to-one, the t2v and v2t evaluation protocols are obvious.

\subsubsection{Reproduced Results}

We reproduce results from VideoPrism \cite{zhao2025_videoprism} and InternVideo2 \cite{wang2024_internvideo2} on our evaluation stack to ensure correctness of the values reported in Table \ref{tab:retrieval}. In most cases, we reproduced the publicly reported values fairly closely with the following caveats:
\begin{itemize}[leftmargin=*]
    \item while VideoPrism reports base and giant results in the main paper, only base and \emph{large} models were publicly released, with slightly worse performance as reported in their \href{https://github.com/google-deepmind/videoprism}{\blue{[GitHub]}}\footnote{Full URL: \url{https://github.com/google-deepmind/videoprism}}. Since no public giant model was released, we \emph{cannot reproduce that result}; for the same reason, VideoPrism-B's VATEX entry in Table~\ref{tab:retrieval} comes from the public checkpoint, and VideoPrism-g has none.
    \item the retrieval results for InternVideo2 are reported using the 6B video, text, \emph{and audio} model. For fair comparison, we reproduced their results \emph{without} audio\footnote{The correct checkpoint to use is found at the URL \url{https://huggingface.co/OpenGVLab/InternVideo2-Stage2_6B-224p-f4}, as evidenced by multiple issues on the official GitHub: \href{https://github.com/OpenGVLab/InternVideo/issues/250}{\blue{[\#250]}}, \href{https://github.com/OpenGVLab/InternVideo/issues/237}{\blue{[\#237]}}, \emph{not} the checkpoint called \texttt{InternVideo2-Stage2\_6B}}. Nevertheless, in Table \ref{tab:retrieval}, whenever applicable, we report their 6B results \emph{with} audio, except on VATEX, where we evaluate the public checkpoint without audio on val1.
\end{itemize}

\begin{table}[h!]
\centering
\caption{Reproduced zero-shot video retrieval results (R@1). Whenever a value from the original work is available, the delta of our result with respect to the original is shown in parentheses; for VideoPrism, the original values are those reported for the public checkpoints on GitHub. VATEX uses the full 3000-video val split (App.~\ref{app:vatex}).}
\label{tab:repro_retrieval}
\resizebox{\textwidth}{!}{%
\begin{tabular}{lcccccccccccccccc}
\toprule
\multirow{2}{*}{\textbf{Model}} & \multicolumn{2}{c}{\textbf{ANET}} & \multicolumn{2}{c}{\textbf{DIDEMO}} & \multicolumn{2}{c}{\textbf{LSMDC}} & \multicolumn{2}{c}{\textbf{MSRVTT}} & \multicolumn{2}{c}{\textbf{MSVD}} & \multicolumn{2}{c}{\textbf{VATEX}} & \multicolumn{2}{c}{\textbf{YC2}} & \multicolumn{2}{c}{\textbf{CaReBench}}\\
\cmidrule(lr){2-3} \cmidrule(lr){4-5} \cmidrule(lr){6-7} \cmidrule(lr){8-9} \cmidrule(lr){10-11} \cmidrule(lr){12-13} \cmidrule(lr){14-15} \cmidrule(lr){16-17}
 & T2V & V2T & T2V & V2T & T2V & V2T & T2V & V2T & T2V & V2T & T2V & V2T & T2V & V2T & T2V & V2T  \\
\midrule
\multicolumn{17}{l}{\textbf{VideoPrism}} \\
VP-B (Public) & 47.3 \red{(-1.5)} & 45.2 \red{(-2.7)} & 45.7 & 46.6 & 21.5 & 17.2 & 49.4 \red{(-0.7)} & 48.5 \red{(-1.3)} & 56.3 & 84.5 & 57.4 \blue{(+1.2)} & 76.1 \blue{(+3.0)} & 22.5 & 24.5 & 64.8 & 59.3 \\
VP-L (Public) & 48.6 \red{(-2.7)} & 46.0 \red{(-3.1)} & 48.5 & 48.5 & 25.8 & 19.7 & 50.2 \blue{(+0.1)} & 48.8 \red{(-1.8)} & 59.7 & 83.6 & 60.3 \blue{(+3.1)} & 78.9 \blue{(+3.9)} & 26.7 & 27.9 & 69.4 & 63.0 \\
\midrule
\multicolumn{17}{l}{\textbf{InternVideo2}} \\
IV2-1B (Reranked) & 60.6 \blue{(+0.2)} & 54.6 \red{(-0.2)} & 57.4 \blue{(+0.4)} & 55.8 \blue{(+1.5)} & 31.8 \red{(-0.2)} & 27.2 \red{(-0.1)} & 51.8 \red{(-0.1)} & 49.5 \red{(-1.4)} & 58.1 & 83.3 & 70.0 \red{(-0.4)} & 85.2 \red{(-0.2)} & 19.0 & 17.2 & 86.6 & 84.2 \\
IV2-6B (Reranked, no audio) & 61.6 & 54.6 & 61.4 & 57.7 & 33.7 & 29.4 & 54.2 & 49.8 & 62.5 & 85.4 & 70.4 & 85.3 & 23.2 & 21.6 & 84.9 & 84.4 \\
\bottomrule
\end{tabular}}
\end{table}

\begin{table}[t]
\centering
\small
\caption{\textbf{Zero-shot VATEX retrieval on the full val split.} R@1 on the full 3000-video val split, the split of the published baseline results; Table~\ref{tab:retrieval} instead uses val1 for all VATEX entries (App.~\ref{app:vatex}). \textit{Italics} indicate baseline results evaluated by us. The best open-model result per scale is shown in \textbf{bold} and the second-best is \underline{underlined}. $^\dagger$Reranks the top-$k$ retrieval candidates with an additional cross-encoder. $^\ddagger$Also uses audio.}
\label{tab:vatex-full}
\begin{minipage}[t]{0.48\linewidth}
\centering
\begin{tabular}[t]{@{}lcc@{}}
\toprule
\textbf{Model} & \tvdir & \vtdir \\
\midrule
\multicolumn{3}{@{}l}{\emph{B Scale}} \\
VideoPrism-B (public)~\cite{zhao2025_videoprism} & \textit{57.4} & \textit{76.1} \\
PE$_{\text{core}}$B~\cite{bolya2025_perceptionencoder} & \textit{52.0} & \textit{74.5} \\
\methodpre-B & \underline{60.1} & \underline{80.4} \\
\method-B & \textbf{67.7} & \textbf{84.9} \\
\midrule
\multicolumn{3}{@{}l}{\emph{L Scale}} \\
VideoPrism-L~\cite{zhao2025_videoprism} & \textit{60.3} & \textit{78.9} \\
PE$_{\text{core}}$L~\cite{bolya2025_perceptionencoder} & \textit{60.9} & \textit{80.4} \\
\methodpre-L & \underline{62.9} & \underline{82.4} \\
\method-L & \textbf{69.8} & \textbf{85.3} \\
\midrule
\multicolumn{3}{@{}l}{\emph{Proprietary}} \\
Gemini Emb.~2~\cite{choi2026_geminiembedding2} & \textit{67.1} & \textit{82.6} \\
Voyage MM 3.5~\cite{voyage2026_multimodal3p5} & \textit{48.7} & \textit{68.9} \\
\bottomrule
\end{tabular}
\end{minipage}\hfill
\begin{minipage}[t]{0.48\linewidth}
\centering
\begin{tabular}[t]{@{}lcc@{}}
\toprule
\textbf{Model} & \tvdir & \vtdir \\
\midrule
\multicolumn{3}{@{}l}{\emph{G+ Scale}} \\
VideoCoCa-g~\cite{yan2023_videococa} & 53.2 & 73.6 \\
InternVideo2$_{\text{s2}}$-1B$^\dagger$~\cite{wang2024_internvideo2} & 70.4 & \underline{85.4} \\
VideoPrism-g~\cite{zhao2025_videoprism} & 62.5 & 77.1 \\
PE$_{\text{core}}$G~\cite{bolya2025_perceptionencoder} & \textit{63.9} & \textit{82.5} \\
InternVideo2$_{\text{s2}}$-6B$^{\dagger\ddagger}$~\cite{wang2024_internvideo2} & \underline{71.5} & 85.3 \\
\methodpre-G & 65.4 & 84.7 \\
\method-G & \textbf{72.6} & \textbf{88.2} \\
\bottomrule
\end{tabular}
\end{minipage}
\end{table}

\subsection{Fine-tuning on Video-Text Retrieval}
\label{appendix:retrieval-ft}
Following InternVideo2~\cite{wang2024_internvideo2}, we jointly fine-tune all parameters of the model, including both the video and text encoders, on the training split of each downstream retrieval benchmark. Dataset-specific schedules and the overrides
relative to pretraining are reported in
Table~\ref{tab:retrieval_ft_hparams}. All other hyperparameters are inherited from pretraining.

\begin{table*}[t]
\centering
\renewcommand{\arraystretch}{1.15}
\setlength{\aboverulesep}{0pt}
\setlength{\belowrulesep}{0pt}

\caption{\textbf{Retrieval finetuning hyperparameters.}
Per-dataset values are listed first; the rest of the recipe is inherited
from pretraining (Tab.~\ref{tab:pretraining_hparams}) with the shared
overrides below.}
\label{tab:retrieval_ft_hparams}

\resizebox{0.8\textwidth}{!}{%
\begin{tabular}{@{}l ccccccc@{}}
\toprule
 & \textbf{ActivityNet} & \textbf{DiDeMo} & \textbf{LSMDC}
 & \textbf{MSR-VTT}     & \textbf{MSVD}   & \textbf{VATEX} & \textbf{YouCook2} \\
\midrule

\multicolumn{8}{@{}l}{\emph{Per-dataset settings}} \\
Training steps      & $1{,}600$ & $4{,}000$ & $8{,}000$ & $4{,}200$ & $600$ & $8{,}000$ & $2{,}400$ \\
Max text length     & $150$     & $64$      & $64$      & $64$      & $64$  & $64$      & $64$      \\

\midrule
\multicolumn{8}{@{}l}{\emph{Shared overrides w.r.t.\ pretraining}} \\
Peak LR             & \multicolumn{7}{c}{$3.0 \times 10^{-5}$} \\
LR schedule         & \multicolumn{7}{c}{Constant (no warmup, no decay)} \\
EMA decay           & \multicolumn{7}{c}{Disabled} \\
Global batch size   & \multicolumn{7}{c}{$128$} \\

\bottomrule
\end{tabular}%
}
\end{table*}

\subsection{Video Classification Evaluation Details}
\label{appendix:classification}
\paragraph{Zero-shot action recognition.} The zero-shot evaluation methodology for video classification is similar to that of video-text retrieval, with a few minor additions. In this paper, we follow prior works~\cite{zhao2025_videoprism,wang2024_internvideo2,bolya2025_perceptionencoder} to convert video classification to a video-to-text retrieval problem by templating. Instead of heavily engineering a large set of templates and averaging their similarities, we choose a single neutral template for zero-shot evaluation.
For HMDB51~\cite{kuehne2012_hmdb51}, Kinetics~\cite{kay2017_k400}, and UCF-101 dataset~\cite{soomro2012_ucf101}, we employ the template of \texttt{``A demonstration of someone doing \{\}.''}; while for SSv2-Temporal~\cite{sevillalara2019_ssv2temporal}, SSv2-Events~\cite{bagad2023_ssv2events} and Charades~\cite{sigurdsson2016_charades} with more action focuses and descriptive class labels, we choose the template of \texttt{``A demonstration of the action: \{\}.''}

\paragraph{Attention Probing.}
We follow the VideoGLUE attention-probing
protocol~\cite{yuan2023videoglue} as used in
VideoPrism~\cite{zhao2025_videoprism}, learning a single additional
attention pooling layer followed by an MLP classifier on top of the
frozen video encoder. The probe takes as input only the last-layer
features of the video encoder, without aggregating across earlier
layers, and at evaluation we adopt the same multi-view averaging
strategy as the original protocol. Results are reported in
Table~\ref{tab:attention_probing_classification}.

\subsubsection{Dataset Details and Conventions}

\paragraph{HMDB51~\cite{kuehne2012_hmdb51}}
\begin{itemize}
    \item 6,766 clips spanning 51 action classes, with three official train/test splits (5,100 train / 1,530 test each).
    \item We evaluate on the 1,530-clip test set of split 1 and report Top-1 accuracy, following the standard convention used by recent video-text encoder works~\cite{zhao2025_videoprism,wang2024_internvideo2,bolya2025_perceptionencoder}.
    \item Source clips obtained from \url{https://huggingface.co/datasets/jili5044/hmdb51}; official split files from the Serre Lab release.
\end{itemize}

\paragraph{Kinetics-400~\cite{kay2017_k400}}
\begin{itemize}
    \item \textbf{Splits.} We evaluate on the validation splits. This matches the convention in InternVideo2~\cite{wang2024_internvideo2}, whose evaluation files are inherited from UniFormerV2~\cite{li2022uniformerv2}. VideoPrism~\cite{zhao2025_videoprism} references the K400 val split in its VideoGLUE evaluation; we assume the same split is used for its zero-shot action recognition results.
    \item \textbf{Source.} Videos are sourced from the cvdfoundation release: \href{https://github.com/cvdfoundation/kinetics-dataset}{\nolinkurl{github.com/cvdfoundation/kinetics-dataset}}. We use the \texttt{val.csv} label file, which lists 19{,}906 clips.
\end{itemize}

\paragraph{UCF-101~\cite{soomro2012_ucf101}}
\begin{itemize}
    \item 13{,}320 clips spanning 101 action classes, with three official train/test splits.
    \item We evaluate on the 3{,}783-clip test set of split 1 and report Top-1 accuracy, following the standard convention used by recent video-text encoder works~\cite{zhao2025_videoprism,wang2024_internvideo2,bolya2025_perceptionencoder}.
\end{itemize}

\paragraph{Something-Something v2 (SSv2-Temporal, SSv2-Events)~\cite{sevillalara2019_ssv2temporal,bagad2023_ssv2events}}
\begin{itemize}
    \item Both are curated subsets of the SSv2 validation set designed to isolate temporal understanding, where vanilla SSv2 evaluation is dominated by object/scene cues and templated captions interact poorly with alignment-style training.
    \item \textbf{SSv2-Temporal}~\cite{sevillalara2019_ssv2temporal}: 18 classes selected by Sevilla-Lara et al.\ as those whose recognition requires temporal reasoning (e.g., distinguishing direction or order of motion). We evaluate as a closed-set classification over these 18 classes and report Top-1 accuracy.
    \item \textbf{SSv2-Events}~\cite{bagad2023_ssv2events}: a temporal-event subset proposed by Bagad et al.\ that emphasizes before/after event ordering; we follow the protocol from their release and report Top-1 accuracy.
\end{itemize}

\paragraph{Charades~\cite{sigurdsson2016_charades}}
\begin{itemize}
    \item \textbf{Split.} We evaluate on the official test split, comprising 1{,}863 videos labeled with 157 multi-label action classes.
    \item \textbf{Metric.} Macro-mAP, computed THUMOS-style: per-class average precision (sort by score, accumulate precision at positive ranks, divide by the number of positives), then an unweighted mean over classes with at least one positive.
\end{itemize}

\subsection{Multiple Choice Evaluation Details}\label{app:mc_datasets}

\paragraph{MSR-VTT-MC~\cite{yu2018_jsfusion}}
\begin{itemize}
    \item Originally introduced by Yu et al.~\cite{yu2018_jsfusion} as a 5-way multiple-choice task built on top of the MSR-VTT~\cite{xu2016_msrvtt} test split, where the model picks the correct caption among five candidates.
    \item We use the annotation files released by Singularity, which have since become the de facto standard for this task and are reused by VindLU~\cite{cheng2023_vindlu}, UMT~\cite{li2024_umt}, and InternVideo2~\cite{wang2024_internvideo2}.
\end{itemize}

\paragraph{LSMDC-MC~\cite{torabi2016_lsmdc}}
\begin{itemize}
    \item 5-way multiple-choice over LSMDC clips, distributed as part of the official LSMDC challenge~\cite{torabi2016_lsmdc}; we use the annotations directly from the LSMDC authors.
\end{itemize}

\paragraph{NExT-QA (ATP-Hard subset)~\cite{xiao2021next,buch2022_ATP}}
\begin{itemize}
    \item NExT-QA~\cite{xiao2021next} is a multiple-choice video QA benchmark with 5 candidate answers per question. We evaluate on the ATP-Hard subset proposed by Buch et al.~\cite{buch2022_ATP}, which filters NExT-QA to questions that an atemporal frame-level probe cannot solve, isolating items that require temporal reasoning.
    \item We follow the standard protocol of scoring each \emph{(question, answer)} pair with the video embedding and selecting the highest-scoring answer.
\end{itemize}

\subsection{Captioning \& Question Answering}
\label{appendix:finetune-llm}

\paragraph{Architecture and trainable parameters.}
We connect each frozen video encoder to a Gemma 3 1B-IT
backbone~\cite{gemmateam2025gemma3technicalreport} through a single-layer QFormer
connector~\cite{li2023blip}. The video encoder is held fixed
throughout fine-tuning. The QFormer is trained from scratch and the
Gemma 3 backbone is adapted with LoRA (rank $16$), with its base
weights kept frozen. The QFormer compresses each clip into $256$ image
tokens that are concatenated with the text prompt and fed to the LLM.

\paragraph{Training.}
Captioning and question answering are fine-tuned separately. Each
fine-tuning run mixes the training splits of its task family (the
captioning benchmarks for the captioning model, and the open-vocabulary
QA benchmarks for the QA model). We optimize the standard next-token
cross-entropy objective applied only to non-prompt tokens, with full
hyperparameters listed in Table~\ref{tab:instruction_finetuning_hparams}.

\paragraph{Evaluation prompts.}
At evaluation, all models receive the same task-specific prompt for
captioning (Table~\ref{tab:eval-prompts-captioning}) and
open-vocabulary QA (Table~\ref{tab:eval-prompts-qa}). For base-scale
models we additionally prepend two in-context demonstrations to the
captioning prompt, applied consistently to both \method and the
baselines so that comparisons remain controlled.

\begin{table}[ht]
\centering
\small
\caption{\textbf{Captioning evaluation prompts.} The 2-shot ICL examples (each formatted as \texttt{Caption: \{example\}}) are used by the Base model only. Large and Giant evaluate with the default prompt only.}
\label{tab:eval-prompts-captioning}
\resizebox{\linewidth}{!}{%
\begin{tabular}{lll}
\toprule
\textbf{Dataset} & \textbf{Prompt} & \textbf{2-shot ICL examples (Base only)} \\
\midrule
\multirow{2}{*}{MSR-VTT-Cap}
  & \multirow{2}{*}{\texttt{Briefly describe what is happening in this video in a short phrase.}}
  & \texttt{people dancing} \\
  & & \texttt{a man cooking} \\
\midrule
\multirow{2}{*}{MSVD-Cap}
  & \multirow{2}{*}{\texttt{In just a few words, describe what is happening in this video.}}
  & \texttt{a man is playing a guitar} \\
  & & \texttt{a dog is running on grass} \\
\midrule
\multirow{2}{*}{VATEX-Cap}
  & \multirow{2}{*}{\texttt{Describe what is happening in this video in one detailed sentence.}}
  & \texttt{a man is rapping on stage with a band} \\
  & & \texttt{a kid is doing tricks on a skateboard} \\
\midrule
\multirow{2}{*}{YouCook2-Cap}
  & \multirow{2}{*}{\texttt{Briefly describe what to do in this video in a short instruction.}}
  & \texttt{add salt to the pan} \\
  & & \texttt{stir mixture} \\
\bottomrule
\end{tabular}%
}
\end{table}

\begin{table}[ht]
\centering
\small
\caption{\textbf{Open-vocabulary QA evaluation prompts.} We do not use ICL examples for QA.}

\label{tab:eval-prompts-qa}
\resizebox{0.9\linewidth}{!}{%
\begin{tabular}{ll}
\toprule
\textbf{Dataset} & \textbf{Prompt} \\
\midrule
MSR-VTT-QA      & \texttt{\{question\}\textbackslash nAnswer the question using a single word or phrase.} \\
MSVD-QA         & \texttt{\{question\}\textbackslash nAnswer the question using a single word or phrase.} \\
ActivityNet-QA  & \texttt{\{question\}\textbackslash nAnswer the question using a single word or phrase.} \\
NExT-QA         & \texttt{Based on the video, please answer in just a few words: \{question\}} \\
\bottomrule
\end{tabular}%
}
\end{table}

\begin{table*}[t]
\centering
\renewcommand{\arraystretch}{1.15}
\setlength{\aboverulesep}{0pt}
\setlength{\belowrulesep}{0pt}

\caption{\textbf{Instruction-tuning hyperparameters.}
The same recipe is used for captioning and open-vocabulary QA;
only the training mix and the maximum decoding length differ.
Optimizer details not listed (AdamW $\beta_1, \beta_2$, gradient clip,
LR schedule shape, precision) follow pretraining (Tab.~\ref{tab:pretraining_hparams}).}
\label{tab:instruction_finetuning_hparams}

\resizebox{0.9\textwidth}{!}{%
\begin{tabular}{@{}l l@{}}
\toprule
 & \textbf{Captioning} \,/\, \textbf{Open-vocabulary QA} \\
\midrule

\multicolumn{2}{@{}l}{\emph{Backbones (frozen)}} \\
Video encoder       & Pretrained conditioned ViT, Base / Large / Giant (Tab.~\ref{tab:pretraining_hparams}) \\
Language model      & Gemma3-1B-IT~\cite{gemmateam2025gemma3technicalreport} \\
Video input         & 16 frames at $256 \times 256$ (max-stride sampling) \\

\midrule
\multicolumn{2}{@{}l}{\emph{Trainable modules}} \\
Visual compressor              & Q-Former (concat-style), 256 queries, 1 layer, 8 heads, MLP ratio $4.0$ \\
Q-Former input / output dim    & $768$ / $1024$ / $1536$ (Base / Large / Giant) $\rightarrow$ $1152$ \\
LoRA rank (Gemma3-1B-IT)       & $16$ \\

\midrule
\multicolumn{2}{@{}l}{\emph{Objective \& data}} \\
Loss                            & Next-token cross-entropy (answer-only mask) \\
Captioning training data        & MSR-VTT-cap, MSVD-cap, VATEX-cap, YouCook2-cap (train splits, equal weights) \\
Open-vocab QA training data     & ActivityNet-QA, MSR-VTT-QA, MSVD-QA, NExT-QA (train splits, equal weights) \\
Max decode length               & $64$ (captioning) / $16$ (open-vocab QA) \\
Decoding                        & Greedy \\

\midrule
\multicolumn{2}{@{}l}{\emph{Optimization}} \\
Visual compressor LR              & $2.5 \times 10^{-4}$ \\
LoRA LR                           & $1.0 \times 10^{-4}$ \\
Warmup steps                      & $1{,}000$ \\
Weight decay                      & $1 \times 10^{-4}$ \\
EMA decay                         & Disabled \\

\midrule
\multicolumn{2}{@{}l}{\emph{Training schedule}} \\
Training steps    & $10{,}000$ \\
Global batch size & $64$ \\

\bottomrule
\end{tabular}%
}
\end{table*}

\clearpage
\newpage
\section{Additional Experimental Results}
\label{appendix:more-experiments}

\subsection{Fine-tuning and Probing Results}

We present the end-to-end finetuning results of \method on video-text retrieval and the results for attention probing on video classification.

\begin{table*}[h]
\centering
\setlength{\tabcolsep}{2.0pt}
\renewcommand{\arraystretch}{1.08}
\setlength{\aboverulesep}{0pt}
\setlength{\belowrulesep}{0pt}

\caption{\textbf{Fine-tuned video retrieval results.}
R@1 for text-to-video and video-to-text retrieval. ``Avg'' denotes the average R@1 across all 7 datasets and both directions; \dash{} indicates rows with missing entries.}
\label{tab:retrieval_ft}
\newsavebox{\ftretrievaltablebox}
\sbox{\ftretrievaltablebox}{%
\begin{tabular}{@{}l@{\hspace{1.5pt}}c!{\color{black!20}\vrule width 0.3pt}@{\hspace{2.0pt}}*{14}{R}@{}}
\toprule

\cellcolor{white}
&
\cellcolor{white}
&
\multicolumn{2}{c}{\retrievalheader{ActivityNet}}
&
\multicolumn{2}{c}{\retrievalheader{DiDeMo}}
&
\multicolumn{2}{c}{\retrievalheader{LSMDC}}
&
\multicolumn{2}{c}{\retrievalheader{MSR-VTT}}
&
\multicolumn{2}{c}{\retrievalheader{MSVD}}
&
\multicolumn{2}{c}{\retrievalheader{VATEX}}
&
\multicolumn{2}{c}{\retrievalheader{YouCook2}}
\\

\cellcolor{white}\textbf{Model}
&
\cellcolor{white}Avg
&
\tvdir & \vtdir
&
\tvdir & \vtdir
&
\tvdir & \vtdir
&
\tvdir & \vtdir
&
\tvdir & \vtdir
&
\tvdir & \vtdir
&
\tvdir & \vtdir
\\

\midrule
\multicolumn{2}{@{}l!{\color{black!20}\vrule width 0.3pt}@{\hspace{2.0pt}}}{\emph{B Scale}}
& \multicolumn{14}{l@{}}{} \\
CLIP\,\cite{radford2021learning}
& \dash
& 26.1 & 26.9 & 32.2 & 33.9 & 22.5 & 22.6 & 38.2 & 38.7
& \dash & \dash & \dash & \dash & \dash & \dash \\
CLIP4Clip\,\cite{luo2021_clip4clip}
& \dash
& 40.3 & 41.6 & 43.0 & 43.6 & 24.3 & 23.8 & 45.6 & 45.9
& 45.2 & 48.4 & \dash & \dash & \dash & \dash \\
ViCLIP\,\cite{wang2024_internvid}
& \dash
& 49.8 & 48.1 & 49.4 & 50.2 & 33.0 & 32.5 & 52.5 & 51.8
& \dash & \dash & \dash & \dash & \dash & \dash \\
VindLU\,\cite{cheng2023_vindlu} & \dash & 55.0 & \dash & 61.2 & \dash & \dash & \dash & 46.5 & \dash & \dash & \dash & \dash & \dash & \dash & \dash
  \\
UMT-B\,\cite{li2024_umt}
& \dash
& 58.3 & 56.0  & 61.6 & 59.5  & 32.7 & 32.7  & 51.0 & 49.0 & 50.8 & 73.3 & \dash & \dash & \dash & \dash \\
\rowcolor{OursColor}
\textbf{\methodpre-B}
& 63.1
& 72.7 & 68.3 & 79.8 & 76.2 & 42.5 & 41.8 & \textbf{60.0} & 59.0
& 54.1 & 80.7 & 80.6 & \textbf{92.9} & 37.6 & 36.8 \\
\rowcolor{OursColor}
\textbf{\method-B}
& \textbf{63.9}
& \textbf{73.7} & \textbf{69.6} & \textbf{80.1} & \textbf{78.4} & \textbf{43.4}
& \textbf{42.3} & \textbf{60.0} & \textbf{59.5} & \textbf{56.4} & \textbf{82.8}
& \textbf{80.7} & 92.4 & \textbf{38.0} & \textbf{37.6}  \\

\midrule

\multicolumn{2}{@{}l!{\color{black!20}\vrule width 0.3pt}@{\hspace{2.0pt}}}{\emph{L Scale}}
& \multicolumn{14}{l@{}}{} \\
VindLU-L\,\cite{cheng2023_vindlu} & \dash & 55.9 & \dash & 59.8 & \dash & \dash & \dash & 48.8 & \dash & \dash & \dash & \dash & \dash & \dash & \dash \\
UMT-L\, \cite{li2024_umt}
& \dash
& 66.8 & 64.4 & 70.4 & 65.7 & 43.0 & 41.4 & 58.8 & 58.6
& 58.2 & 82.4 & 72.0 & 86.0 & \dash & \dash \\

\rowcolor{OursColor}
\textbf{\methodpre-L}
& 65.7 & 74.1 & 69.5 & 82.4 & 79.5 & 45.1 & 44.8 & 60.1 & \textbf{59.1} & 61.7 & 85.5 & 81.2 & 93.1 & 43.7 & 40.6 \\

\rowcolor{OursColor}
\textbf{\method-L}
& \textbf{66.2} & \textbf{74.3} & \textbf{69.9} & \textbf{82.6} & \textbf{79.8} & \textbf{45.6} & \textbf{45.6} & \textbf{61.0} & 59.0 & \textbf{62.2} & \textbf{86.3} & \textbf{81.7} & \textbf{93.5} & \textbf{43.8} & \textbf{41.4} \\

\midrule

\multicolumn{2}{@{}l!{\color{black!20}\vrule width 0.3pt}@{\hspace{2.0pt}}}{\emph{G+ Scale}}
& \multicolumn{14}{l@{}}{} \\

InternVideo2$_{\text{s2}}$-6B\,~\cite{wang2024_internvideo2}
& \dash
& 74.1 & 69.7 & 74.2 & 71.9 & 46.4 & 46.7 & \textbf{62.8} & 60.2
& 61.4 & 85.2 & 75.5 & 89.3 & \dash & \dash \\

\rowcolor{OursColor}
\textbf{\methodpre-G}
& 68.5
& 77.1 & 73.1 & \textbf{85.2} & 81.6 & 49.3 & 48.0 & 60.8 & \textbf{62.1} & 62.4 & 87.3 & 84.3 & 94.7 & 47.9 & 45.6 \\
\rowcolor{OursColor}
\textbf{\method-G}
& \textbf{68.9}
& \textbf{77.7} & \textbf{73.3} & \textbf{85.2} & \textbf{82.3} & \textbf{49.6} & \textbf{48.5} & 62.4 & 61.1 & \textbf{62.9} & \textbf{88.4} & \textbf{84.4} & \textbf{94.9} & \textbf{48.3} & \textbf{46.2} \\

\bottomrule
\end{tabular}%
}

\resizebox{\textwidth}{!}{%
  \vbox{%
    \hbox{\standalonetableheader{\wd\ftretrievaltablebox}{Fine-Tuned Retrieval (R@1)}}%
    \vskip -0.2pt
    \hbox{\usebox{\ftretrievaltablebox}}%
  }%
}

\end{table*}

\begin{table}[h]
\centering
\caption{\textbf{Probing classification results.}
Top-1 accuracy on video classification benchmarks, except Charades reports mAP.}
\begin{minipage}[t]{0.6\linewidth}
\vspace{0pt}
\label{tab:attention_probing_classification}
\setlength{\tabcolsep}{2.0pt}
\renewcommand{\arraystretch}{1.08}
\setlength{\aboverulesep}{0pt}
\setlength{\belowrulesep}{0pt}

\newsavebox{\attentionprobingclassificationtablebox}

\sbox{\attentionprobingclassificationtablebox}{%
\begin{tabular}{@{}l!{\color{black!20}\vrule width 0.3pt}@{\hspace{2.0pt}}*{4}{>{\centering\arraybackslash}m{0.72in}}@{}}
\toprule
\noalign{\vskip 0.45ex}

\cellcolor{white}
&
\multicolumn{1}{c}{\classificationheader{HMDB51\,\cite{kuehne2012_hmdb51}}}
&
\multicolumn{1}{c}{\classificationheader{K400\,\cite{kay2017_k400}}}
&
\multicolumn{1}{c}{\classificationheader{UCF101\,\cite{soomro2012_ucf101}}}
&
\multicolumn{1}{c}{\classificationheader{Charades\,\cite{sigurdsson2016_charades}}}
\\

\cellcolor{white}\textbf{Model}
&
\cellcolor{white}Top-1
&
\cellcolor{white}Top-1
&
\cellcolor{white}Top-1
&
\cellcolor{white}mAP
\\

\midrule
\multicolumn{1}{@{}l!{\color{black!20}\vrule width 0.3pt}@{\hspace{2.0pt}}}{\emph{B Scale}}
& \multicolumn{4}{l@{}}{} \\
VideoPrism-B\,\cite{zhao2025_videoprism}
& \dash & \textbf{84.2} & \dash & 40.4 \\
\rowcolor{OursColor}
\textbf{\methodpre-B}
& 80.2 & 83.8 & 97.0 & 44.0 \\
\rowcolor{OursColor}
\textbf{\method-B}
& \textbf{80.5} & 83.9 & \textbf{97.2} & \textbf{44.3} \\

\midrule

\multicolumn{1}{@{}l!{\color{black!20}\vrule width 0.3pt}@{\hspace{2.0pt}}}{\emph{L Scale}}
& \multicolumn{4}{l@{}}{} \\
UMT-L\,\cite{li2024_umt} & \dash & 82.8 & \dash & \dash \\
\rowcolor{OursColor}
\textbf{\methodpre-L}
& 80.7 & 84.6 & 97.2 & 48.2 \\
\rowcolor{OursColor}
\textbf{\method-L}
& \textbf{80.8} & \textbf{85.1} & \textbf{97.4} & \textbf{48.8} \\

\midrule

\multicolumn{1}{@{}l!{\color{black!20}\vrule width 0.3pt}@{\hspace{2.0pt}}}{\emph{G+ Scale}}
& \multicolumn{4}{l@{}}{} \\

VideoPrism-g\,\cite{zhao2025_videoprism}
& \dash & 87.2 & \dash & \textbf{62.3} \\
InternVideo2$_{\text{s2}}$-6B\,\cite{wang2024_internvideo2}
& 80.7 & \textbf{88.8} & 97.3 & \dash \\
\rowcolor{OursColor}
\textbf{\methodpre-G}
& 80.5 & 87.8 & \textbf{97.6} & 50.9 \\
\rowcolor{OursColor}
\textbf{\method-G}
& \textbf{81.1} & 88.2 & \textbf{97.6} & 50.9 \\

\bottomrule
\end{tabular}%
}

\noindent\makebox[\linewidth][c]{%
  \resizebox{\linewidth}{!}{%
    \vbox{%
      \hbox{\standalonetableheader{\wd\attentionprobingclassificationtablebox}{Attention Probing Classification}}%
      \vskip -0.2pt
      \hbox{\usebox{\attentionprobingclassificationtablebox}}%
    }%
  }%
}%
\end{minipage}

\end{table}

\subsection{Analyses on Caption Correctness}
\label{appendix:llm-judge}

We provide the prompts for the LLM judge on caption correctness of a video-text pair.

\begin{tcolorbox}[
    colback=gray!5,
    colframe=black!70,
    arc=2mm,
    boxrule=0.5pt,
    title=\textbf{Caption Auditing Prompt},
    fonttitle=\bfseries,
    coltitle=white,
    colbacktitle=black!70,
    left=2mm, right=2mm, top=1.5mm, bottom=1.5mm,
    breakable,
]
\small
You are auditing one candidate caption for a video clip.

Watch the video clip and judge whether the caption is visually accurate and supported. Focus on correctness.

\textbf{Definitions:}
\begin{itemize}[leftmargin=*, topsep=2pt, itemsep=1pt]
    \item \texttt{error\_rate} must be exactly 0 or 1.
    \item \texttt{error\_rate = 0} means EVERY important stated visual claim in the caption is accurate and supported by the video. Minor harmless vagueness or missing details do not count as errors.
    \item \texttt{error\_rate = 1} means the caption has at least one important visual claim that is wrong, unsupported, contradicted by the video, unrelated to the video, or misleading.
    \item Do not count missing details as errors unless the caption makes an incorrect completeness claim or omits the central event so severely that it becomes misleading.
    \item A generic but true caption can have a low \texttt{error\_rate}, but its score should be lower if it is too vague to be useful.
\end{itemize}

\textbf{Caption:}\\
\texttt{\{item.caption\}}

\vspace{2pt}
Return JSON only with:
\begin{itemize}[leftmargin=*, topsep=2pt, itemsep=0pt]
    \item \texttt{error\_rate}: integer 0 or 1
    \item \texttt{rationale}: one concise sentence
\end{itemize}
\end{tcolorbox}

\paragraph{Human validation of the judge.}
Because the judge and the captioner share a model family, the judge might favor its own family's captions. We therefore audited a seeded random sample of 100 Molmo2-Cap clips by hand, pairing each clip with one short caption from each of $\texttt{Cap}_\texttt{H}$, $\texttt{Cap}_\texttt{AH}$, and $\texttt{Cap}_\texttt{S}$ (300 pairs). Items were shuffled and shown blind: the rater saw only the clip and the caption, and the three captions of a clip were never adjacent. A caption counted as accurate only if everything it asserts is visible in the clip. Human error rates closely match the judge's and preserve both conclusions of Sec.~\ref{sec:cooldown-exp} (Table~\ref{tab:human-audit}): captions derived from human long captions are substantially more accurate than those derived from synthetic ones (16\% vs.\ 29\%), and aspect generation increases the error rate (16\% to 33\%).

\begin{table}[h]
\centering
\small
\caption{\textbf{Human validation of the caption judge.} Human error rates on 300 blind caption--clip pairs (100 Molmo2-Cap clips $\times$ 3 caption sources), next to the judge's error rates from Sec.~\ref{sec:cooldown-exp}.}
\label{tab:human-audit}
\begin{tabular}{lcc}
\toprule
Caption source & Human error rate & Gemini 3.0 Flash error rate \\
\midrule
$\texttt{Cap}_\texttt{H}$ (from human long captions) & 16\% & 15.2\% \\
$\texttt{Cap}_\texttt{AH}$ (from human long captions, with aspects) & 33\% & 36.1\% \\
$\texttt{Cap}_\texttt{S}$ (from synthetic long captions) & 29\% & 26.4\% \\
\bottomrule
\end{tabular}
\end{table}

\subsection{Model Ablations}
\paragraph{Architectural choices.}
We ablate the three architectural choices flagged in App.~\ref{appendix:model-architecture} on the 10\% pretraining subset (Table~\ref{tab:ablations}, top row). The causal LLM text backbone matches a bidirectional BERT alternative on average, confirming that nothing is lost by reusing a pretrained LLM (a). AdaLN modulation of the trainable ViT outperforms both alternatives that drop the patch-token branch and that concatenate SigLIP features with patch tokens at the input (b). Learnable \texttt{[MASK]} query expansion tokens produce a small but consistent gain on top of their training-time benefits (c).

\paragraph{Multi-positive sampling.}
We then ablate the multi-positive sampling design on the same subset (Table~\ref{tab:ablations}, bottom row). Increasing the number of positive captions per video monotonically improves retrieval and peaks at our default $K\!=\!8$ (d). The same setting also yields a substantial convergence speedup, with $K\!=\!8$ matching the asymptotic R@1 of $K\!=\!1$ in roughly five times fewer training steps (e).

\begin{table}[h]
\centering
\small
\setlength{\tabcolsep}{4pt}
\renewcommand{\arraystretch}{1.1}
\caption{\textbf{Ablation studies.} Average R@1 (\%) on MSR-VTT and DiDeMo retrieval, evaluated at 50K training steps unless noted. All ablations use the 10\% (1M) InternVid pretraining subset and the default training recipe of Tab.~\ref{tab:pretraining_hparams}. Sub-table (a) is compared against a separately trained default run, so absolute numbers are comparable within each sub-table but not between (a) and (b)--(e).}
\label{tab:ablations}
\vspace{5pt}
\begin{minipage}[t]{0.32\linewidth}
  \centering
  \textbf{(a) Text encoder} \\[2pt]
  \resizebox{\linewidth}{!}{%
    \begin{tabular}{l c c c}
      \toprule
      \textbf{Variant} & \textbf{MSR-VTT} & \textbf{DiDeMo} & \textbf{Avg} \\
      \midrule
      Causal LLM (default) & \textbf{44.45} & 52.64          & 48.54 \\
      Bidirectional BERT   & 44.00          & \textbf{52.84} & 48.42 \\
      \bottomrule
    \end{tabular}}
\end{minipage}\hfill
\begin{minipage}[t]{0.32\linewidth}
  \centering
  \textbf{(b) SigLIP integration} \\[2pt]
  \resizebox{\linewidth}{!}{%
    \begin{tabular}{l c c c}
      \toprule
      \textbf{Variant} & \textbf{MSR-VTT} & \textbf{DiDeMo} & \textbf{Avg} \\
      \midrule
      AdaLN (default) & 41.25          & \textbf{56.28} & \textbf{48.76} \\
      SigLIP-only     & 39.75          & 53.49          & 46.62          \\
      Concat          & \textbf{41.50} & 54.24          & 47.87          \\
      \bottomrule
    \end{tabular}}
\end{minipage}\hfill
\begin{minipage}[t]{0.32\linewidth}
  \centering
  \textbf{(c) Query expansion} \\[2pt]
  \resizebox{\linewidth}{!}{%
    \begin{tabular}{l c c c}
      \toprule
      \textbf{Variant} & \textbf{MSR-VTT} & \textbf{DiDeMo} & \textbf{Avg} \\
      \midrule
      w/ QE (default) & \textbf{41.25} & 56.28          & \textbf{48.76} \\
      w/o QE          & 39.25          & \textbf{56.73} & 47.99          \\
      \bottomrule
    \end{tabular}}
\end{minipage}

\vspace{10pt}

\hfill
\begin{minipage}[t]{0.32\linewidth}
  \centering
  \textbf{(d) Number of positives ($K$)} \\[2pt]
  \resizebox{\linewidth}{!}{%
    \begin{tabular}{l c c c}
      \toprule
      \textbf{Variant} & \textbf{MSR-VTT} & \textbf{DiDeMo} & \textbf{Avg} \\
      \midrule
      $K=1$           & 38.40          & 50.05          & 44.22          \\
      $K=2$           & 39.30          & 52.49          & 45.90          \\
      $K=4$           & 40.25          & \textbf{56.37} & 48.31          \\
      $K=8$ (default) & \textbf{41.25} & 56.28          & \textbf{48.76} \\
      \bottomrule
    \end{tabular}}
\end{minipage}\hfill
\begin{minipage}[t]{0.32\linewidth}
  \centering
  \textbf{(e) Convergence speed} \\[2pt]
  \resizebox{\linewidth}{!}{%
    \begin{tabular}{c c c c}
      \toprule
      \textbf{Step} & $K=1$ (\textbf{Avg}) & $K=8$ (\textbf{Avg}) & $\bm{\Delta}$ \\
      \midrule
      10K & 41.86 & \textbf{46.54} & $+4.69$ \\
      20K & 45.05 & \textbf{48.69} & $+3.64$ \\
      30K & 45.92 & \textbf{48.86} & $+2.94$ \\
      \bottomrule
    \end{tabular}}
\end{minipage}\hfill\begin{minipage}[t]{0.28\linewidth}

\end{minipage}

\end{table}

\subsection{Data and Captioning Ablations}
\label{app:extra-ablations}
These B-scale ablations complement the pilot studies of Sec.~\ref{sec:method}. The results are collected in Tables~\ref{tab:backbone-control}, \ref{tab:scale-ablation}, \ref{tab:open-captioner}, and \ref{tab:cooldown-amount}.

\begin{table}[!htb]
\captionsetup{justification=raggedright,singlelinecheck=false}
\centering
\small

\begin{minipage}[t]{0.48\linewidth}
\centering
\caption{\textbf{Open-source captioner.} Average zero-shot retrieval R@1 of B-scale models trained on 1M videos captioned by the full data engine with Gemini 3.0 Flash or Qwen3.5-9B.}
\label{tab:open-captioner}
\begin{tabular}{lcc}
\toprule
 & Gemini & Qwen \\
\midrule
\methodpre-B & 44.2 & 45.4 \\
\method-B & 50.1 & 50.3 \\
\bottomrule
\end{tabular}
\end{minipage}\hfill
\begin{minipage}[t]{0.48\linewidth}
\centering
\caption{\textbf{Amount of cooldown data.} Average zero-shot retrieval R@1 when cooling down \methodpre-B on subsets of the 400K-clip cooldown corpus.}
\label{tab:cooldown-amount}
\begin{tabular}{lcc}
\toprule
Cooldown data & Clips & Avg.\ R@1 \\
\midrule
None & -- & 51.5 \\
1\% & 4K & 54.8 \\
2.5\% & 10K & 56.2 \\
10\% & 40K & 57.0 \\
25\% & 100K & 57.2 \\
50\% & 200K & 57.1 \\
100\% & 400K & 57.1 \\
\bottomrule
\end{tabular}
\end{minipage}
\end{table}

\paragraph{Open-source captioner.}\label{app:open-captioner}
We rerun the entire data engine (long captions, aspects, and styles) with the open-source Qwen3.5-9B~\citep{qwen2026_qwen3p5} instead of Gemini 3.0 Flash on a 1M-video InternVid subset and train B-scale models on the result (Table~\ref{tab:open-captioner}). Results are nearly identical after both pretraining and cooldown, so the recipe transfers to open captioners.

\paragraph{Amount of cooldown data.}\label{app:cooldown-amount}
We cool down \methodpre-B (pretrained on the full 10M corpus) on subsets of the 400K-clip cooldown corpus (Table~\ref{tab:cooldown-amount}). Performance saturates at about 10\% of the corpus, so a small amount of high-quality human-sourced data suffices.

\clearpage
\newpage
\section{Textual Augmentation Comparison Details}

\paragraph{Common Training Setup}
\begin{itemize}
    \item Model Architecture: The video tower is an 8-layer 768-dim Vision Transformer conditioned per block by a frozen SigLIP-2 ViT-B image encoder. The text tower is a Gemma-3 270M followed by a 2-layer bidirectional Transformer adaptor projecting to 768-dim.
    \item Similarity Metric: Both the video and text tower emit dense token sequences. Video-text similarity is calculated using the asymmetric mean-max-sim used in ColBERT-style late interaction~\cite{reddy2025video}.
    \item Loss: For textual augmentation that only provides one caption for each video, we used the single-positive variant of sigmoid loss. Whenever it is possible to generate multiple captions for each video, we used the multi-positive variant of sigmoid loss~\cite{zheng2024_dreamlip}, which extends the sigmoid loss to 8 positive captions per video.
    \item Video Preprocessing: frames at 256×256, one frame per equal segment. Tube masking applied during training: 75\% of spatial tokens dropped, identical mask across frames.
\end{itemize}

The below subsections indicate the setup for each of the text augmentation baselines.

\paragraph{Original captions.} Take each video's InternVid original short caption, apply no augmentations, and supervise with one positive text label per video.

\paragraph{Long captions.} Take the long caption produced by our data engine, apply no augmentations, and supervise with one positive text label per video. The text tower's max token length was raised from 64 to 512 tokens to fit a longer caption.

\paragraph{Simple text ops (EDA).} Start from the original short caption. For each of the 8 positives independently sample one of four EDA~\cite{wei2019_eda} operations: WordNet synonym replacement, random insertion of a synonym at a random position, random swap of two words, or per-word random deletion. Apply at intensity $\alpha=0.1$ ($\approx$10\% of non-stop words affected). Repeat 8 times to get 8 stochastically perturbed surface variants of the same caption. 8 positive captions per step per video.

\paragraph{Random sub-blocks.} Start from the data engine long caption. Whitespace-tokenize into a word sequence. Enumerate all contiguous 16-word windows. Sample 8 distinct windows uniformly without replacement. 8 positive captions per step per video. Pre-filtered to videos with $\geq 16 + 8 - 1 = 23$ words. Deviations from original CLIPS~\cite{liu2024_clips}: word-level rather than BPE-token-level windows, and 8 windows drawn to feed multi-positive SigLIP loss.

\paragraph{Sentence subcaptions.} Start from the data engine long caption. Sentence-split using the official DreamLIP~\cite{zheng2024_dreamlip} regex \texttt{re.split(r'\textbackslash{}n|</s>|[.]', text)}, then \texttt{.strip()} and drop empties. Sample 8 sub-sentences uniformly without replacement. 8 positive captions per step per video. Pre-filtered to videos with $\geq$8 sub-sentences.

\paragraph{Multistyle variations on original captions.} Each video's original short caption pre-rewritten by an LLM into 4 styles: Short paraphrase, Action-centric, Narrative, Instruction. Each style weighted at 0.25 for alternating gradient descent. At each step, one positive caption per video, all from the same style.

\paragraph{Multistyle variations on long captions without sub-captions.} Same multistyle captions but rewritten from our data engine long captions. 4 weighted style but with multiple aspect captions. At each step, 8 positive captions per video, all from the same style but representing different aspects.

\paragraph{Multistyle variation on long captions.} 5-stream weighted mixture. Streams 1-4: the four multistyle long-caption streams, with 8 aspects captions. Stream 5: sentence subcap stream with 8 captions drawn from pool \{original captions\} $\cup$ \{sentence subcaptions\}. At each step, stream produces 8 positives for sampled video. Combines stylistic diversity with content diversity.

\section{Additional Qualitative Examples}\label{app:qualitative}

\begin{figure}[H]
    \centering
    \includegraphics[width=\linewidth]{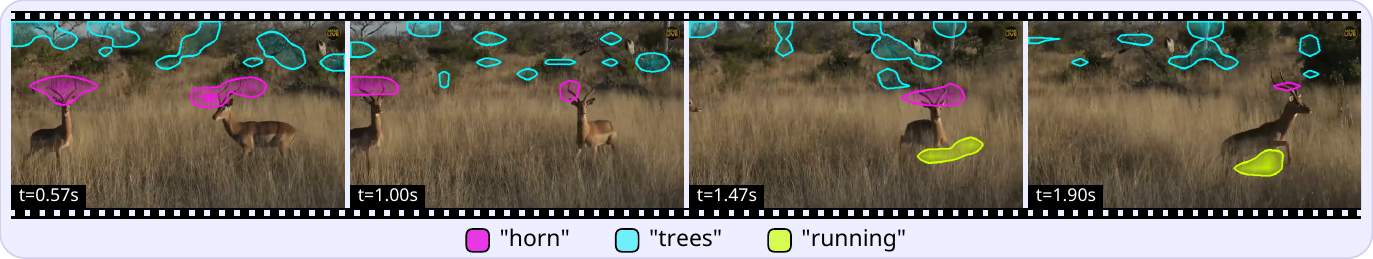}
    \caption{Example attention heatmaps displaying object localization (\textit{horn} and \textit{trees}) and animal behavior recognition (deer \textit{running}).}
    \label{fig:qualitative1}
\end{figure}

\begin{figure}[H]
    \centering
    \includegraphics[width=\linewidth]{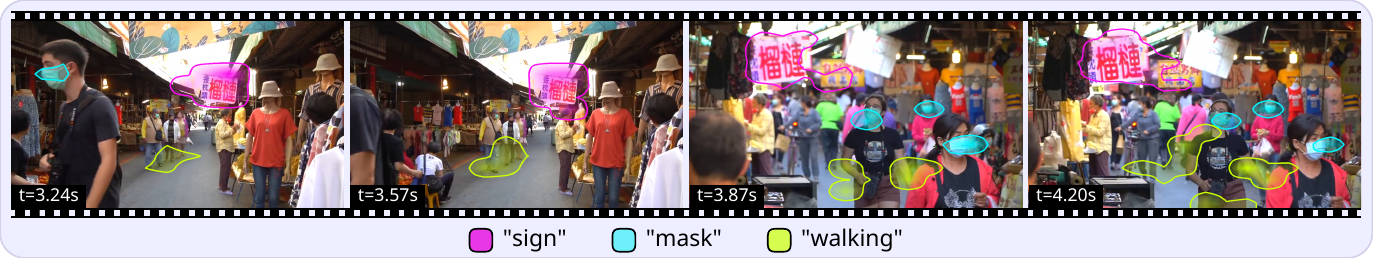}
    \caption{Example attention heatmaps highlighting local region  (\textit{mask} on pedestrian face and street \textit{sign}) and human movement (\textit{walking}).}
    \label{fig:qualitative3}
\end{figure}

\begin{figure}[H]
    \centering
    \includegraphics[width=\linewidth]{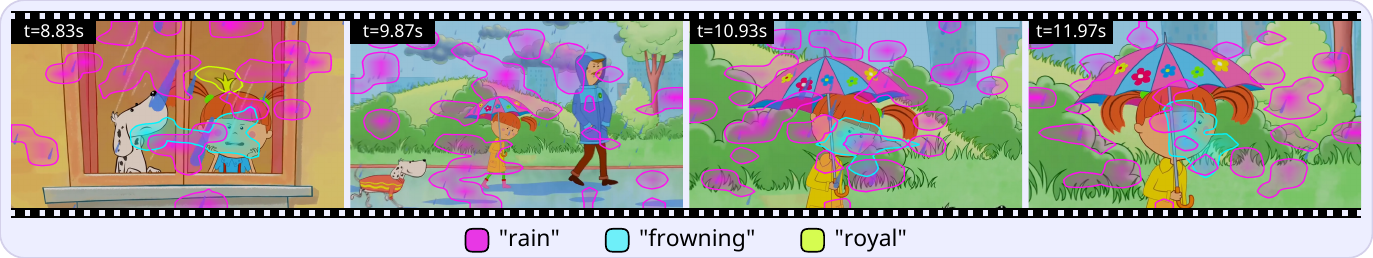}
    \caption{Example attention heatmaps showing fine-grained grounding (\textit{rain} droplets and \textit{frowning} face) and semantic association (\textit{royalty} attending to the crown).}
    \label{fig:qualitative2}
\end{figure}

\newpage
\section{Similarity Heatmap Details}
We render each heatmap by overlaying per-query video-to-text similarity fields onto the source frames.

\paragraph{Video Embedding.} The video is chunked into fixed-length clips for embedding. The encoder produces dense token embeddings on a fixed spatial grid for each clip and time step, plus a validity mask marking padded patches and padded frames. We then L2-normalize the video tokens.

\paragraph{Text Query Embedding.} For each text query, we pass its sub-tokens through the Gemma text encoder, L2-normalize the resulting embeddings, average them, and re-normalize to unit length to produce a single query vector.

\paragraph{Similarity Score.} For each display frame we retrieve the corresponding patch embeddings and take their dot product with the query vector, equivalent to cosine similarity, yielding a similarity value per patch on the spatial grid. Padded patches are masked out.

\paragraph{Calibration.} For each query, we (i) map the similarity grid to $[0, 1]$ under global (per-video min/max) scale; (ii) raise it to a sharpness exponent that suppresses weakly-aligned patches; (iii) optionally threshold to a binary mask and discard 8-connected components whose area falls below a minimum fraction of the frame.

\section{Limitations}
\label{sec:limitations}
Our model relies on SigLIP2 as a pretrained image encoder, and our captioning method relies on frontier foundation models. Furthermore, our model relies on multi-vector contrastive loss to fully leverage the potential of the densely supervised videos. However, during inference time, this is generally less efficient than single-vector representations, though late interaction methods are designed to balance speed with performance~\cite{khattab2020colbert}.

\paragraph{Captioner access and cost.} Our initial captions come from a proprietary frontier VLM, which may be costly or unavailable to some researchers. However, the recipe transfers to an open 9B-parameter captioner (App.~\ref{app:open-captioner}), the one-time captioning cost is comparable to one pretraining run (App.~\ref{app:data-engine-cost}), and releasing our captions removes this cost for future work.

\paragraph{Judge bias.} The same model family generates and audits the captions, which could bias the audit. A blind human audit closely matches the automatic judge (App.~\ref{appendix:llm-judge}).

\paragraph{Serving cost.} Beyond the inference overhead noted above, multi-vector embeddings also enlarge the retrieval index. Standard late-interaction techniques such as centroid-based candidate generation and pruning~\citep{khattab2020colbert,santhanam2022plaid} apply directly to our representations, although we do not benchmark latency or index size here. Since our video and text tokens interact only after the final layers, scoring is still cheaper than the query-dependent cross-modal re-ranking behind InternVideo2's reported retrieval results (Table~\ref{tab:repro_retrieval}).

\paragraph{Statistical variability and ablation scale.} Each pretraining run is expensive, so we do not repeat runs with multiple seeds or report error bars; instead, we show trends that are consistent across data scales (Sec.~\ref{app:scale-ablation}), model scales, and many benchmarks. Our ablations of captioning and training choices use B-scale models; at the L and G scales, we only compare pretraining with and without cooldown.

\section{Broader Impacts and Ethical Considerations}
\label{sec:broader-impacts}

\paragraph{Positive impacts.} \method trains strong video-text encoders on far fewer videos than prior work, and releasing our captions and checkpoints lowers the cost of building such encoders for the research community.

\paragraph{Privacy and identity.} Our training and evaluation videos may contain identifiable people. Our caption prompts are not designed to elicit personally identifying information: they refer to people with generic descriptors such as ``a man'' or ``a person'' (App.~\ref{sec:appendix-main-details}), and the cooldown prompts forbid naming specific people, brands, or places. Our models are neither trained nor evaluated for identity recognition. Nevertheless, representations learned from videos of people could be misused for surveillance or profiling, and we caution against such uses.

\paragraph{Data provenance and safeguards.} We use only publicly released datasets under their licenses (App.~\ref{sec:licenses}): InternVid~\citep{wang2024_internvid} for pretraining and Molmo2-Cap~\citep{clark2026molmo2} (not the original Molmo data) for cooldown. Molmo2-Cap is released under ODC-BY, and we use it for research in accordance with its terms. We did not collect any videos and thus could not obtain consent from the people who appear in them. We rely on the terms under which the datasets were released. We do not redistribute any source videos.

\section{Licenses}
\label{sec:licenses}
All datasets below are publicly released by their creators and are used for research purposes in accordance with their licenses. We do not redistribute any source videos.

\begin{table}[h]
\centering
\small
\caption{Licenses of the existing assets used in this work}
\label{tab:asset-licenses}
\begin{tabular}{@{}lll@{}}
\toprule
Asset & Type & License \\
\midrule
InternVid~\citep{wang2024_internvid}    & Dataset & CC-BY-NC-SA 4.0 \\
Molmo2-Cap~\citep{clark2026molmo2}     & Dataset & ODC-BY 1.0 \\
SigLIP 2~\citep{tschannen2025siglip}  & Model   & Apache 2.0 \\
Gemma 3~\citep{gemmateam2025gemma3technicalreport}    & Model   & \href{https://ai.google.dev/gemma/terms}{Gemma Terms of Use} \\
Qwen3.5-9B~\citep{qwen2026_qwen3p5} & Model & Apache 2.0 \\
\bottomrule
\end{tabular}
\end{table}

\end{document}